\documentclass[sigconf]{acmart}
\usepackage{booktabs}
\usepackage{amsmath}
\usepackage{graphicx}
\usepackage{subcaption}
\usepackage{balance}
\copyrightyear{2027}
\acmYear{2027}
\setcopyright{cc}
\setcctype{by}
\acmConference[KDD '27]{Proceedings of the 33rd ACM SIGKDD Conference on Knowledge Discovery and Data Mining V.1}{August 01--05, 2027}{San Jose, CA, USA}
\acmBooktitle{Proceedings of the 33rd ACM SIGKDD Conference on Knowledge Discovery and Data Mining V.1 (KDD '27), August 01--05, 2027, San Jose, CA, USA}
\acmDOI{10.1145/3862868.3871618}
\acmISBN{979-8-4007-3134-1/2027/08}

\newcommand{\supp}{the accompanying GitHub supplementary material}

\begin{document}
\title{BRIDGE: Brain Regional Identity-Guided Expert Routing for Adaptive Graph Learning with Large Language Models}
\author{Mujie Liu}
\orcid{0009-0002-0879-7168}
\affiliation{%
    \department{School of Computing, Engineering and Mathematical Sciences}  
    \institution{La Trobe University}
    \city{Melbourne}
  %\state{VIC 3086}
    \country{Australia}
}
\email{mujie.liu@ieee.org}

\author{Falih Gozi Febrinanto}
\orcid{0000-0002-7932-4571}
\affiliation{%
    \department{School of Biological Sciences}
    \institution{Adelaide University}
    \city{Adelaide}
  %\state{SA 5005}
    \country{Australia}
}
\email{falih.febrinanto@adelaide.edu.au}

\author{Xinyang Zhao}
\orcid{0009-0000-8837-3677}
\affiliation{%
    \department{Institute of Innovation, Science and Sustainability}  
    \institution{Federation University Australia}
    \city{Ballarat}
  %\state{VIC 3353}
    \country{Australia}
}
\email{xyzhao@ieee.org}

\author{Tao Tang}
\ifdefined\correspondingauthor
  \correspondingauthor
\fi
\orcid{0000-0001-7356-7196}
\affiliation{%
    \department{College of Computer Science and Technology}
    \institution{Zhejiang University of Technology}  
    \city{Hangzhou}
  %\state{310014}
    \country{China}
}
\email{tao.tang@ieee.org}

\author{Shuo Yu}
\orcid{0000-0003-0915-7787}
\affiliation{%
    \department{School of Computer Science and Technology}
    \institution{Dalian University of Technology}
    \city{Dalian}
  %\state{116024}
    \country{China}
}
\email{shuo.yu@ieee.org}

\author{Veeky Baths}
\orcid{0000-0001-9980-5738}
\affiliation{%
    \department{Department of Biological Sciences}
    \institution{Birla Institute of Technology and Science, Pilani}
    \city{Goa}
    \country{India}
}
\email{veeky@goa.bits-pilani.ac.in}

\author{Xin Zheng}
\orcid{0000-0003-0915-7787}
\affiliation{%
    \department{School of Computing Technologies}
    \institution{RMIT University}
    \city{Melbourne}
    \country{Australia}
}
\email{xin.zheng2@rmit.edu.au}

\author{Xiuzhen Zhang}
\orcid{0000-0001-5558-3790}
\affiliation{%
    \department{School of Computing Technologies}
    \institution{RMIT University}
    \city{Melbourne}
    \country{Australia}
}
\email{xiuzhen.zhang@rmit.edu.au}

\author{Feng Xia}
\ifdefined\correspondingauthor
  \correspondingauthor
\fi
\orcid{0000-0002-8324-1859}
\affiliation{%
    \department{School of Computing Technologies}
    \institution{RMIT University}
    \city{Melbourne}
    \country{Australia}
}
\email{f.xia@ieee.org}
\renewcommand{\shortauthors}{Mujie Liu et al.}
\begin{abstract}
Brain graph learning provides a powerful framework for studying psychiatric disorders by modeling interactions among brain regions. However, existing approaches often treat brain regions as homogeneous nodes and overlook their distinct structural identities when selecting relational inductive biases. Although mixture-of-experts (MoE) learning enables adaptive modeling, existing routing strategies are predominantly feature-driven and lack biologically grounded guidance. We propose BRIDGE, a large language model (LLM)-enhanced framework for identity-guided expert routing in brain graph learning. BRIDGE converts subject-specific brain graphs into compact structural tokens that capture topology-aware regional roles. An LLM serves as an offline semantic prior generator, integrating structural evidence, domain knowledge, and abnormal connectivity patterns to guide adaptive expert selection and graph representation learning. This design enables heterogeneous brain regions to select complementary local, global, and multi-scale graph-processing mechanisms. Experiments on ABIDE and ADHD-200 show that BRIDGE achieves the highest mean accuracy, AUC, and precision among the evaluated baselines, reaching AUC scores of 70.82\% and 65.82\%, respectively. Additional controls support the utility of structural identity and semantic-guided expert selection. Network-level routing analyses characterize model-derived processing preferences, offering exploratory insights into heterogeneous brain connectivity patterns. The code repository is \url{https://github.com/mjliu99/BRIDGE}.
\end{abstract}
% \ccsdesc[500]{Computing methodologies~Neural networks}
% \ccsdesc[300]{Computing methodologies~Natural language processing}
% \ccsdesc[300]{Computing methodologies~Network science}
% \ccsdesc[300]{Applied computing~Health informatics}
\maketitle
\section{Introduction}
\begin{figure}[t]
\centering\includegraphics[width=0.95\columnwidth]{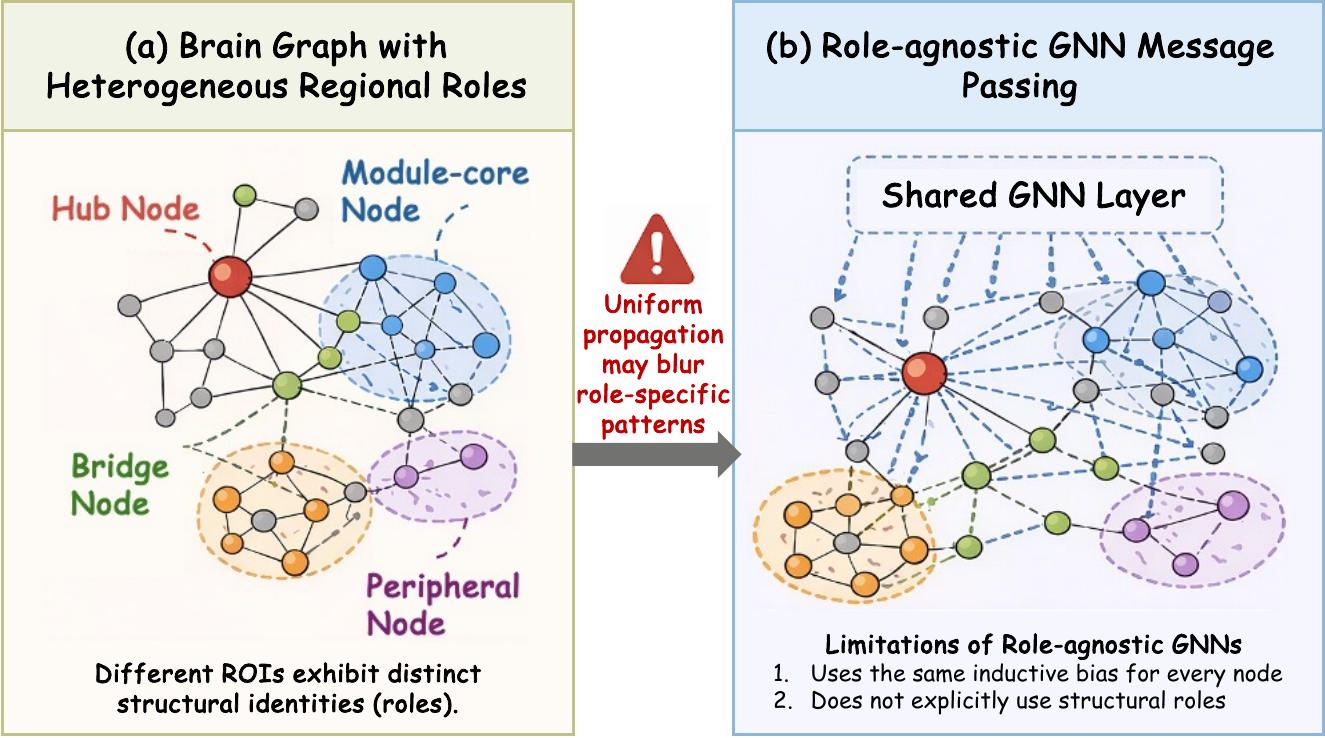}
\caption{Motivation of BRIDGE: heterogeneous regional structural identities motivate adaptive rather than uniform graph propagation.}
\Description{Two panels compare brain regions with different topological roles and shared GNN message passing.}\label{fig:motivation}
\vspace{-15pt}
\end{figure}

Representing the brain as a graph offers a principled way to characterize interactions among regions of interest (ROIs), where nodes denote brain regions and edges encode structural or functional connectivity~\cite{bessadok2022graph,rosen2026distributed}. Such graph representations enable graph neural networks (GNNs) to learn complex brain connectome patterns, supporting their application to disorder identification, subtype discovery, and biomarker analysis~\cite{han2026rethinking,xia2026graph}.
However, brain graphs differ from generic graphs because brain regions exhibit heterogeneous topological roles and contribute differently to brain organization. As illustrated in Figure~\ref{fig:motivation}(a), hubs integrate distributed information, module-core nodes maintain within-network cohesion, bridge nodes mediate communication across functional systems, and peripheral nodes primarily participate in local interactions~\cite{papo2025biological}. We refer to these topology-aware characteristics as \emph{brain-region structural identity}. These identities imply different relational dependencies: hubs may rely more on long-range interactions, module-core and peripheral nodes are characterized by local neighborhood structure, and bridge nodes are defined by connections across functional systems. Nevertheless, many brain graph learning methods apply shared message-passing or attention mechanisms across regions~\cite{wen2024heterogeneous,yu2025non}. As shown in Figure~\ref{fig:motivation}(b), role-agnostic propagation applies the same aggregation rule to regions with different structural identities, potentially mixing or diluting role-specific connectivity patterns. This may obscure disease-related alterations associated with different regional roles, such as disrupted global integration and modular organization in autism spectrum disorder (ASD), and altered communication among attention, control, and default-mode systems in attention-deficit/hyperactivity disorder (ADHD)~\cite{labonte2024precision,ilioska2023connectome,loo2024translating,yu2023meta}.
A natural solution is to enable different brain regions to select suitable relational inductive biases. Mixture-of-experts (MoE) learning provides a flexible framework by assigning heterogeneous patterns to specialized experts~\cite{liu2026survey,liu2026mixrag,mu2025comprehensive}. Conventional routers can learn expert preferences directly from node representations and connectivity features. However, relying solely on latent features may underutilize complementary structural knowledge about regional roles and disease-related connectivity patterns, which could provide additional guidance for expert selection. Recent advances in large language models (LLMs) offer opportunities to interpret structured scientific evidence and derive semantic guidance for adaptive learning~\cite{chen2026llm,li2024survey,xu2025survey}. The key challenge is to translate brain graph structures into compact, identity-aware evidence that can be interpreted by an LLM and used to complement feature-driven routing.

To address these challenges, we propose BRIDGE (Brain Regional IDentity-Guided Expert Routing), an LLM-enhanced framework that integrates brain-region structural identity with adaptive graph expert selection. BRIDGE consists of three components. First, Identity-aware Structural Tokenization (IST) converts subject-specific brain graphs into compact structural tokens that summarize topology-aware regional identities. Second, LLM-guided Semantic Prior Generation interprets these tokens together with expert descriptions and abnormal connectivity evidence to generate structured priors for expert routing and representation enhancement. Third, Prior-guided Expert Routing and Graph Learning uses these priors to adaptively assign local, global, and multi-scale graph experts to heterogeneous brain regions. Unlike approaches relying on shared inductive biases or feature-only routing, BRIDGE connects regional structural identity, semantic knowledge, and expert-specific graph learning.

The scientific motivation is to characterize not only \emph{where} functional connectivity differs but also \emph{how} a predictive graph model processes heterogeneous regional patterns. This processing-level view can motivate hypotheses about the graph inductive biases associated with different disorders, without equating model routing with biological mechanisms. Our contributions are as follows.
\begin{itemize}
\item We identify regional structural identity as an important factor for adaptive brain graph learning and propose BRIDGE, integrating structural tokenization, LLM-derived semantic priors, and heterogeneous graph expert learning.
\item We develop a two-stage semantic prior generation mechanism that converts topology-aware graph evidence into guidance for adaptive expert selection and abnormality-aware representation enhancement.
\item Experiments on two psychiatric disorder benchmarks evaluate the predictive effectiveness of BRIDGE. Through controlled ablations, semantic prior evaluation, and network-level routing analysis, we characterize model-derived regional processing preferences for disorder prediction.
\end{itemize}
\begin{figure*}[t]
\centering\includegraphics[width=0.85\textwidth]{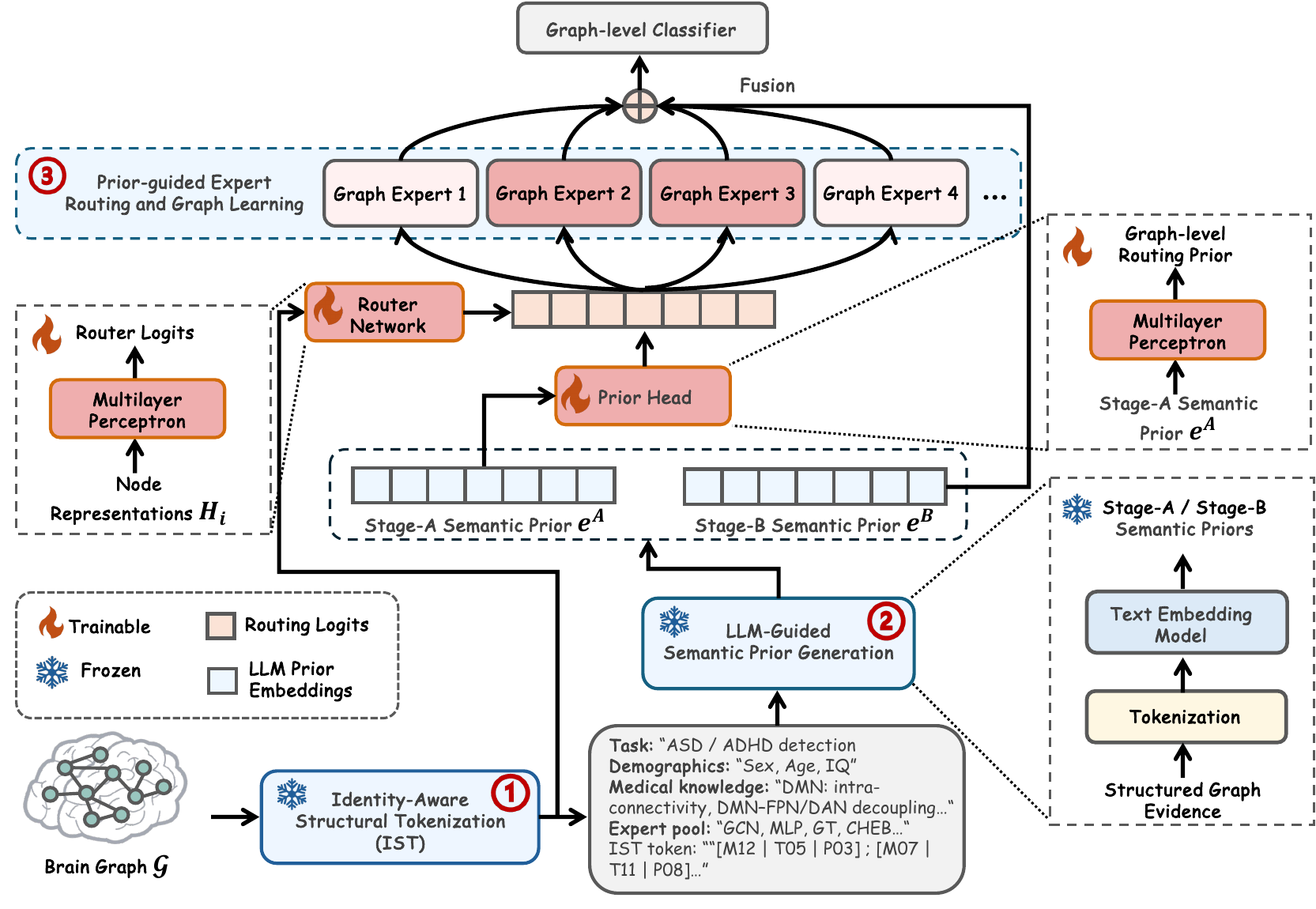}
\caption{Overview of BRIDGE. The model integrates identity-aware structural tokenization (IST), LLM-guided semantic prior generation, and prior-guided MoE graph learning for brain disorder classification.}
\Description{A brain graph is tokenized and summarized for two offline LLM stages. Stage A guides node routing to four graph experts; Stage B complements the pooled graph representation before classification.}\label{fig:framework}

\end{figure*}
\section{Related Work}
\subsection{Brain Graph Learning and LLM-Guided Brain Analysis}
% Existing brain graph learning studies have developed brain-specific architectures for disorder identification, subtype discovery, and biomarker analysis. BrainGNN~\cite{li2021braingnn} introduces ROI-aware pooling for interpretable brain graph learning, while BrainGB~\cite{cui2022braingb} provides a standardized framework for evaluating brain graph models. Learnable edge masking and frequency-enhanced self-supervised learning further improve data-efficient brain graph modeling~\cite{liu2025structure,liu2025data}. These approaches focus on graph augmentation or representation learning, rather than selecting relational inductive biases for heterogeneous regional roles. Recently, LLMs have been introduced into brain analysis through prompt learning, semantic supervision, and text--graph alignment. Representative methods, including BrainPrompt~\cite{xu2025brainprompt}, affinity-based LLM supervision~\cite{liu2024affinity}, and BrainTGA~\cite{tan2025text}, mainly utilize language information for semantic enhancement or auxiliary supervision. Different from these approaches, BRIDGE employs an LLM as an offline semantic prior generator that converts structured brain graph evidence into guidance for identity-aware expert routing and graph representation learning.
Existing brain graph learning studies have developed brain-specific architectures for disorder identification, subtype discovery, and biomarker analysis. BrainGNN~\cite{li2021braingnn} introduces ROI-aware pooling for interpretable brain graph learning, while BrainGB~\cite{cui2022braingb} provides a standardized evaluation framework. Learnable edge masking and frequency-enhanced self-supervised learning improve data-efficient brain graph modeling~\cite{liu2025structure,liu2025data}, while recent studies explore asynchronous brain dynamics~\cite{liu2026spider}. Despite these advances, the relationship between regional structural identities and suitable graph inductive biases remains underexplored. Recently, LLMs have been introduced into brain analysis through prompt learning, semantic supervision, and text--graph alignment. Representative methods, including BrainPrompt~\cite{xu2025brainprompt}, affinity-based LLM supervision~\cite{liu2024affinity}, and BrainTGA~\cite{tan2025text}, mainly utilize language information for semantic enhancement or auxiliary supervision. Although these methods incorporate anatomical or functional knowledge, they do not explicitly leverage subject-specific regional structural identities to guide the selection of graph inductive biases. In contrast, BRIDGE employs an LLM as an offline semantic prior generator that connects regional structural identities with adaptive expert routing and graph representation learning.

\subsection{Adaptive and Mixture-of-Experts Graph Learning}
MoE learning enables adaptive representation modeling by routing different inputs to specialized experts with complementary inductive biases. Recent studies have extended MoE to brain data analysis. BrainMoE~\cite{wei2026brainmoe} explores expert-based fMRI representation learning, while BrainStack~\cite{zhao2026brainstack} introduces functionally guided expert routing for EEG-based language decoding. These methods focus on representation learning or signal decoding rather than heterogeneous regional graph topology. In graph learning, GMoE~\cite{wang2023graph}, DA-MoE~\cite{yao2025moe}, and BrainMAP~\cite{wang2025brainmap} introduce adaptive routing with multiple graph experts. 
% Beyond expert routing, recent graph-based world models~\cite{yang2026world,li2026dynamic} further explore the importance of relational inductive biases in latent-state representation and dynamic prediction. 
Structured relational representations have also been explored in graph-based world modeling~\cite{yang2026world,li2026dynamic}.
However, existing graph MoE approaches typically determine expert selection from latent node or graph features, without explicitly incorporating structural roles or semantic knowledge. For brain graphs, this leaves the relationship between regional structural identity and the suitability of different graph-processing mechanisms largely unexplored. BRIDGE addresses this gap by integrating identity-aware structural tokens with LLM-derived semantic priors, enabling subject-adaptive and region-specific selection of complementary graph inductive biases.
\section{Method}
As illustrated in Figure~\ref{fig:framework}, BRIDGE integrates identity-aware tokenization, LLM prior generation, and sparse expert routing for graph-level prediction.
\subsection{Problem Formulation}
Let $\mathcal D=\{(\mathcal G_u,\mathbf a_u,y_u)\}_{u=1}^{U}$ denote a dataset of subject-level brain graphs, where $U$ is the number of subjects and $y_u$ is the diagnostic label of subject $u$. Each subject is represented as a weighted brain graph $\mathcal G_u=(\mathcal V,\mathcal E_u,\mathbf X_u)$, where $\mathcal V=\{v_i\}_{i=1}^N$ is the shared set of brain ROIs under the same atlas, $\mathcal E_u$ denotes the subject-specific connectivity structure, and $\mathbf X_u\in\mathbb R^{N\times d}$ is the subject-specific node feature matrix derived from the connectivity profile. Let $\mathbf a_u$ denote available auxiliary phenotype information. The goal is to learn a predictor $f(\mathcal G_u,\mathbf a_u)\to\hat y_u$ for psychiatric disorder classification, with phenotype information incorporated through the semantic priors.
% AUTHOR CHECK: Define topology descriptors and top-K key-node count; verify how the key-node scorer is trained and how the tokenizer is frozen.
\subsection{Identity-aware Structural Tokenization (IST)}
\begin{figure}[t]
\centering\includegraphics[width=.85\columnwidth]{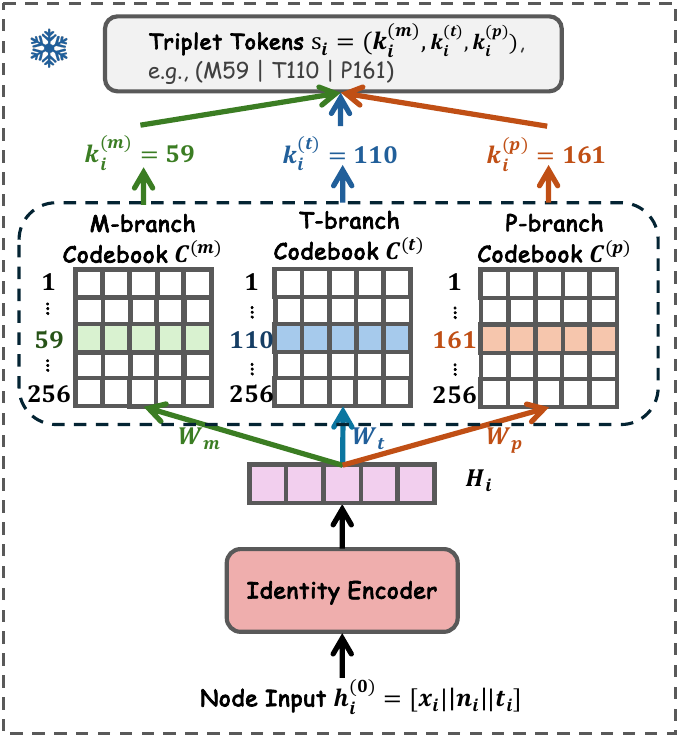}
\caption{Identity-aware structural tokenization with three independently parameterized codebooks (M/T/P).}
% AUTHOR CHECK: Relabel Motif/Topology/Position Codebook in IST.pdf to M/T/P-branch Codebook.
\Description{An identity encoder projects node input to three learned prototype spaces, producing a triplet of discrete token indices.}\label{fig:ist}
\end{figure}

The first step of BRIDGE is to provide the LLM with compact, interpretable graph structural identity. Directly exposing continuous graph representations to LLMs is challenging because they lack an explicit correspondence with interpretable regional roles. Therefore, IST transforms topology-aware regional characteristics into compact symbolic representations, as illustrated in Figure~\ref{fig:ist}.
For each node $v_i\in\mathcal V$, we concatenate its raw node feature $\mathbf x_i\in\mathbb R^{d_x}$, functional affiliation encoding $\mathbf n_i\in\mathbb R^{d_n}$, and topology descriptor $\mathbf t_i\in\mathbb R^{d_t}$: $\mathbf h_i^{(0)}=[\mathbf x_i\Vert\mathbf n_i\Vert\mathbf t_i]$. Here, $\mathbf{n}_i$ encodes functional-network affiliation, while $\mathbf{t}_i$ summarizes eight topological descriptors characterizing the regional connectivity profile. Detailed feature definitions are provided in the supplementary material. The input is mapped by an identity encoder $f_{\mathrm{id}}$ to a latent representation $\mathbf H_i=f_{\mathrm{id}}(\mathbf h_i^{(0)})\in\mathbb R^{d_h}$.

To preserve complementary structural aspects, we project $\mathbf H_i$ into three parallel branches and quantize them using separately parameterized codebooks:
\begin{equation}
\begin{split}
\mathbf s_i&=(k_i^{(m)},k_i^{(t)},k_i^{(p)}),\\
k_i^{(r)}&=\arg\min_k\|\mathbf W_r\mathbf H_i-\mathbf c_k^{(r)}\|_2^2,
\end{split}\label{eq:ist}
\end{equation}
where $r\in\{m,t,p\}$ denotes the branch, $\mathbf W_r$ is its projection head, and $\mathbf c_k^{(r)}$ is its $k$-th prototype. Each branch has 256 learnable 128-dimensional prototypes. The M/T/P names denote separate learned structural views rather than supervised motif, topology, or position labels. The factorized design allows patterns to be represented through combinations of codes instead of competing in a single assignment space. Pairwise assignment dependence is examined in Appendix~\ref{app:robust}.

To reduce redundant evidence before LLM reasoning, we compute an identity importance score $\alpha_i=\mathbf w_\alpha^\top\mathbf H_i+b_\alpha$ and retain the top-$K$ nodes, denoted by $\mathcal V_{\mathrm{key}}\subseteq\mathcal V$. The output is a compact structural abstraction consisting of node-level triplet tokens $\{\mathbf s_i\}_{i=1}^N$ and selected key nodes. These outputs are organized into a graph-level summary $\mathcal S_{\mathcal G}$, supplemented with ROI affiliations and descriptive prototype statistics. The LLM receives these summaries, not the raw codebook vectors.

The tokenizer is pretrained independently within each training fold using only its training subjects. Its objective combines reconstruction, topology preservation, and vector quantization commitment (Appendix~\ref{app:method}). The pretrained tokenizer is frozen when generating structural evidence for downstream learning. Validation and test subjects are not used to estimate the learned codebooks or their descriptive statistics.
\subsection{LLM-Guided Semantic Prior Generation}
Given the IST-derived structural summary $\mathcal{S}_{\mathcal{G}}$, BRIDGE employs an LLM to map regional structural evidence into semantic guidance for expert routing and representation enhancement. Both stages are centered on $\mathcal S_{\mathcal G}$ and supplemented with auxiliary context $\mathcal C_{\mathcal G}$, including available demographic information, node-level evidence, compact medical knowledge, and descriptions of candidate experts.

\paragraph{Stage A: structural routing prior.} Stage A focuses on structure- and role-aware expert preference. Given a structured prompt derived from $\mathcal S_{\mathcal G}$, the LLM produces
\begin{equation}
\mathcal P^A(\mathcal G)=\mathrm{LLM}_A(\mathcal S_{\mathcal G},\mathcal C_{\mathcal G}),\label{eq:stagea}
\end{equation}
where $\mathcal P^A(\mathcal G)$ summarizes graph structural characteristics and provides a preference over candidate graph experts. The response is embedded by a text embedding model $\Phi_{\mathrm{emb}}(\cdot)$: $\mathbf e^A=\Phi_{\mathrm{emb}}(\mathcal P^A(\mathcal G))$, a shared graph-level routing prior. Stage A is not asked to predict the diagnostic label.

\paragraph{Stage B: abnormality prior.} We compare the subject-specific connectivity matrix against a control reference distribution and summarize deviant connectivity patterns into an abnormal connectivity report $\mathcal A_{\mathcal G}$. In each fold, reference means and standard deviations are estimated exclusively from the training controls. The report summarizes standardized edge-wise deviations, global tail statistics, and representative abnormal connections. Conditioned on the structural summary, auxiliary context, Stage-A response, and abnormality report, the LLM produces
\begin{equation}
\begin{aligned}
\mathcal P^B(\mathcal G)&=\mathrm{LLM}_B(\mathcal S_{\mathcal G},\mathcal C_{\mathcal G},\mathcal P^A(\mathcal G),\mathcal A_{\mathcal G}),
\end{aligned}\label{eq:stageb}
\end{equation}
where $\mathcal P^B(\mathcal G)$ captures diagnosis-oriented reasoning grounded in abnormal connectivity evidence and structural context. The response is embedded as $\mathbf e^B=\Phi_{\mathrm{emb}}(\mathcal P^B(\mathcal G))$. The Stage-B textual decision is not the final diagnostic output; its response serves as auxiliary semantic evidence for the neural graph learner.

\paragraph{Complementary semantic priors.} The two priors address different learning decisions. Stage A guides how structural information should be processed before expert aggregation; Stage B complements what the routed graph representation contains after aggregation. The separation permits distinct semantic signals and injection points. This design distinguishes structural expert selection from abnormality-aware representation enhancement; a direct comparison with a single-stage shared prior remains future work. Both responses follow a structured JSON schema and are generated offline, embedded, and cached separately for each fold. Further prompt details are provided in Appendix~\ref{app:method} and \supp.
\subsection{Prior-guided Expert Routing and Graph Learning}
Given node representations $\mathbf H=\{\mathbf H_i\}_{i=1}^N$ and priors $\mathbf e^A$ and $\mathbf e^B$, BRIDGE performs graph learning through a prior-guided MoE architecture. Let $\mathcal F=\{f_1,\ldots,f_L\}$ denote $L$ graph experts. Our expert pool consists of MLP for node-wise transformation, GCN for local neighborhood aggregation, Graph Transformer (GT) for global interactions, and ChebNet (CHEB) for multi-scale spectral filtering. Unlike homogeneous experts that specialize through parameter differences within one backbone, these experts expose different architectural inductive biases. The goal is not simply to increase model capacity, but to allow heterogeneous regional patterns to access different graph-processing mechanisms. A hybrid pool containing several experts per architecture is compatible with the design but is not evaluated here.

For each node $v_i$, the router computes prior-guided routing logits:
\begin{equation}
\widetilde{\boldsymbol\ell}_i=g_{\mathrm{route}}(\mathbf H_i)+\gamma(\mathbf W_A\mathbf e^A+\mathbf b_A),\label{eq:route}
\end{equation}
where $g_{\mathrm{route}}$ is learnable, $\mathbf W_A$ and $\mathbf b_A$ project the Stage-A prior into the routing space, and $\gamma$ controls its influence. Sparse top-$k$ routing produces normalized weights $\boldsymbol\pi_i\in\mathbb R^L$. The prior contribution is shared within a subject, whereas the learned node-dependent logits allow region-specific expert preferences. Each expert is a representation transformation rather than an independent predictor. The expert-specific outputs are aggregated as
\begin{equation}
\widehat{\mathbf H}_i=\sum_{j=1}^L\pi_{i,j} f_j(\mathbf H,\mathcal G)_i .\label{eq:agg}
\end{equation}
After expert aggregation, the routed representations are pooled into $\mathbf g_{\mathcal G}=\operatorname{Pool}(\{\widehat{\mathbf H}_i\}_{i=1}^N)$. To incorporate diagnosis-oriented evidence, BRIDGE fuses $\mathbf g_{\mathcal G}$ with the Stage-B prior:
\begin{equation}
\widetilde{\mathbf g}_{\mathcal G}=\operatorname{Fuse}(\mathbf g_{\mathcal G},\mathbf W_B\mathbf e^B+\mathbf b_B),\quad
\mathbf o_{\mathcal G}=f_{\mathrm{cls}}(\widetilde{\mathbf g}_{\mathcal G}),\label{eq:fuse}
\end{equation}
where $\mathbf W_B$ and $\mathbf b_B$ are projection parameters, $\operatorname{Fuse}$ is a learnable fusion module, and $f_{\mathrm{cls}}$ produces classification scores $\mathbf o_{\mathcal G}$, from which the predicted label $\hat y$ is obtained using the decision rule. 
% AUTHOR CHECK: Confirm the classifier score format and actual cross-entropy/BCE implementation, symmetric KL smoothing/clamping, and routing regularization. CE here denotes cross-entropy evaluated on predictive scores, not hard labels.
\subsection{Optimization Objective}
BRIDGE is trained to jointly optimize graph-level diagnosis, sparse expert utilization, and consistency between LLM-derived expert preference and learned routing behavior. For a graph $\mathcal G$ with label $y$, the classification loss is $\mathcal L_{\mathrm{cls}}=\mathrm{CE}(\mathbf o_{\mathcal G},y)$. To regularize sparse routing, we introduce $\mathcal L_{\mathrm{route}}$, which encourages balanced graph-level and batch-level utilization and penalizes large routing logits (Appendix~\ref{app:method}). We further align the router with the Stage-A prior by defining
\begin{equation}
\begin{split}
\mathbf p_{\mathrm{prior}}&=\operatorname{softmax}(\mathbf W_A\mathbf e^A+\mathbf b_A),\\
\mathbf p_{\mathrm{router}}&=\frac{1}{|\mathcal V|}\sum_{v_i\in\mathcal V}\boldsymbol\pi_i .
\end{split}
\end{equation}
The prior-alignment loss is $\mathcal L_{\mathrm{prior}}=\mathrm{SKL}(\mathbf p_{\mathrm{prior}},\mathbf p_{\mathrm{router}})$, where SKL denotes symmetric KL divergence. The overall objective is
\begin{equation}
\mathcal L=\mathcal L_{\mathrm{cls}}+\lambda_{\mathrm{route}}\mathcal L_{\mathrm{route}}+\lambda_{\mathrm{prior}}\mathcal L_{\mathrm{prior}}.\label{eq:loss}
\end{equation}
The coefficients balance classification, routing regularization, and semantic alignment. Algorithmic details and complexity analysis are provided in \supp.
\section{Experiments}
\subsection{Experimental Setting}
\paragraph{Datasets.} We evaluate BRIDGE on two public resting-state functional magnetic resonance imaging (rs-fMRI) datasets: the Autism Brain Imaging Data Exchange (ABIDE)~\cite{di2014autism} and ADHD-200~\cite{adhd2012adhd}. ABIDE contains 1,035 subjects (530 ASD and 505 controls), and ADHD-200 contains 768 subjects (280 ADHD and 488 controls). The brain is parcellated into 116 ROIs using the Automated Anatomical Labeling (AAL) atlas~\cite{tzourio2002automated}. Each subject is represented by a weighted static functional connectivity (FC) graph based on Pearson correlations between ROI time series~\cite{benesty2009pearson}.
\paragraph{Baselines.} We compare against four baseline groups: foundational graph learners (GCN~\cite{kipf2017semi}, GAT~\cite{velivckovic2018graph}, GT~\cite{dwivedi2020generalization}, CHEB~\cite{defferrard2016convolutional}, and MLP); brain-specific models (BrainGNN~\cite{li2021braingnn} and BrainGB~\cite{cui2022braingb}); MoE-based approaches (GMoE~\cite{wang2023graph}, DA-MoE~\cite{yao2025moe}, and BrainMAP~\cite{wang2025brainmap}); and LLM-related models: BrainPrompt, ALBFR, and BrainTGA~\cite{xu2025brainprompt,liu2024affinity,tan2025text}.
\paragraph{Evaluation protocol.} We use five-fold stratified cross-validation, with 10\% of each training portion reserved for validation, checkpoint selection, and early stopping. The held-out fold is used exclusively for testing. Reproduced baselines use the same preprocessing, graph construction, partitions, and evaluation protocol. The IST tokenizer and training-control reference are constructed separately in each fold, without validation or test subjects. We report mean and standard deviation across five folds for accuracy (ACC), ROC-AUC (AUC), precision (PRE), and F1 score. Comparisons are restricted to the unified static-FC setting; published results using other cohorts, splits, or additional dynamic connectivity inputs are not directly comparable. Standard cross-validation may include the same acquisition sites in training and testing, and is not equivalent to unseen-site validation.
% AUTHOR CHECK: Specify actual main-table classification threshold (fixed 0.5 vs validation-ACC threshold), early-stopping criterion, and positive class / averaging for PRE and F1. Do not infer these from the separate Max-F1 run.
% AUTHOR CHECK: Verify graph sparsification, FC sign handling, self-loops, node features and actual prompt configuration from the released code.
\paragraph{Implementation details.} All experiments are implemented in PyTorch on a single NVIDIA RTX 4090 GPU. The expert pool contains GCN, MLP, GT, and CHEB, with top-$k=2$. Gemini-2.5-Flash generates the Stage-A and Stage-B responses, and \texttt{gemini-\allowbreak embedding-\allowbreak 001} embeds the responses. The generated responses and embeddings are cached per fold. Checkpoint selection is based on validation accuracy. The separate operating-point analysis contrasts a threshold of 0.5 with validation-selected Max-F1. Appendix~\ref{app:settings} reports key hyperparameters; further tuning, runtime and prompt information is provided in \supp. The prompt also uses available phenotype information (e.g., sex, age, and IQ); graph-only baseline comparisons therefore do not fully isolate the contribution of LLM processing from all auxiliary information.
\begin{table*}[t]
\centering\small
\caption{Performance (\%) on ABIDE and ADHD-200 under the unified evaluation protocol. Mean $\pm$ standard deviation across five folds. Best means are bold; second-best means are underlined.}\label{tab:main}
\setlength{\tabcolsep}{3.1pt}
\begin{tabular}{lcccccccc}\toprule
&\multicolumn{4}{c}{ABIDE}&\multicolumn{4}{c}{ADHD}\\\cmidrule(lr){2-5}\cmidrule(lr){6-9}
Model&ACC&AUC&PRE&F1&ACC&AUC&PRE&F1\\\midrule
GCN&59.81$\pm$2.43&67.15$\pm$1.84&57.61$\pm$2.35&67.99$\pm$0.96&56.07$\pm$6.40&57.13$\pm$6.01&43.24$\pm$6.62&49.41$\pm$5.28\\
GT&61.93$\pm$4.05&\underline{70.69$\pm$3.38}&61.28$\pm$5.50&67.34$\pm$3.60&53.33$\pm$4.31&59.64$\pm$4.89&41.09$\pm$3.07&49.83$\pm$4.62\\
GAT&58.84$\pm$3.73&66.13$\pm$6.51&58.86$\pm$5.62&65.30$\pm$3.68&54.24$\pm$6.62&58.71$\pm$5.12&41.92$\pm$5.42&49.17$\pm$5.72\\
MLP&\underline{63.19$\pm$2.23}&69.56$\pm$1.60&61.33$\pm$3.26&\underline{68.66$\pm$1.64}&55.81$\pm$4.15&61.10$\pm$3.83&43.00$\pm$2.86&\underline{50.83$\pm$2.99}\\
CHEB&59.90$\pm$4.92&66.09$\pm$3.56&57.79$\pm$4.42&\textbf{69.33$\pm$1.27}&57.63$\pm$3.60&62.11$\pm$3.11&44.64$\pm$2.02&\textbf{51.67$\pm$5.42}\\\midrule
BrainGNN&58.74$\pm$3.23&64.27$\pm$6.45&60.19$\pm$3.72&58.74$\pm$8.54&60.01$\pm$4.98&59.43$\pm$4.08&42.75$\pm$14.62&29.92$\pm$17.09\\
BrainGB&62.61$\pm$3.25&68.26$\pm$1.46&\underline{63.24$\pm$4.98}&60.64$\pm$7.81&62.71$\pm$2.81&62.00$\pm$2.02&49.20$\pm$6.11&42.91$\pm$4.74\\\midrule
BrainMAP&56.04$\pm$1.37&59.92$\pm$2.31&58.06$\pm$4.22&56.67$\pm$6.91&63.51$\pm$4.16&\underline{62.89$\pm$4.96}&\underline{50.99$\pm$8.30}&42.25$\pm$10.18\\
DA-MoE&56.15$\pm$4.06&57.30$\pm$4.81&56.09$\pm$3.66&59.13$\pm$6.19&62.60$\pm$1.89&48.45$\pm$3.85&21.10$\pm$22.66&11.91$\pm$19.88\\
GMoE&59.71$\pm$1.66&66.58$\pm$2.31&57.41$\pm$1.44&67.87$\pm$1.48&50.58$\pm$2.82&57.70$\pm$6.64&38.89$\pm$3.79&48.62$\pm$8.67\\\midrule
BrainPrompt&59.42$\pm$6.03&59.55$\pm$5.72&61.58$\pm$3.60&52.62$\pm$21.66&\underline{63.54$\pm$0.92}&50.98$\pm$1.88&20.42$\pm$33.63&6.53$\pm$11.86\\
BrainTGA&49.86$\pm$3.51&48.02$\pm$5.18&49.52$\pm$5.73&42.96$\pm$18.69&59.45$\pm$3.53&57.11$\pm$2.48&32.55$\pm$18.22&26.63$\pm$19.21\\
ALBFR&51.21$\pm$1.60&50.74$\pm$3.56&52.06$\pm$1.63&57.38$\pm$5.83&61.15$\pm$3.89&53.09$\pm$4.33&25.75$\pm$23.73&19.26$\pm$18.60\\\midrule
BRIDGE&\textbf{65.02$\pm$1.39}&\textbf{70.82$\pm$3.19}&\textbf{66.24$\pm$1.95}&65.46$\pm$2.95&\textbf{65.62$\pm$2.28}&\textbf{65.82$\pm$3.38}&\textbf{54.28$\pm$4.60}&47.02$\pm$4.95\\\bottomrule
\end{tabular}
\end{table*}
\subsection{Main Results}
Table~\ref{tab:main} reports comparisons on ABIDE and ADHD-200. BRIDGE achieves the highest mean ACC, AUC, and PRE on both datasets, indicating improved discrimination and a higher fraction of true positives among positive predictions at the evaluated operating point. On ABIDE, BRIDGE reaches 65.02\% ACC and 70.82\% AUC, exceeding the strongest competing baselines by 1.83 and 0.13 percentage points (pp), respectively. Its PRE of 66.24\% exceeds the next-best result by 3.00 pp. On ADHD, BRIDGE achieves 65.62\% ACC, 65.82\% AUC, and 54.28\% PRE, improving over the next-best means by 2.08, 2.93, and 3.29 pp, respectively. However, its F1 is lower than those of CHEB and MLP. Given the ADHD class imbalance (63.54\% majority-class accuracy over the cohort), AUC is particularly informative alongside threshold-dependent metrics.

To characterize cross-fold performance variability, we report descriptive 95\% confidence intervals in \supp. For ABIDE AUC, the intervals are [66.86, 74.78] for BRIDGE and [66.49, 74.89] for GT. Although BRIDGE achieves a higher mean AUC, these descriptive intervals do not establish statistical superiority; a paired comparison accounting for cross-validation dependence is needed.
\subsection{Ablation Study and Semantic Controls}
\begin{table*}[t]
\centering\small
\caption{Component ablation and additional control experiments on ABIDE and ADHD-200 (\%). Mean $\pm$ standard deviation across five folds. Best means are bold; second-best means are underlined.}\label{tab:ablate}
\setlength{\tabcolsep}{3.1pt}
\begin{tabular}{lcccccccc}\toprule
&\multicolumn{4}{c}{ABIDE}&\multicolumn{4}{c}{ADHD}\\\cmidrule(lr){2-5}\cmidrule(lr){6-9}
Variant&ACC&AUC&PRE&F1&ACC&AUC&PRE&F1\\\midrule
w/o Stage-A prior&62.42$\pm$3.44&67.76$\pm$4.31&62.49$\pm$4.88&65.38$\pm$3.09&61.59$\pm$5.85&63.22$\pm$3.56&53.11$\pm$15.64&38.67$\pm$10.41\\
w/o Stage-B prior&61.26$\pm$2.59&66.80$\pm$4.77&62.78$\pm$4.20&61.60$\pm$6.17&63.28$\pm$1.81&64.00$\pm$2.79&49.70$\pm$3.85&44.17$\pm$9.43\\
w/o both priors&62.71$\pm$3.97&\underline{69.63$\pm$3.94}&63.22$\pm$5.27&65.15$\pm$3.54&\underline{64.71$\pm$2.13}&\underline{64.11$\pm$1.18}&52.29$\pm$3.57&\underline{46.35$\pm$5.42}\\
w/o Identity&\underline{63.67$\pm$1.82}&68.14$\pm$3.65&63.43$\pm$2.91&\textbf{66.23$\pm$1.83}&64.58$\pm$3.42&60.66$\pm$5.26&\textbf{54.41$\pm$7.62}&34.87$\pm$13.71\\\midrule
IST-MLP&60.68$\pm$2.12&66.82$\pm$5.17&61.44$\pm$7.15&64.20$\pm$5.41&63.93$\pm$4.84&63.43$\pm$1.89&53.91$\pm$4.98&39.70$\pm$5.21\\
Weighted fusion&62.13$\pm$3.14&67.37$\pm$4.18&\underline{63.82$\pm$5.03}&65.17$\pm$4.07&64.63$\pm$4.28&62.81$\pm$5.08&53.96$\pm$4.71&40.23$\pm$12.11\\\midrule
BRIDGE&\textbf{65.02$\pm$1.39}&\textbf{70.82$\pm$3.19}&\textbf{66.24$\pm$1.95}&\underline{65.46$\pm$2.95}&\textbf{65.62$\pm$2.28}&\textbf{65.82$\pm$3.38}&\underline{54.28$\pm$4.60}&\textbf{47.02$\pm$4.95}\\\bottomrule
\end{tabular}
\end{table*}
\subsubsection{Effect of Main Components.} We examine the contributions of IST and the two semantic priors using four variants that retain MoE routing: w/o Stage-A prior removes semantic routing guidance; w/o Stage-B prior removes abnormality-aware enhancement; w/o both priors removes both LLM-derived inputs; and w/o Identity replaces identity-aware tokens with identity-agnostic graph evidence while retaining both LLM stages. Table~\ref{tab:ablate} shows that removing either prior individually decreases ACC and AUC on both datasets. Removing identity-aware tokenization decreases AUC by 2.68 pp on ABIDE and 5.16 pp on ADHD, supporting the use of regional structural evidence. The no-prior model is already competitive; adding both priors improves ACC/AUC by 2.31/1.19 pp on ABIDE and 0.91/1.71 pp on ADHD. ABIDE is more sensitive to removing Stage-B guidance among the prior ablations, whereas ADHD shows its largest AUC reduction when removing structural identity. The non-monotonic prior ablations suggest that the contributions of the two stages may interact. These results highlight the complementary value of semantic priors in identity-aware graph learning.
\subsubsection{Effect of Adaptive Expert Routing.} 
\begin{figure}[t]
\centering\includegraphics[width=\columnwidth]{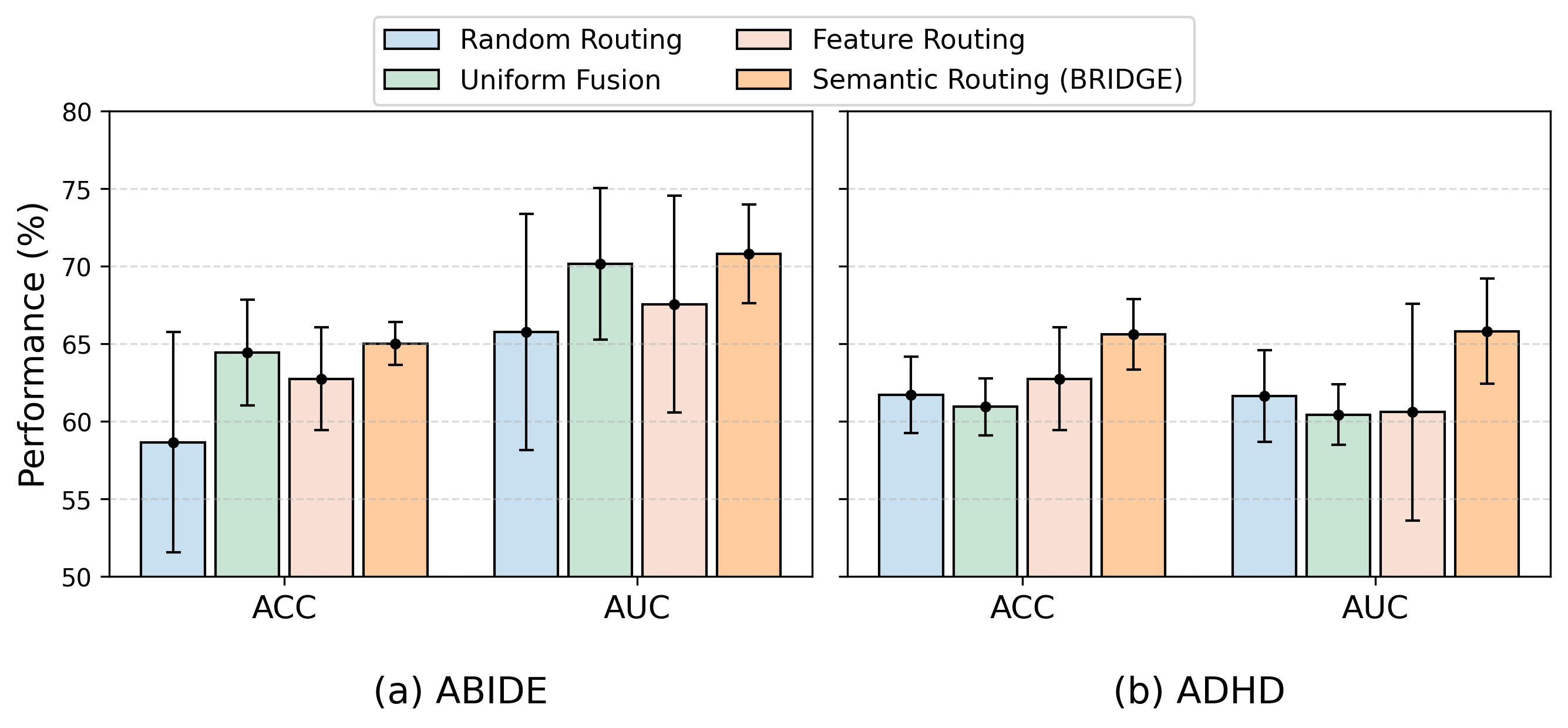}
\caption{Comparison of expert routing strategies on ABIDE and ADHD-200. Learnable weighted fusion is reported in Table~\ref{tab:ablate}.}\Description{Bar charts compare random, uniform, feature-driven, and semantic routing on ABIDE and ADHD.}\label{fig:routing}
\vspace{-15pt}
\end{figure}

To distinguish adaptive routing from expert aggregation, we retain Stage-B enhancement and compare random routing, uniform fusion, and feature-driven routing. Random routing randomly selects experts, uniform fusion assigns equal weights, and feature-driven routing learns node-dependent weights without Stage-A guidance. Figure~\ref{fig:routing} shows higher mean ACC/AUC for semantic routing in the routing-strategy comparison. In the component ablations in Table~\ref{tab:ablate}, removing Stage-A guidance reduces AUC by 3.06 pp on ABIDE and 2.60 pp on ADHD. We further compare learnable weighted fusion, which optimizes global softmax weights shared across subjects and ROIs. BRIDGE improves ACC, AUC, PRE, and F1 by 2.89/3.45/2.42/0.29 pp on ABIDE and 0.99/3.01/0.32/6.79 pp on ADHD, respectively. These comparisons support adaptive expert selection beyond fixed or learned global expert aggregation.
% AUTHOR CHECK: Reconcile Figure 4 with the actual routing-strategy run and Table 2; recover random/uniform F1 from the original predictions before updating the chart. If runs differ, state this explicitly in the caption. Update caption if weighted fusion is added to the plot.
\subsubsection{Utility of LLM-Guided Semantic Priors.} IST-MLP directly maps the M/T/P structural codes used in Stage A without LLM-based semantic mapping. BRIDGE improves ACC/AUC by 4.34/4.00 pp on ABIDE and 1.69/2.39 pp on ADHD, with an F1 gain of 7.32 pp on ADHD. To assess dependence on explicit prompt rules, a simplified Stage-A prompt retains structural evidence and basic expert mechanisms but removes detailed network-specific mappings and expert-preference rules. The full prompt improves ACC/AUC by 1.87/3.39 pp on ABIDE and 2.06/3.34 pp on ADHD (Appendix~\ref{app:robust}), indicating the utility of structured domain guidance. Standalone Stage-B predictions yield near-chance AUC (52.01\% on ABIDE and 50.34\% on ADHD), supporting the auxiliary-prior design rather than direct LLM classification. These controls support semantic-guided graph learning but do not isolate LLM reasoning from auxiliary phenotype and abnormality information; IST-MLP matches structural codes rather than all prompt inputs.

\subsubsection{Precision--Recall Operating Point.} To examine whether the lower F1 scores reflect the decision threshold, we additionally evaluate average precision (AP) and validation-selected Max-F1 thresholding. Each threshold is selected on validation data and applied unchanged to its held-out test fold. Appendix Table~\ref{tab:threshold} reports both operating points using identical test scores from a separate run. BRIDGE achieves threshold-independent AP of 69.05\% and 51.04\% on ABIDE and ADHD, respectively. Validation-selected thresholding improves F1 from 63.44\% to 66.61\% on ABIDE and from 46.24\% to 53.61\% on ADHD. Recall increases from 68.68\% to 81.51\% on ABIDE and from 40.00\% to 81.43\% on ADHD, while ADHD precision decreases from 57.48\% to 40.76\%. Thus, the precision--recall trade-off is partly operating-point dependent and can be adjusted without retraining.

\subsubsection{Sensitivity of Semantic Priors.} Reordering the experts yields 98\% top-1 agreement and Kendall's $\tau=0.86$ on ABIDE, and 85\% and $\tau=0.82$ on ADHD. In contrast, different LLM families can produce markedly different semantic preferences. In a 20-subject ADHD pilot, Gemini-2.5-Flash and GPT-5.4-nano agree on only 35\% of Stage-A top-1 choices and 35\% of Stage-B decisions. Downstream ADHD AUC is 64.51\%, 65.17\%, and 65.82\% for Qwen-3.6-Plus, GPT-5.4-nano, and Gemini-2.5-Flash, respectively. The relatively similar downstream scores despite divergent raw priors distinguish predictive performance from prior-level agreement. These results assess sensitivity to expert ordering and backend choice, but do not establish robustness to arbitrary prompts or stochastic generations.
\subsection{Exploratory Disease-Sensitive Routing}
\begin{figure*}[t]
\centering
\begin{subfigure}[t]{0.245\linewidth}\centering\includegraphics[width=\linewidth]{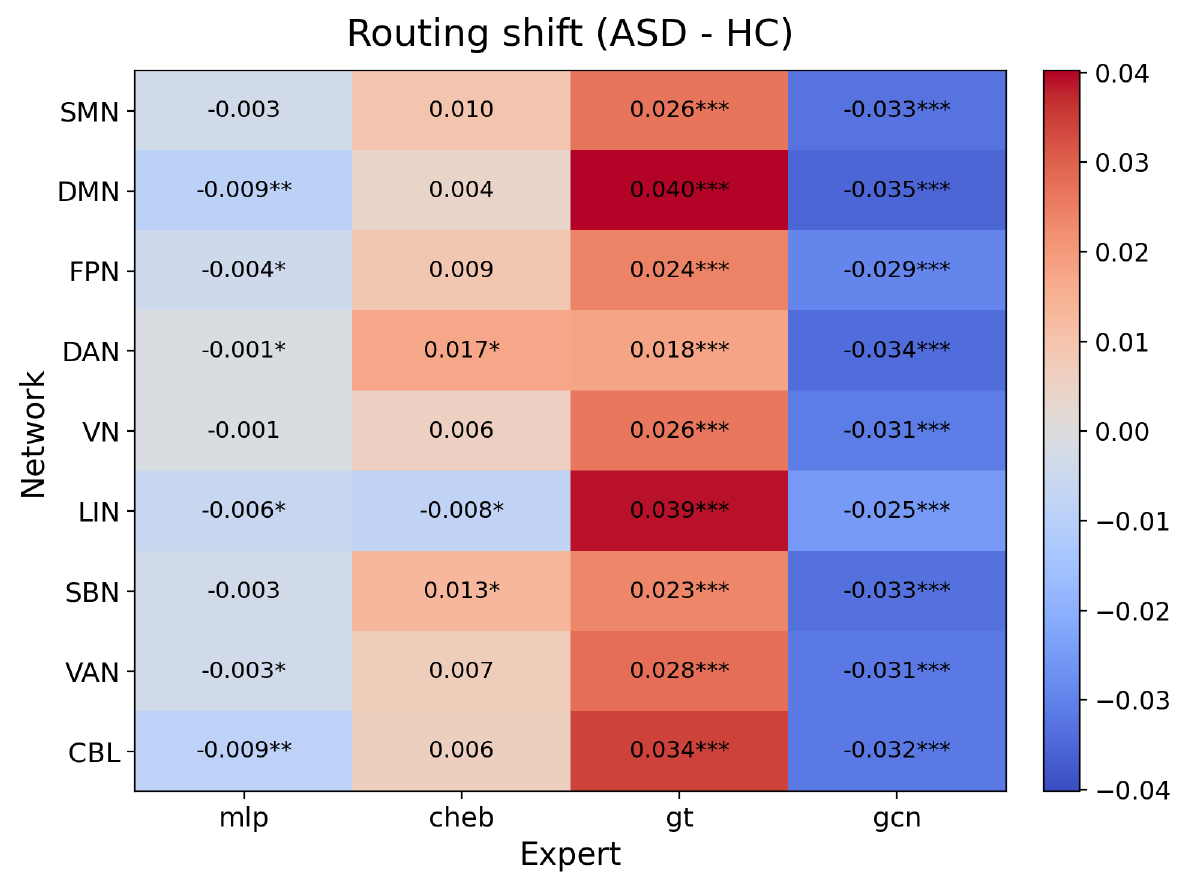}\caption{ABIDE: routing shifts}\end{subfigure}\hfill
\begin{subfigure}[t]{0.245\linewidth}\centering\includegraphics[width=\linewidth]{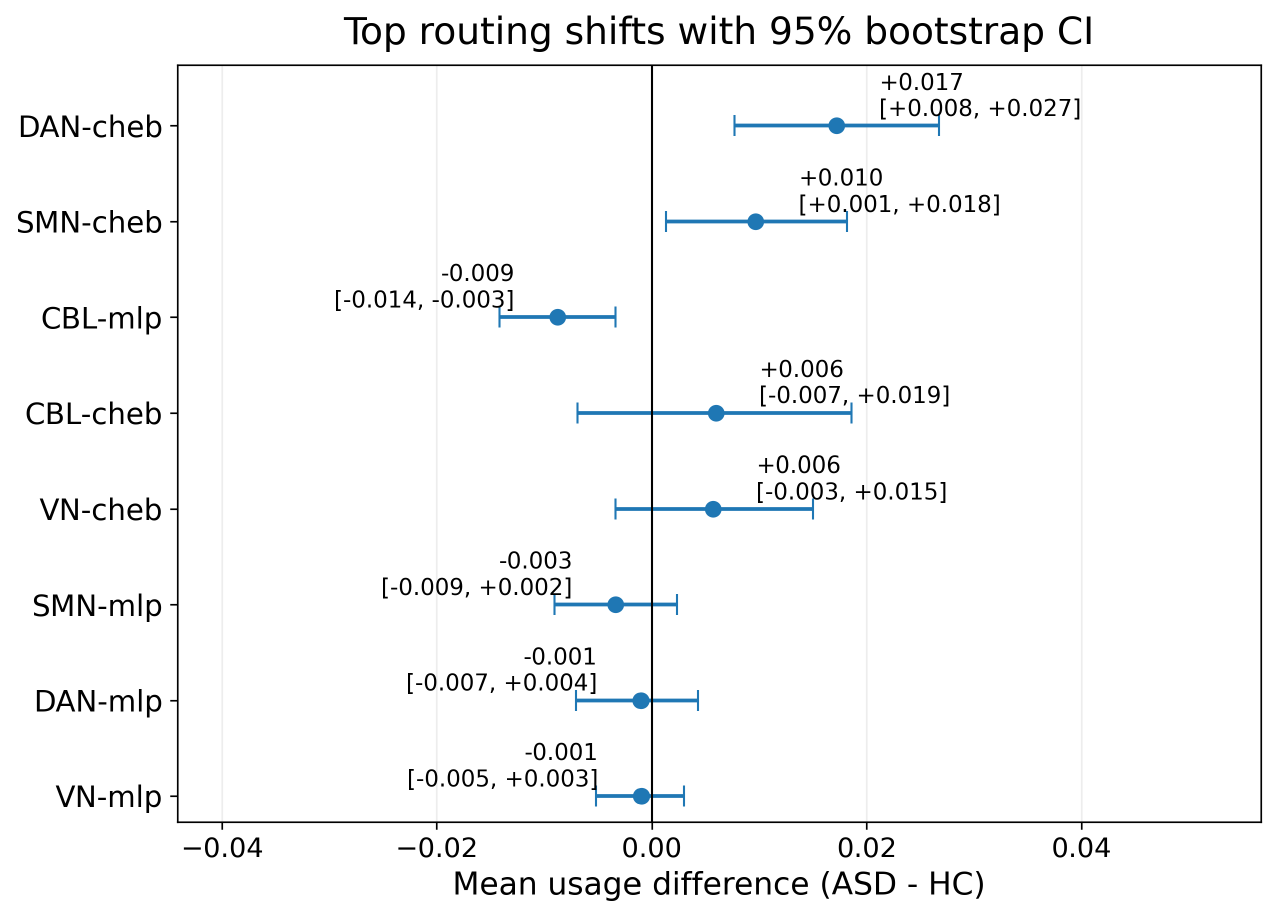}\caption{ABIDE: top routing}\end{subfigure}\hfill
\begin{subfigure}[t]{0.245\linewidth}\centering\includegraphics[width=\linewidth]{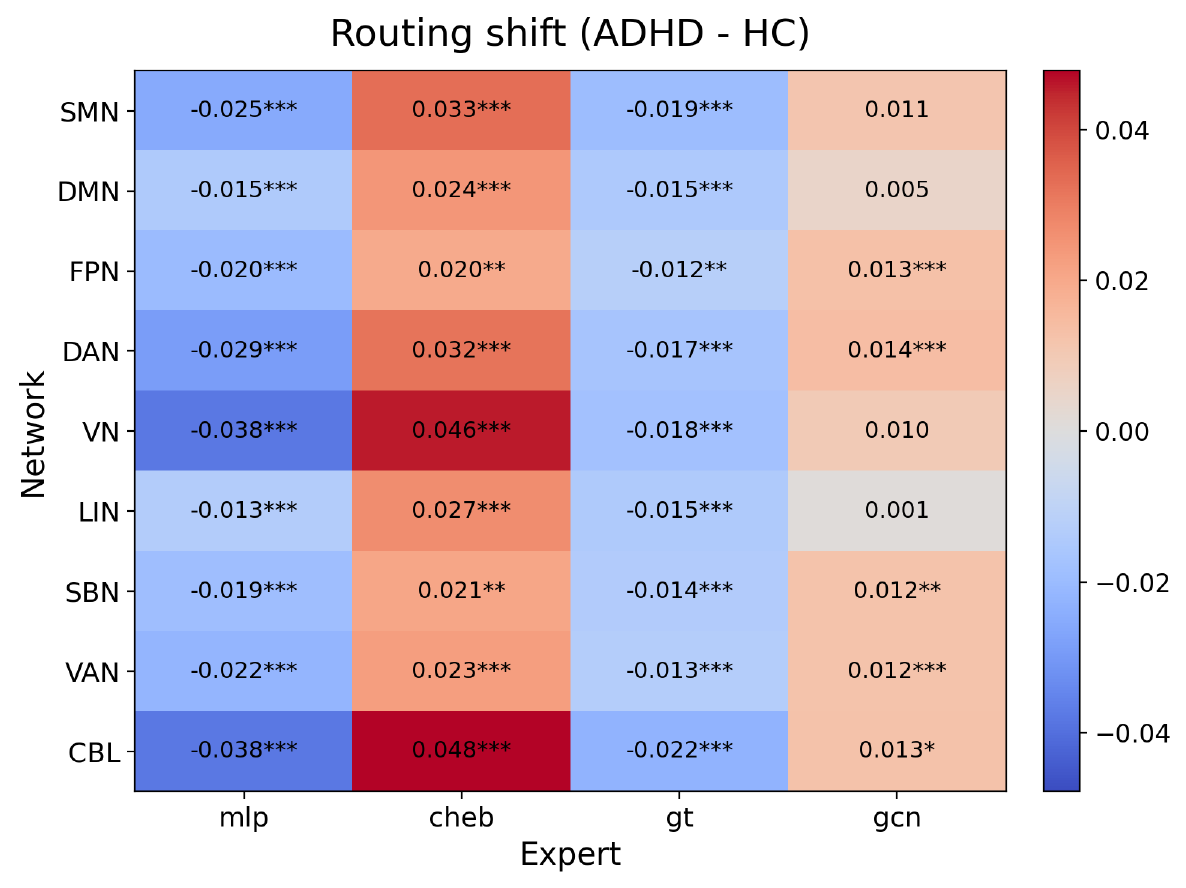}\caption{ADHD: routing shifts}\end{subfigure}\hfill
\begin{subfigure}[t]{0.245\linewidth}\centering\includegraphics[width=\linewidth]{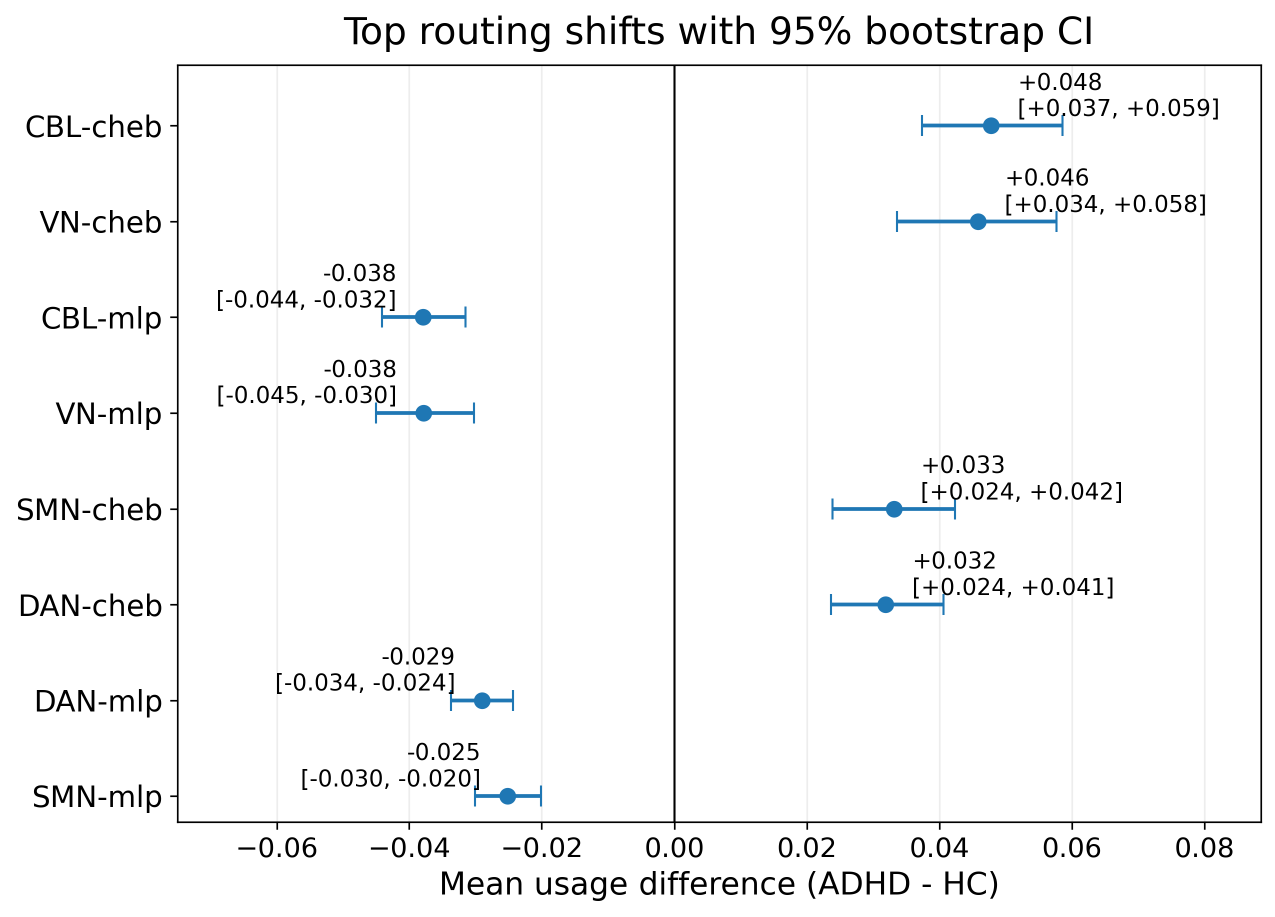}\caption{ADHD: top routing}\end{subfigure}
\caption{Exploratory patient--control routing shifts among correctly classified subjects. Heatmaps show routing differences; accompanying plots show the largest shifts with bootstrap confidence intervals.}\Description{ABIDE and ADHD routing shift heatmaps and largest shifts with bootstrap confidence intervals.}\label{fig:shifts}
\end{figure*}
To examine whether the router exhibits structured expert specialization, we first analyze routing across functional networks among correctly classified held-out subjects. We compute each subject's mean routing probability for each expert within a network, and compare patients and healthy controls (HC). Figure~\ref{fig:shifts} summarizes the differences. Network abbreviations are VN (Visual), SMN (Sensorimotor), DAN (Dorsal Attention), VAN (Ventral Attention), DMN (Default Mode), CBL (Cerebellar), LIN (Limbic), FPN (Frontoparietal), and SBN (Subcortical).

On ABIDE, ASD subjects generally receive higher GT routing weights across functional networks, accompanied by decreases in GCN and selective increases in CHEB. On ADHD, changes are more localized: routing shifts away from MLP and GT and toward CHEB, with GCN increases in several networks. The strongest observed changes appear in CBL and VN. These trends are broadly compatible with prior studies of distributed functional abnormalities in ASD~\cite{ilioska2023connectome,park2024connectome,park2024delineating} and ADHD~\cite{loo2024translating,yu2023meta}. From a modeling perspective, they motivate a hypothesis that predictive ASD connectivity patterns may benefit from broader long-range processing, whereas ADHD patterns may benefit from localized multi-scale processing. These are model-derived hypotheses, not claims that the brain itself implements the corresponding expert operations.
% AUTHOR CHECK: Reconcile ADHD full-cohort N=768 in rebuttal vs N=767 in classification before reporting a full-cohort sample count.
\paragraph{Full-cohort statistical validation.} Conditioning on correct predictions may introduce selection bias. To assess whether routing differences extend beyond successful model decisions, we additionally analyze all held-out subjects without conditioning on correctness. For 36 network--expert pairs per dataset, we use two-sided Mann--Whitney $U$ tests~\cite{mann1947test}, rank-biserial effect sizes, 95\% bootstrap confidence intervals and Benjamini--Hochberg FDR correction~\cite{benjamini1995controlling}. Table~\ref{tab:fdr} shows that no comparison survives FDR correction in either cohort. The largest reported full-cohort shifts are also small and their confidence intervals include zero. Consequently, the correct-only routing trends should be interpreted as exploratory patterns of successful classification rather than statistically established disease-related population effects. Fold-wise consistency (Appendix~\ref{app:visual}) provides complementary descriptive evidence, not a substitute for corrected significance.
\begin{table}[t]
\centering\small
\caption{Full-cohort routing analysis. Shift is patient minus HC in percentage points; $r_{rb}$ is rank-biserial effect size. No pair survives FDR.}\label{tab:fdr}
\setlength{\tabcolsep}{3pt}
\begin{tabular}{lcc}\toprule
&ABIDE&ADHD\\\midrule
Largest shift&DMN--GT&CBL--GCN\\
Shift (pp)&+1.16&+0.33\\
$r_{rb}$&+0.036&+0.034\\
95\% CI&[$-0.03$, 2.36]&[$-0.63$, 1.34]\\
FDR-significant&0/36&0/36\\
Minimum $q$&0.349&0.963\\\bottomrule
\end{tabular}
\vspace{-15pt}
\end{table}
\paragraph{Anatomically structured prediction sensitivity.} As a complementary model-level analysis on ADHD, we suppress individual expert contributions within predefined networks and compare the absolute change in predicted disease probability with ROI-count-matched random interventions (200 random interventions per combination per fold). For the graph-expert variant without identity embeddings or LLM priors, CBL--GCN and VN--CHEB zeroing produces 1.86$\times$ and 1.92$\times$ the corresponding random-control changes; these directions are consistent across all five folds. Detailed intervention results are reported in \supp. AUC changes are small. This intervention characterizes the underlying heterogeneous expert architecture rather than the full BRIDGE model; it does not demonstrate the faithfulness of LLM-guided routing or causal neural mechanisms.
Unlike interpretation approaches centered on ROI or connection importance, BRIDGE provides a complementary processing-level perspective by characterizing the graph inductive biases associated with regional connectivity patterns. The routing observations motivate testable hypotheses about how different relational modeling mechanisms contribute to disorder prediction.
\subsection{Qualitative Analysis of Hierarchical LLM Reasoning}
\begin{figure*}[t]
\centering\includegraphics[width=.95\textwidth]{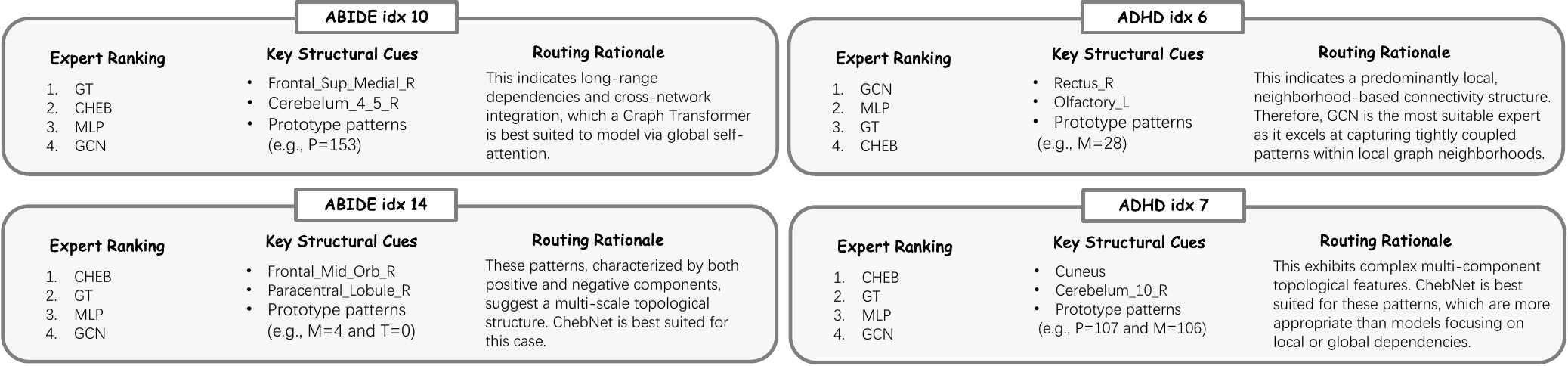}
\caption{Representative Stage-A LLM reasoning on ABIDE and ADHD. Rankings are generated semantic guidance, not independent biological validation.}\Description{Four cases show expert rankings, structural cues, and generated routing rationales.}\label{fig:stagea}
\end{figure*}
\begin{figure*}[t]
\centering\includegraphics[width=.95\textwidth]{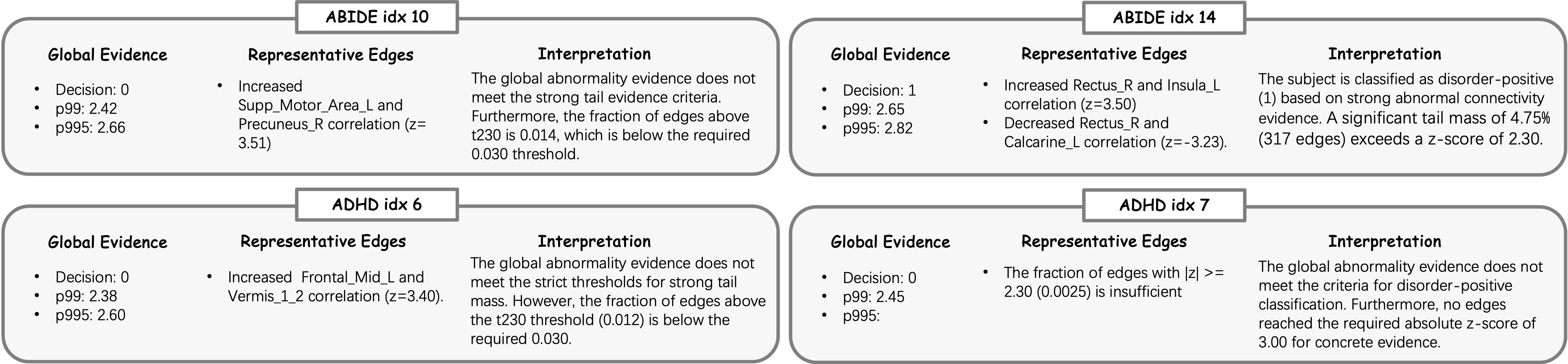}
\caption{Examples of Stage-B LLM reasoning on ABIDE and ADHD. The generated decisions are auxiliary evidence, not final classifier predictions.}\Description{Four cases show global abnormality statistics, representative edges, and generated interpretations.}\label{fig:stageb}

\end{figure*}
We examine stage-specific semantic priors generated from structural tokens, connectivity abnormalities, and auxiliary subject context. $M$, $T$, and $P$ denote the three codebook indices, while $p99$ and $p995$ are the 99th and 99.5th percentiles of absolute standardized connectivity deviations $|z|$. The notation \texttt{t230} denotes the threshold $|z|\geq2.30$. Detailed definitions are provided in \supp.

\paragraph{Stage-A: Structure-aware expert preference.} Figure~\ref{fig:stagea} illustrates how the LLM associates local, distributed, and multi-scale structural patterns with GCN, GT, and CHEB, respectively. These rationales connect regional structural evidence with expert suitability without independently validating biological interpretations.

\paragraph{Stage-B: Abnormality-aware semantic reasoning.} Figure~\ref{fig:stageb} shows that Stage B considers abnormality magnitude, tail mass, and representative edges rather than isolated outliers. Its responses provide auxiliary semantic evidence for graph representation enhancement rather than final predictions. Additional cases are provided in \supp.

\paragraph{Structural prototype interpretation.} Appendix~\ref{app:visual} reveals diverse prototype utilization and distinct network and topology profiles across IST branches. Together with the MI/NMI analysis, these post-hoc observations support the use of factorized structural tokens for semantic guidance.
\subsection{Computational Efficiency}
The reported neural model size of BRIDGE is 806.5K parameters, compared with 3597.0K for BrainPrompt. Training requires $2.16\pm0.40$ and $1.90\pm0.05$ seconds per epoch on ABIDE and ADHD, respectively, comparable to BrainGNN and BrainPrompt. With cached semantic priors, inference takes $4.15\pm0.01$ and $5.90\pm0.02$ ms per sample, with peak GPU memory of approximately 2.28 GB. Sparse top-$k$ routing restricts each ROI to two nonzero expert weights, but actual computational savings depend on expert execution.

In a 20-subject pilot, Gemini-2.5-Flash consumes approximately 14,030 and 18,549 tokens per subject for Stage A and Stage B, respectively. Caching the priors avoids repeated LLM calls during training; unseen subjects still incur prior generation and embedding costs. BRIDGE therefore offers comparable training time to several brain-specific baselines at the expense of increased inference and memory costs. Detailed comparisons and complexity analysis are provided in \supp.
% AUTHOR CHECK: Confirm whether the reported 806.5K parameters include the frozen IST tokenizer; they exclude the external LLM.
\section{Conclusion}
We presented BRIDGE, an identity-aware brain graph learning framework integrating structural tokenization, LLM-guided semantic priors, and heterogeneous graph expert routing. By connecting regional structural identities with complementary graph inductive biases, BRIDGE enables adaptive representation learning beyond conventional feature-driven routing. Experiments on ABIDE and ADHD-200 demonstrate competitive predictive performance, while controlled ablations support the contributions of structural identity, semantic guidance, and adaptive expert selection. Network-level routing and prototype analyses further provide an exploratory processing-level perspective on heterogeneous brain connectivity patterns. These findings highlight the potential of combining structural evidence and semantic guidance for interpretable brain graph learning. Future work will investigate more reliable semantic priors, information-matched controls, and external cohort validation.
\section{Limitations and Ethical Considerations}
First, BRIDGE depends on the knowledge, reasoning behavior, and instruction-following capability of its LLM backend. Although the LLM serves as an offline semantic prior generator, unreliable generations may affect expert routing and representation enhancement. Cross-backend disagreement and prompt sensitivity warrant further validation, while incorporating phenotype information requires information-matched controls and subgroup fairness evaluation. Second, offline inference introduces computational and storage costs, particularly for larger cohorts or higher-resolution parcellations. Third, evaluation is limited to two public multi-site rs-fMRI cohorts, and standard cross-validation does not establish generalization to unseen sites or clinical populations. Data-centric graph adaptation~\cite{liu2025test} offers a potential direction for addressing unseen-site distribution shifts. Finally, functional connectivity reflects statistical associations rather than causal interactions, and neither routing preferences nor generated explanations constitute validated biomarkers. Limited recall at the original operating point may also restrict screening applications.

This study uses public de-identified neuroimaging data. The LLM receives structured graph summaries and available phenotype attributes rather than raw scans, subject identifiers, or diagnostic labels. Responsible use requires adherence to original data-access and consent conditions, appropriate institutional governance for secondary analysis and external API processing, and mitigation of re-identification and demographic bias risks. BRIDGE is intended for research and exploratory hypothesis generation, not autonomous diagnosis. Clinical translation requires independent validation, calibration, privacy safeguards, and qualified expert oversight.
\section{Generative AI Usage}
Generative AI was used for English editing, manuscript organization, LaTeX troubleshooting, and generating the structured semantic priors described in the method. No data or experimental results were fabricated using AI. The authors are responsible for verifying all AI-assisted content and scientific conclusions.
\begin{acks}
Shuo Yu's work is partially supported by the National Natural Science Foundation of China (No. 62576075).
\end{acks}
\clearpage
\bibliographystyle{ACM-Reference-Format}
\bibliography{mybib}
\appendix
\begin{figure*}[!t]
\centering
\IfFileExists{figures/hparam_all_horizontal.pdf}{%
\includegraphics[width=.86\textwidth]{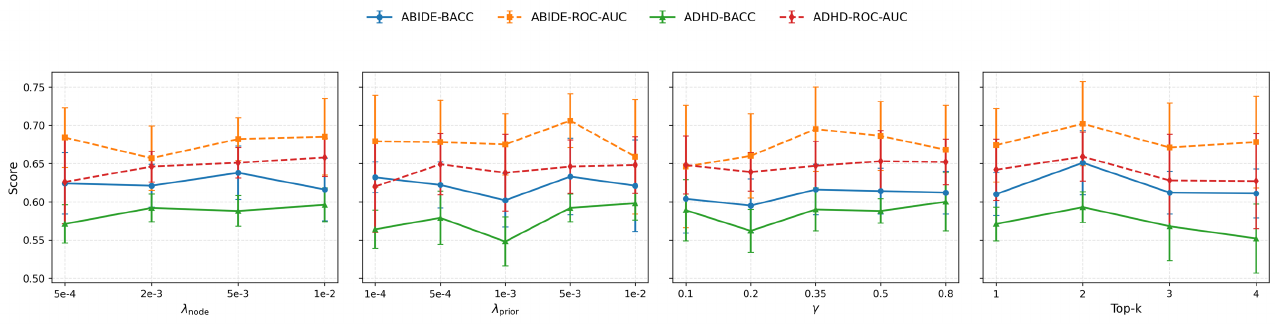}%
}{%
\includegraphics[width=.215\textwidth]{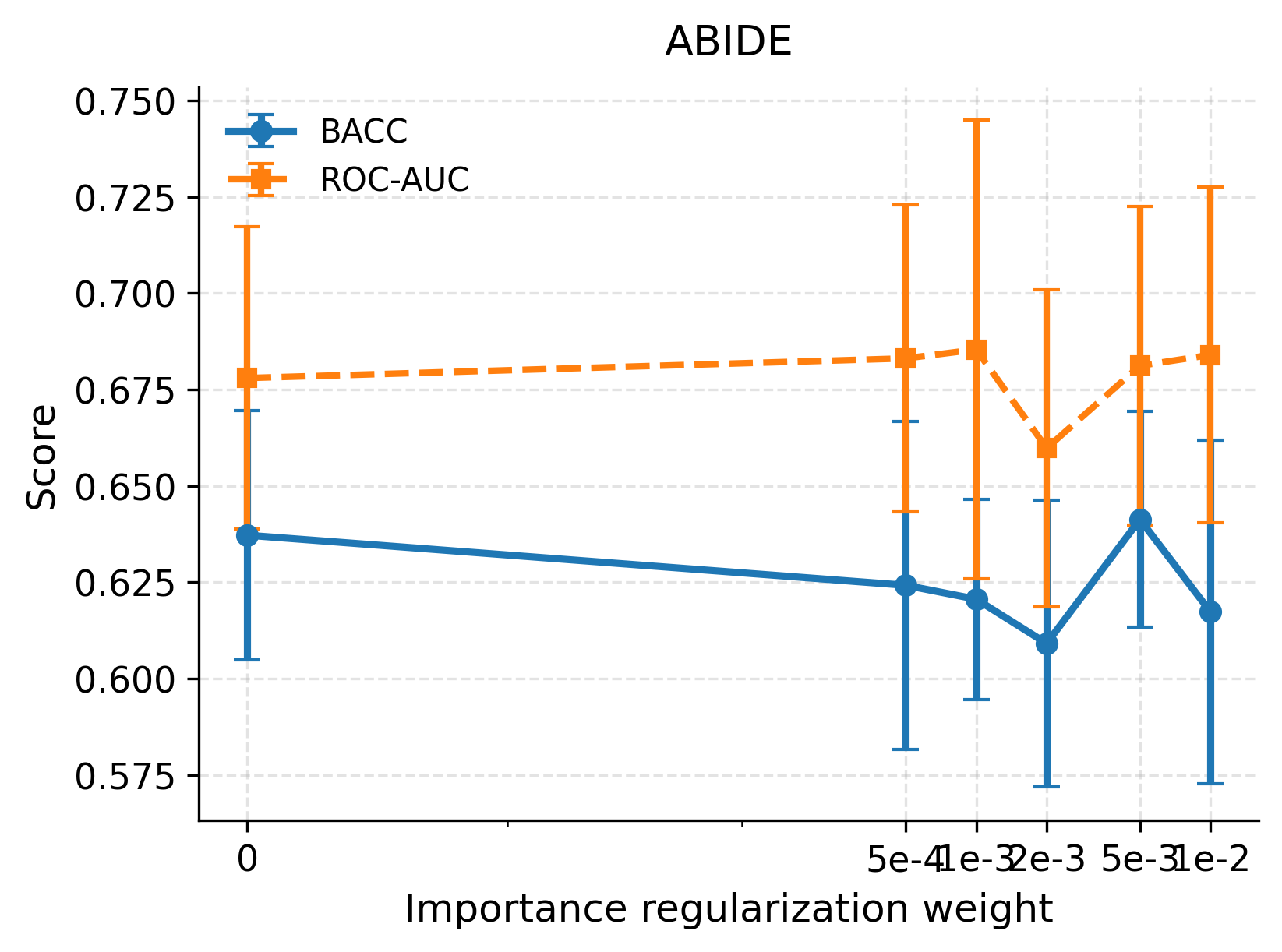}\includegraphics[width=.215\textwidth]{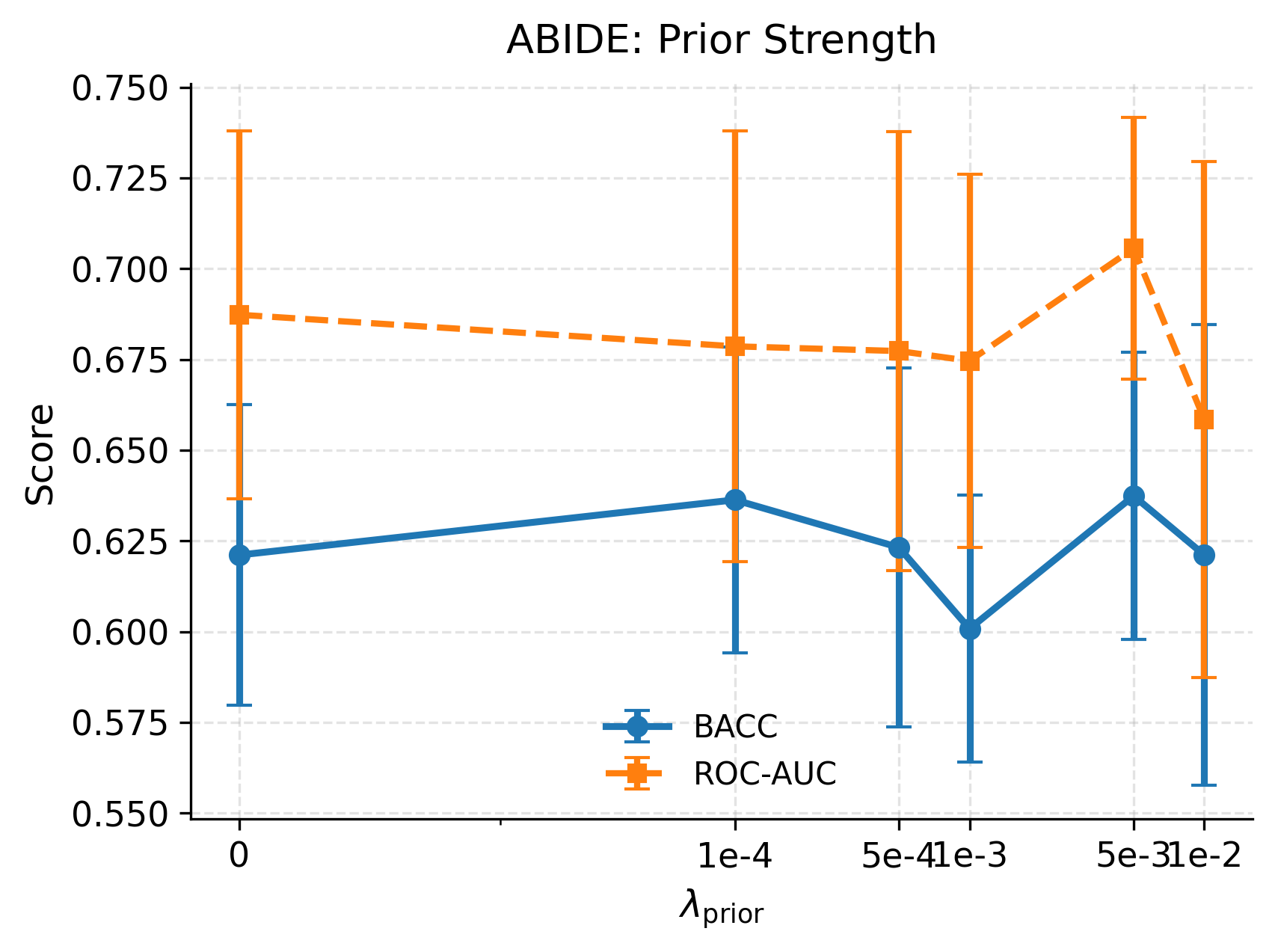}\includegraphics[width=.215\textwidth]{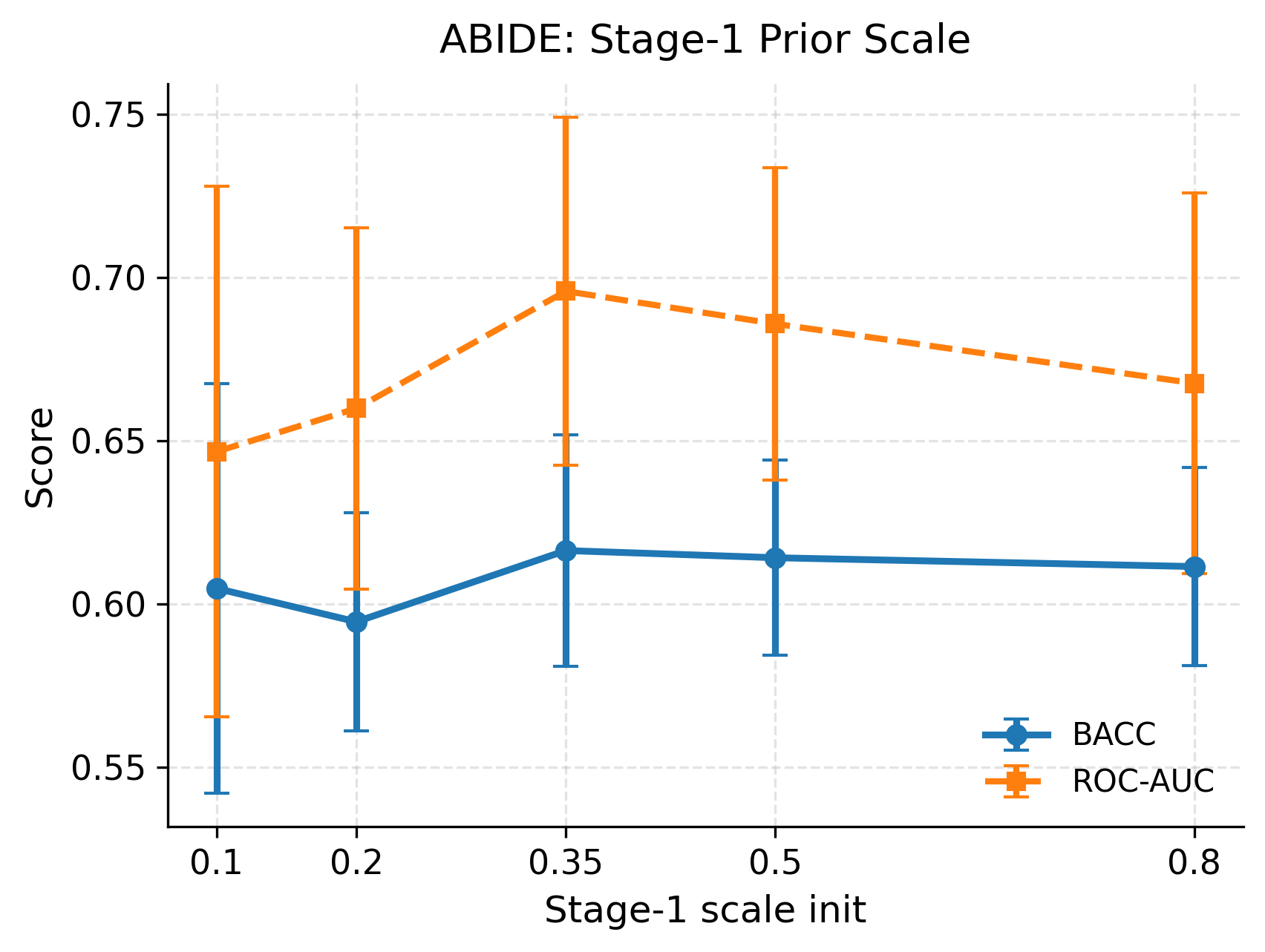}\includegraphics[width=.215\textwidth]{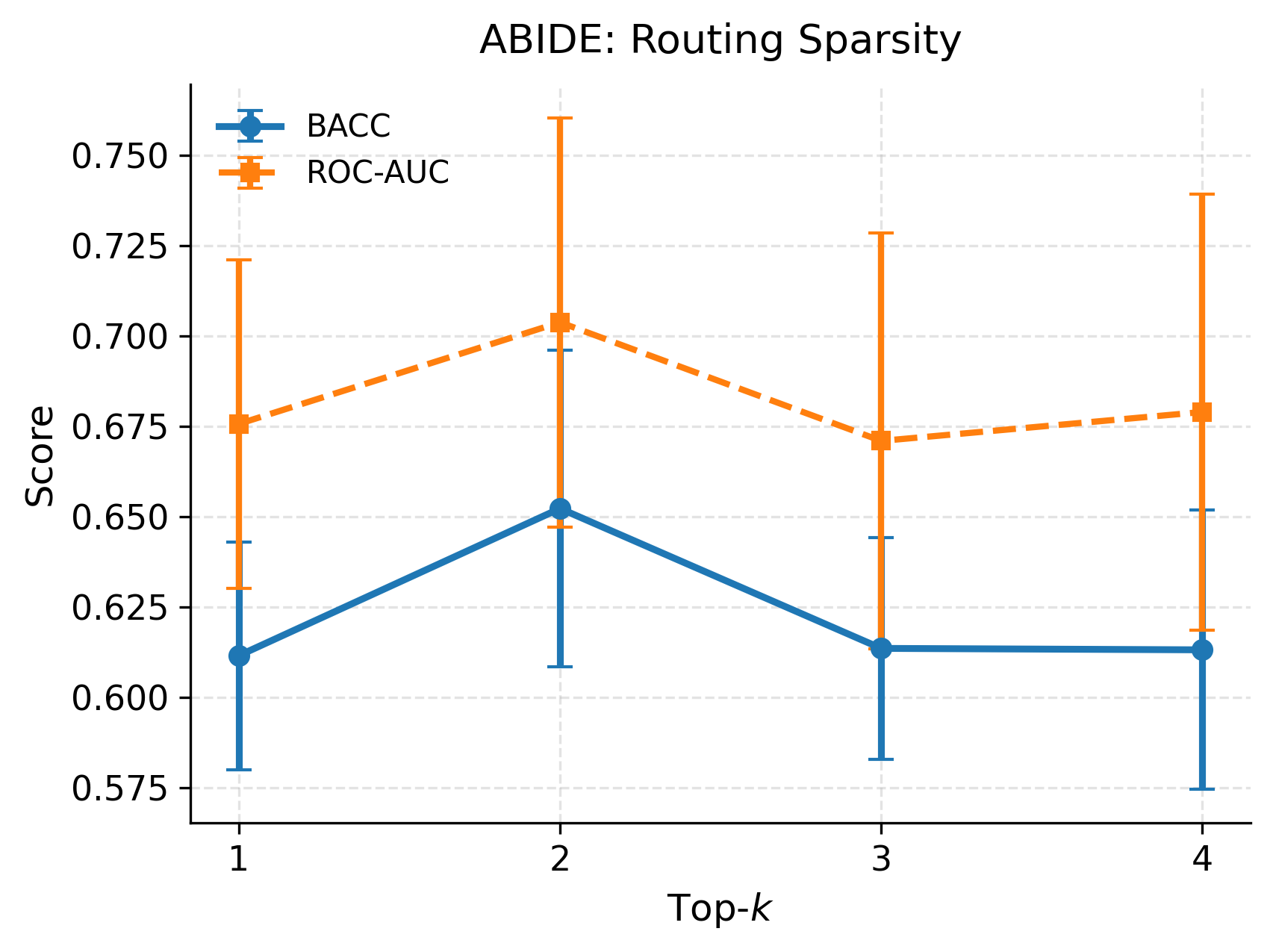}\\
\includegraphics[width=.215\textwidth]{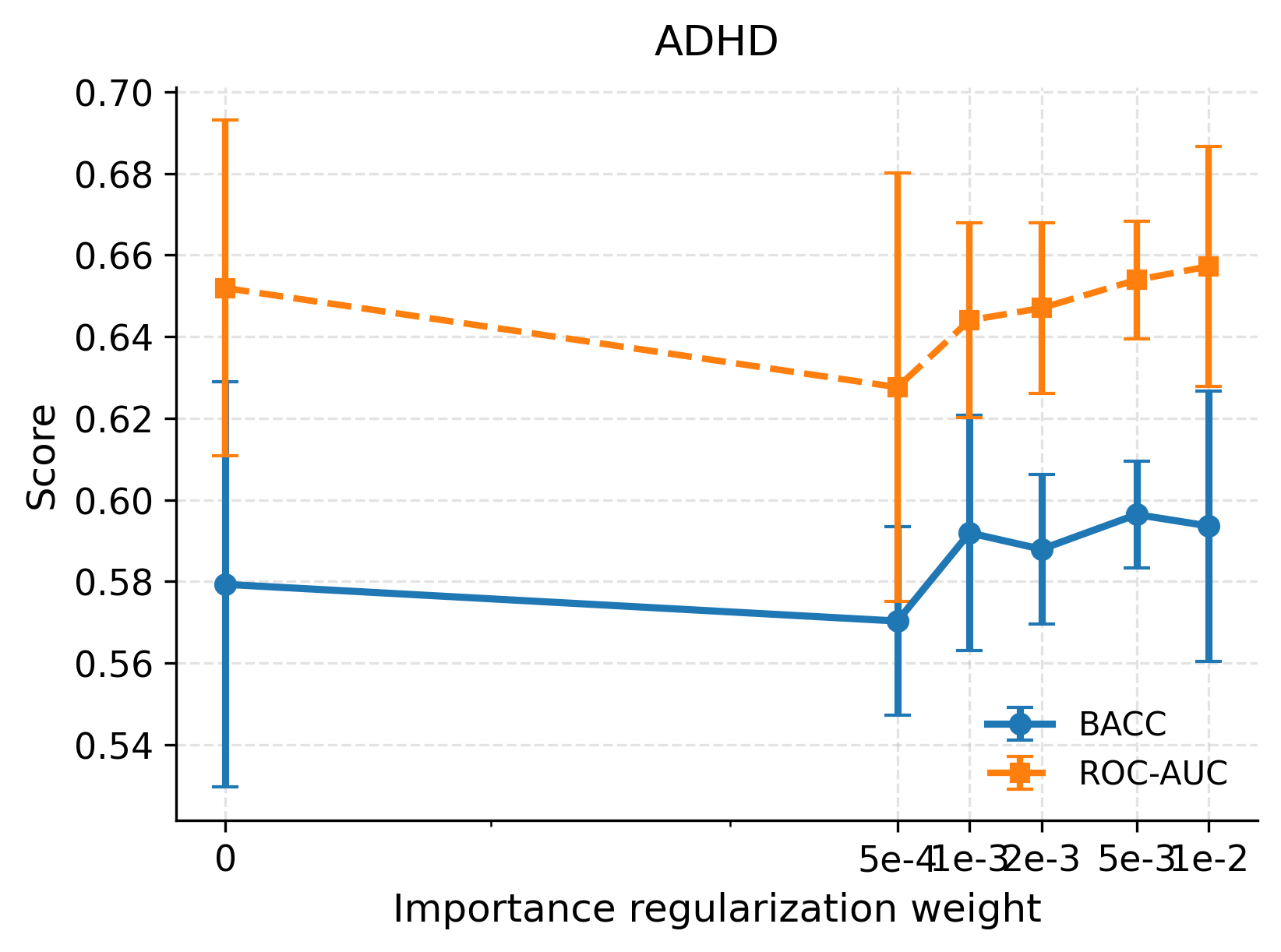}\includegraphics[width=.215\textwidth]{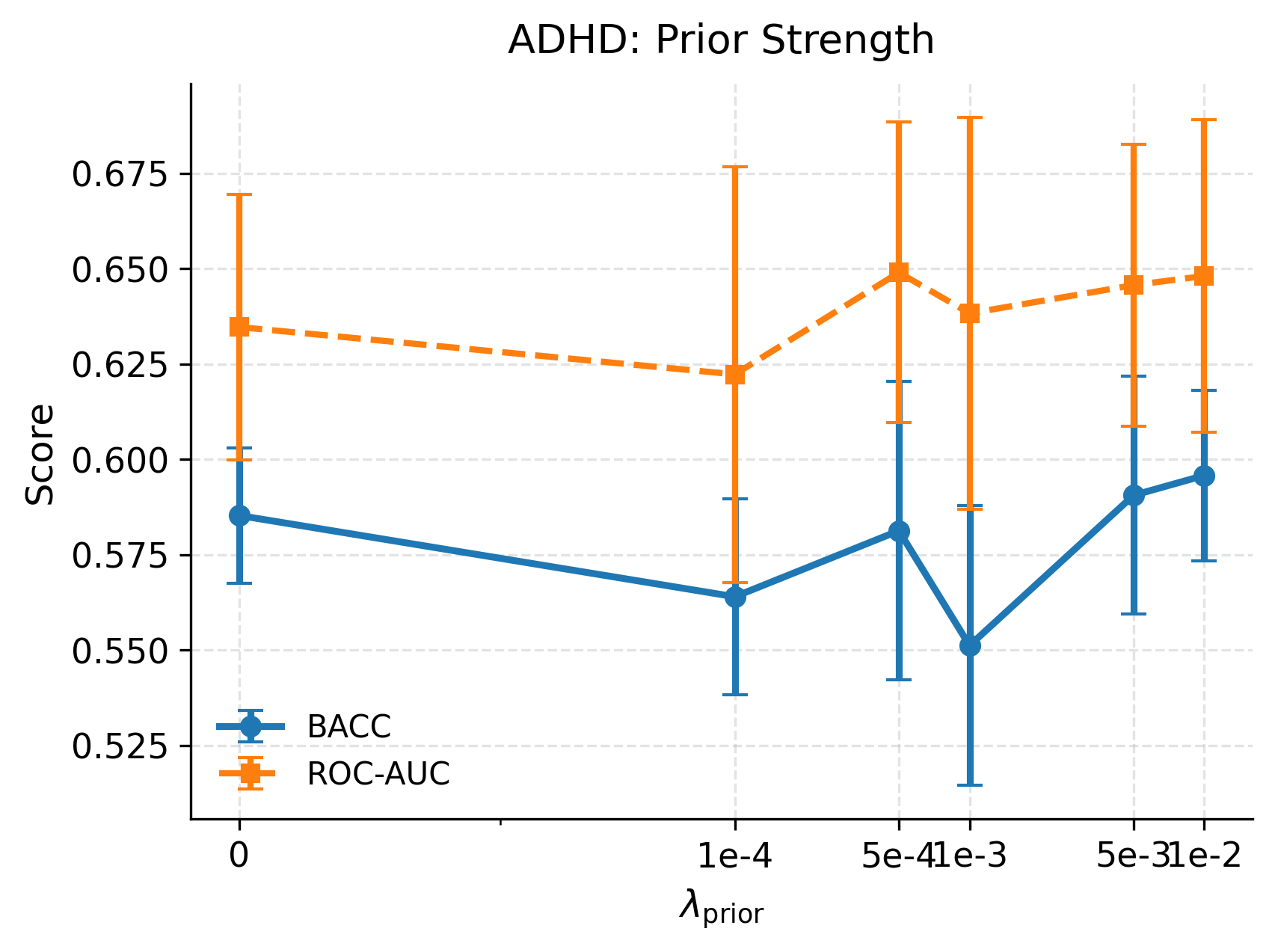}\includegraphics[width=.215\textwidth]{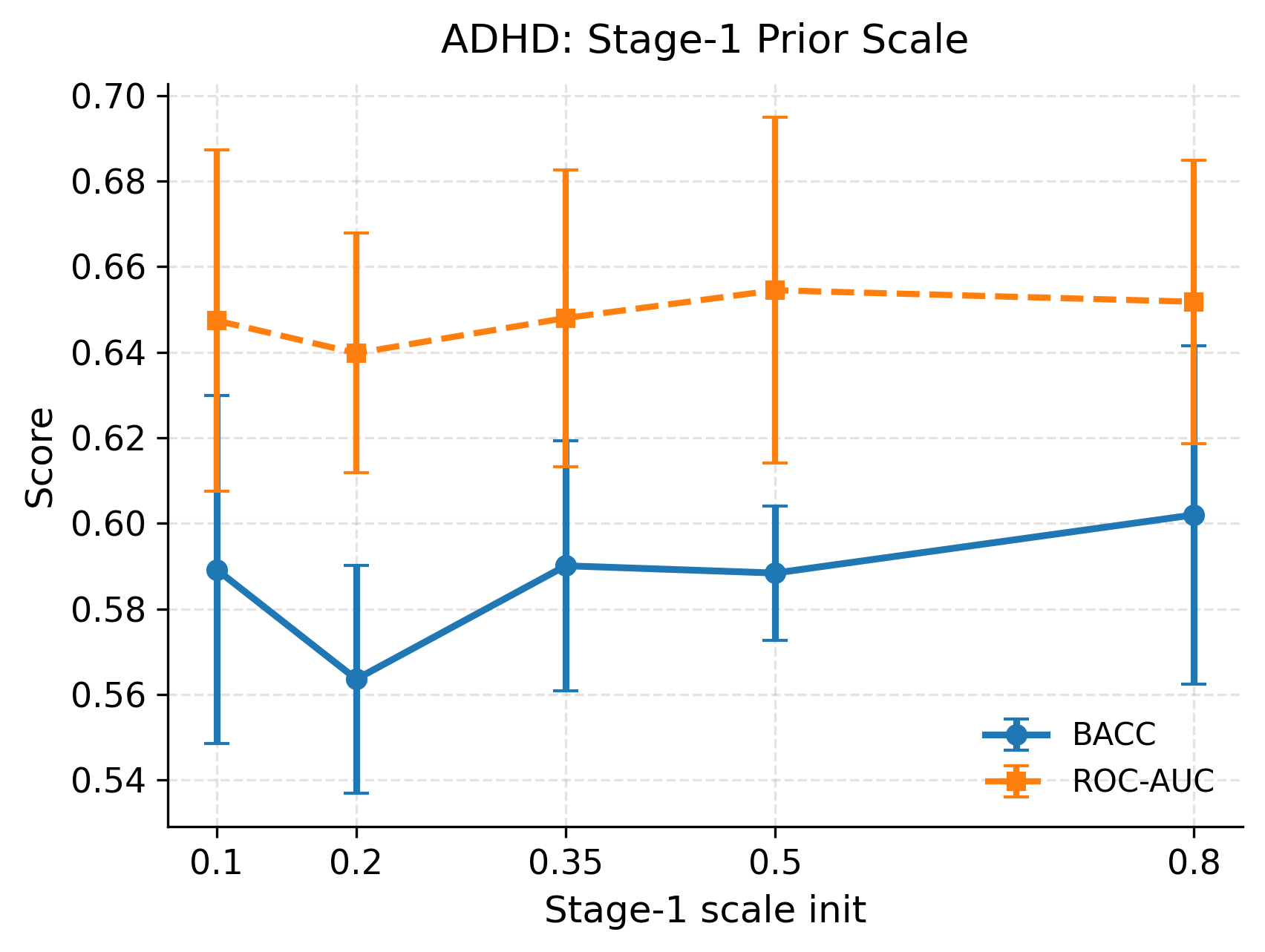}\includegraphics[width=.215\textwidth]{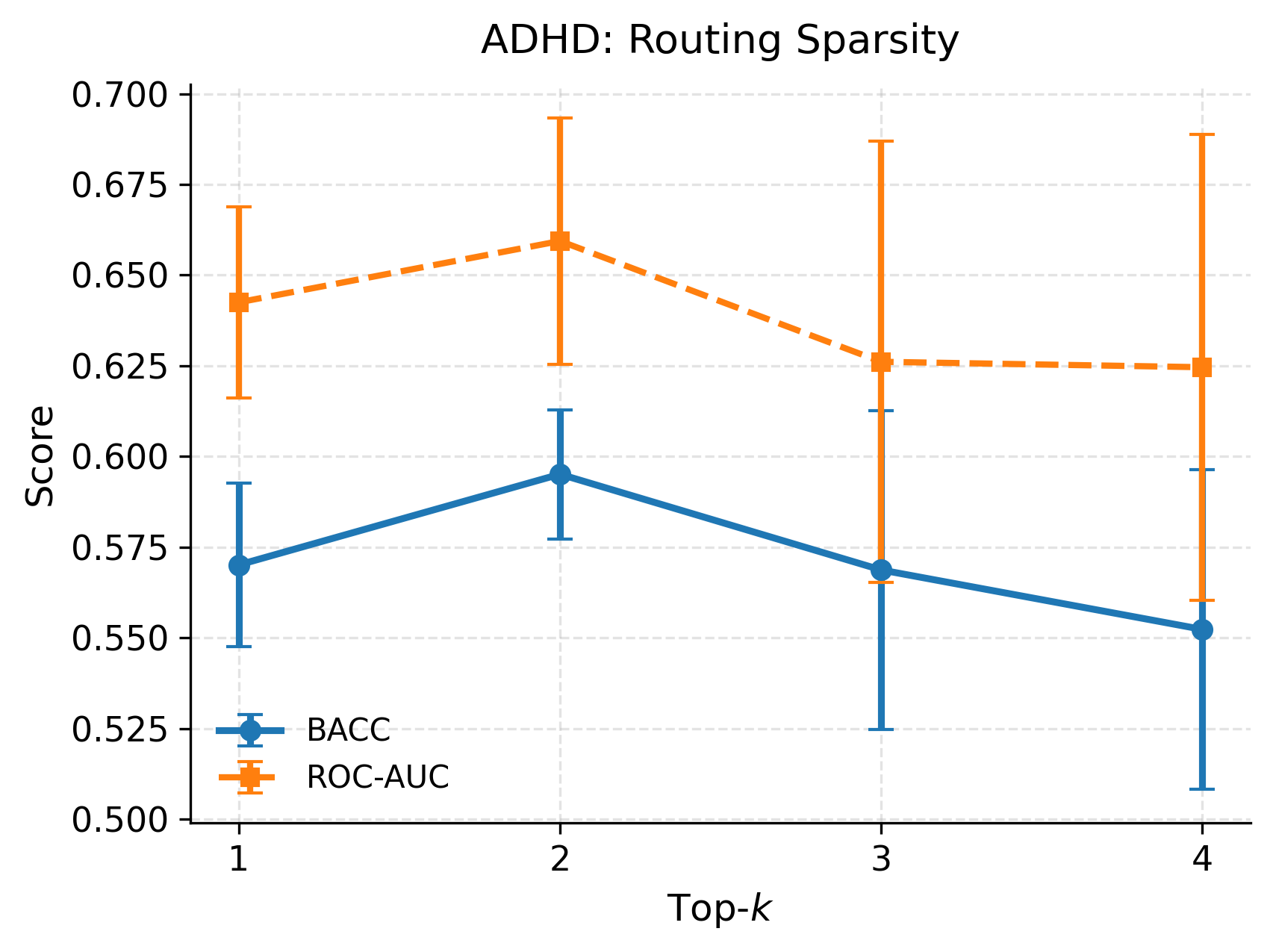}%
}
\caption{Hyperparameter sensitivity of BRIDGE on ABIDE and ADHD in terms of balanced accuracy (BACC) and ROC-AUC.}\Description{Sensitivity curves for routing and prior regularization, prior scale and top-k.}\label{fig:sens}
\end{figure*}
\section{Additional Method Details}\label{app:method}
\subsection{Tokenizer pretraining}
For each fold, the IST tokenizer is pretrained using only the training split. Let $\mathbf q_i^{(r)}=\mathbf c_{k_i^{(r)}}^{(r)}$ and $\mathbf q_i=[\mathbf q_i^{(m)}\Vert\mathbf q_i^{(t)}\Vert\mathbf q_i^{(p)}]$. The decoder $\psi$ reconstructs the identity-aware input and the topology objective encourages preservation of subject-specific connectivity:
\begin{align}
\mathcal L_{\mathrm{rec}}&=\frac{1}{N}\sum_{i=1}^N\|\psi(\mathbf q_i)-\mathbf h_i^{(0)}\|_2^2,\\
\mathcal L_{\mathrm{topo}}&=\frac{1}{|\Omega|}\sum_{(i,j)\in\Omega}(\sigma(\mathbf q_i^\top\mathbf q_j)-A_{ij})^2,
\end{align}
where $\Omega$ denotes sampled ROI pairs and $\sigma$ is sigmoid. The commitment objective is
% AUTHOR CHECK: Confirm actual target range and FC sign handling in topology reconstruction; report eta_topo, eta_vq, beta and tokenizer training schedule. A sigmoid target must be compatible with the range of the reconstructed adjacency.
\begin{equation}
\begin{split}
\mathcal L_{\mathrm{vq}}=\sum_r\frac{1}{N}\sum_i(&\|\operatorname{sg}[\mathbf W_r\mathbf H_i]-\mathbf q_i^{(r)}\|_2^2\\
&+\beta\|\mathbf W_r\mathbf H_i-\operatorname{sg}[\mathbf q_i^{(r)}]\|_2^2),
\end{split}
\end{equation}
where $\operatorname{sg}$ is stop-gradient. The overall objective is $\mathcal L_{\mathrm{IST}}=\mathcal L_{\mathrm{rec}}+\eta_{\mathrm{topo}}\mathcal L_{\mathrm{topo}}+\eta_{\mathrm{vq}}\mathcal L_{\mathrm{vq}}$. Codebook embeddings are distinct from the post-hoc prototype summaries serialized in prompts. All fitted codebook statistics are training-fold-specific.
\subsection{Prior generation and leakage prevention}
Stage A merges phenotype summary, node identities, expert descriptions, compact medical knowledge, task instructions, and IST structural evidence. Stage B extends these inputs with the abnormality report and Stage-A response. Its reference statistics are estimated from training controls only; edge-wise standardized scores are summarized into global tail measures and representative edges. Both stages use a structured response schema with fields \texttt{stage}, \texttt{initial\_decision}, \texttt{reason}, and \texttt{graph\_learning\_rank}. Stage A sets \texttt{initial\_decision} to 0 by design; its ranking and rationale provide routing guidance. Stage B's decision is auxiliary evidence rather than a final prediction. The responses and embeddings are cached within the corresponding fold. The supplementary material gives shortened prompt examples and further serialization details.
\subsection{Routing regularization}
Let $\bar{\mathbf r}_{\mathcal G}=|\mathcal V|^{-1}\sum_i\boldsymbol\pi_i$, $\bar{\mathbf r}_{\mathcal B}=|\mathcal B|^{-1}\sum_{\mathcal G\in\mathcal B}\bar{\mathbf r}_{\mathcal G}$, and $\mathbf u=(1/L,\ldots,1/L)$. The regularizer is
\begin{align}
\mathcal L_{\mathrm{graph}}&=\frac1{|\mathcal B|}\sum_{\mathcal G\in\mathcal B}\|\bar{\mathbf r}_{\mathcal G}-\mathbf u\|_2^2,\\
\mathcal L_{\mathrm{expert}}&=\|\bar{\mathbf r}_{\mathcal B}-\mathbf u\|_2^2,\\
\mathcal L_z&=\frac1{|\mathcal B|}\sum_{\mathcal G\in\mathcal B}\frac1{|\mathcal V|}\sum_i\|\widetilde{\boldsymbol\ell}_i\|_2^2,\\
\mathcal L_{\mathrm{route}}&=\mathcal L_{\mathrm{graph}}+\mathcal L_{\mathrm{expert}}+\rho_z\mathcal L_z.
\end{align}
% AUTHOR CHECK: Insert actual fixed rho_z. Map soft graph balance, soft expert balance and load regularization in Table 4 to the implemented objective, including any additional terms/weights. Do not assume they equal rho_z or introduce unverified losses.
The logit-regularization coefficient $\rho_z$ is fixed across datasets; separate sensitivity to this coefficient was not evaluated.
\section{Implementation Settings}\label{app:settings}
\begin{table}[h]
\centering\small
\caption{Key implementation hyperparameters.}\label{tab:hyper}
\begin{tabular}{lcc}\toprule
Hyperparameter&ABIDE&ADHD\\\midrule
Optimizer&Adam&Adam\\
Learning rate&$5\times10^{-4}$&$5\times10^{-4}$\\
Batch size&32&32\\
Epochs&100&60\\
Early-stop patience&24&12\\
Dropout&0.1&0.1\\
Hidden dimension&128&128\\
LLM hidden dimension&64&64\\
Top-$k$&2&2\\
Stage-A scale $\gamma$&0.35&0.5\\
$\lambda_{\mathrm{prior}}$&0.005&0.01\\
$\lambda_{\mathrm{route}}$&0.005&0.01\\
Router noise std.&0.03&0.055\\
Soft graph balance&0.0005&0.003\\
Soft expert balance&0.0005&0.003\\
Load regularization&0.002&0.01\\\bottomrule
\end{tabular}
\end{table}
Figure~\ref{fig:sens} shows the hyperparameter sensitivity analysis, which considers balanced accuracy and ROC-AUC for $\lambda_{\mathrm{route}}$, $\lambda_{\mathrm{prior}}$, $\gamma$, and top-$k$. Both datasets favor moderate regularization and top-$k=2$. Hyperparameters are selected using validation performance. Baselines use the same five-fold evaluation protocol; additional baseline tuning details are provided in the supplementary material. The LLM responses and embeddings are cached; new-subject end-to-end cost includes prior generation.
\section{Additional Validation and Visual Analysis}\label{app:robust}\label{app:visual}
% AUTHOR CHECK: Verify MI/NMI computation within folds or alignment of independently trained prototype IDs.
\subsection{Codebook dependence}
% AUTHOR CHECK: Confirm dataset/fold scope, MI/NMI normalization and aggregation. Independently trained codebook IDs cannot be assumed aligned across folds.
We compute pairwise mutual information (MI) and normalized mutual information (NMI) between prototype assignments across the subjects and selected ROIs used for this additional analysis. Table~\ref{tab:mi} shows moderate dependence on ABIDE and low dependence on ADHD, suggesting the branch assignments are not identical. This does not establish distinct supervised meanings or superiority over an equally sized single codebook. A direct one-codebook ablation remains future work.
\begin{table}[!h]
\centering\small
\caption{Pairwise MI (NMI) between IST assignments.}\label{tab:mi}
\begin{tabular}{lccc}\toprule
Dataset&M--T&M--P&T--P\\\midrule
ABIDE&0.562 (0.372)&0.542 (0.396)&0.640 (0.421)\\
ADHD&0.053 (0.041)&0.028 (0.044)&0.028 (0.030)\\\bottomrule
\end{tabular}
\end{table}

\begin{table*}[!t]
\centering\small
\caption{Threshold analysis in an additional evaluation run (\%). Validation Max-F1 thresholds are applied unchanged to held-out predictions. AP is shared across operating points.}\label{tab:threshold}
\begin{tabular}{llcccc}\toprule
Dataset&Threshold&AP&PRE&Recall&F1\\\midrule
ABIDE&0.5&69.05$\pm$8.97&60.44$\pm$6.43&68.68$\pm$14.54&63.44$\pm$6.25\\
&Validation Max-F1&69.05$\pm$8.97&57.41$\pm$5.62&81.51$\pm$14.65&66.61$\pm$4.69\\\midrule
ADHD&0.5&51.04$\pm$4.37&57.48$\pm$5.77&40.00$\pm$9.42&46.24$\pm$4.23\\
&Validation Max-F1&51.04$\pm$4.37&40.76$\pm$2.89&81.43$\pm$16.59&53.61$\pm$3.69\\\bottomrule
\end{tabular}
\end{table*}
\subsection{Prompt and performance uncertainty}
Removing detailed network-specific rules gives ACC/AUC of $63.15\pm2.25$/$67.43\pm3.12$ on ABIDE and $63.56\pm1.34$/$62.48\pm2.83$ on ADHD. The full-prompt results are in Table~\ref{tab:main}. Expert-order agreement is reported in the main text. Additional prompt details, backend comparisons, confidence intervals and intervention results are provided in \supp.

\subsection{Routing stability and prototype interpretation}
Figure~\ref{fig:folds} summarizes fold-wise directional consistency among correctly classified subjects using five ABIDE folds and four ADHD folds with available patient--HC routing comparisons. Figures~\ref{fig:usage} and~\ref{fig:semantic} show recurring prototype assignments and distinct node-descriptor profiles, complementing MI/NMI. Counts refer to node assignments, not subjects; profiles summarize assigned nodes rather than learned vectors. Topology descriptors include degree, strength, participation coefficient, within-network ratio, and clustering. These post-hoc summaries are distinct from training-fold prompt statistics.
% AUTHOR CHECK: Explain the missing ADHD fold; specify dataset/fold, sample scope, standardization and actual labels of all nine network and eight topology descriptors for Figs. 10--11 before release. Update figure captions as needed.
\par\medskip
\noindent\begin{minipage}{\columnwidth}
\centering
\begin{minipage}[t]{0.48\linewidth}\centering\includegraphics[width=\linewidth]{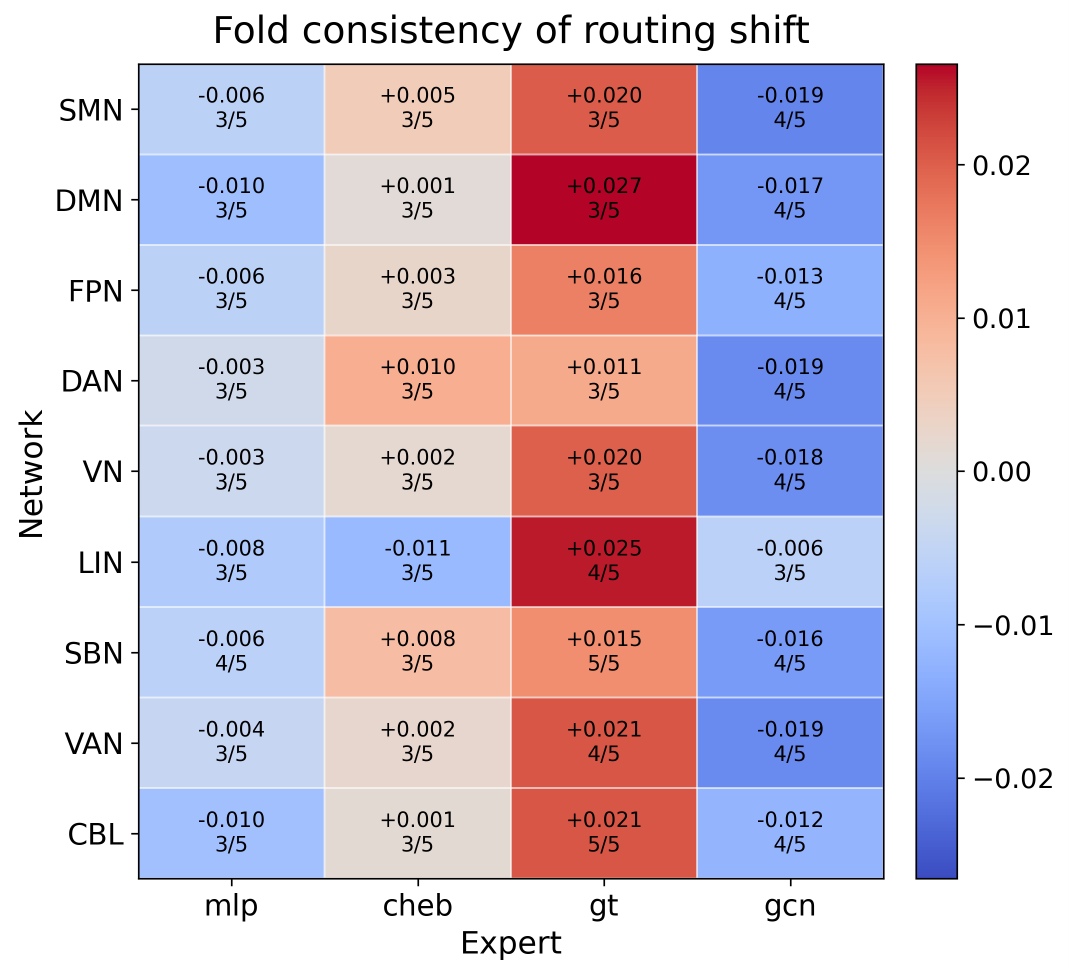}\par\small (a) ABIDE: fold consistency\end{minipage}\hfill
\begin{minipage}[t]{0.48\linewidth}\centering\includegraphics[width=\linewidth]{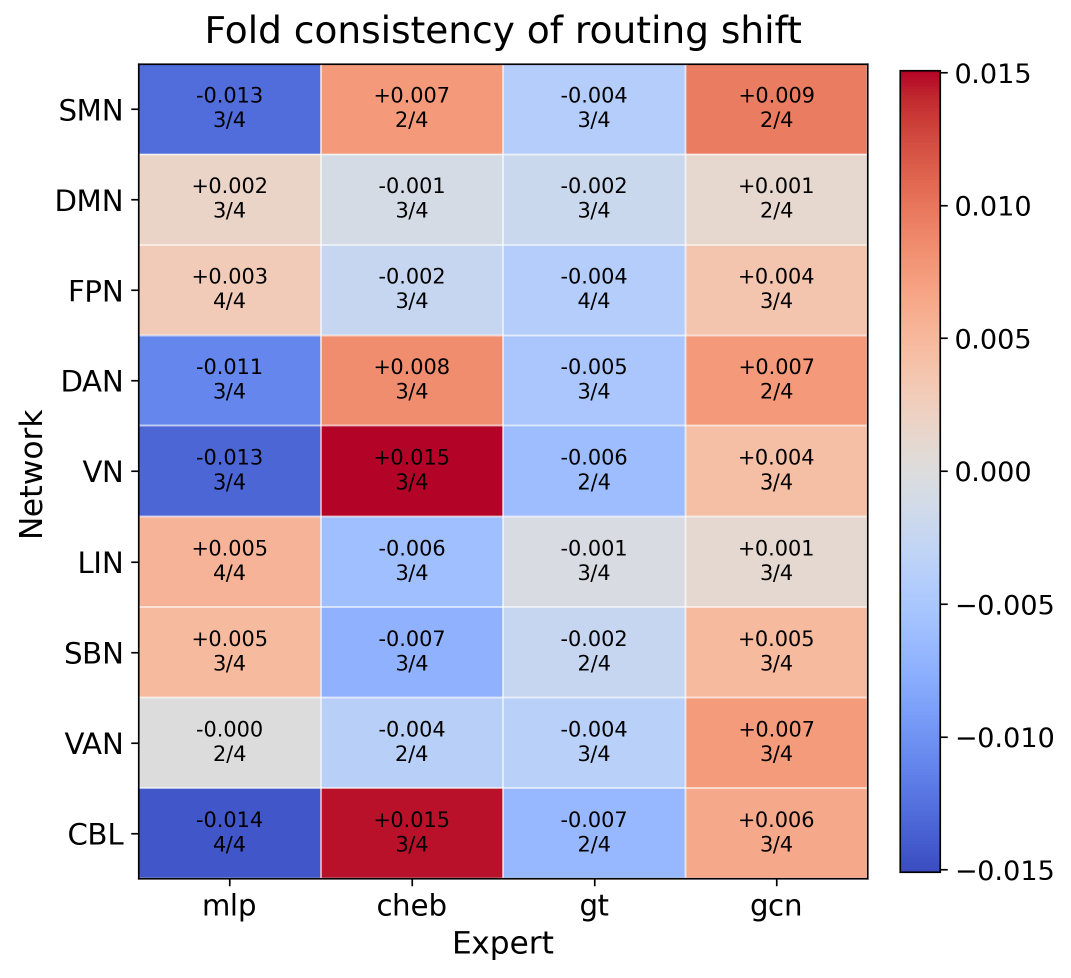}\par\small (b) ADHD: fold consistency\end{minipage}
\captionof{figure}{Fold-wise directional consistency of patient--HC routing shifts. Color shows mean shifts; annotations indicate the fraction of folds supporting the dominant direction.}\Description{Two heatmaps show fold-wise routing directions on ABIDE and ADHD.}\label{fig:folds}
\end{minipage}\par
\par\medskip
\noindent\begin{minipage}{\columnwidth}
\centering\includegraphics[width=\columnwidth]{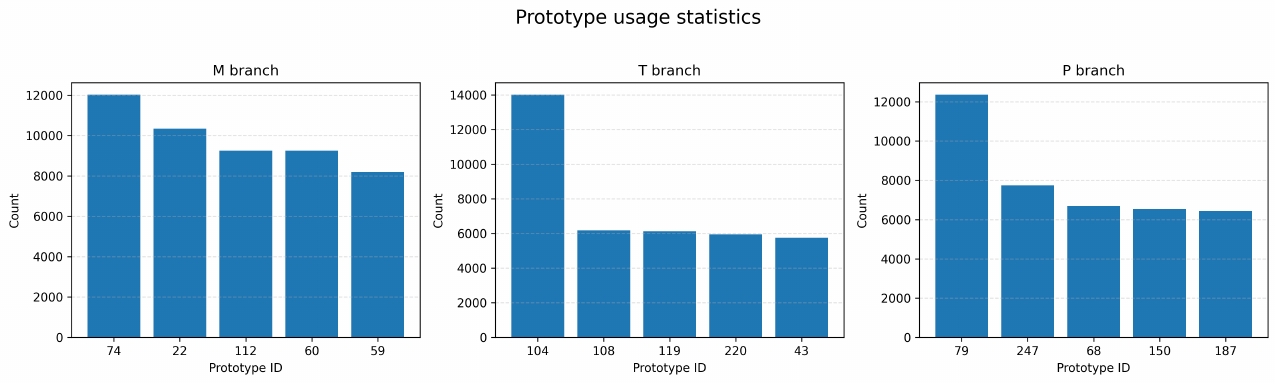}
\captionof{figure}{Usage of representative IST prototypes: top five node-assignment counts per codebook branch.}\Description{Three bar charts show prototype usage counts.}\label{fig:usage}
\end{minipage}\par
\par\medskip
\noindent\begin{minipage}{\columnwidth}
\centering\includegraphics[width=\columnwidth]{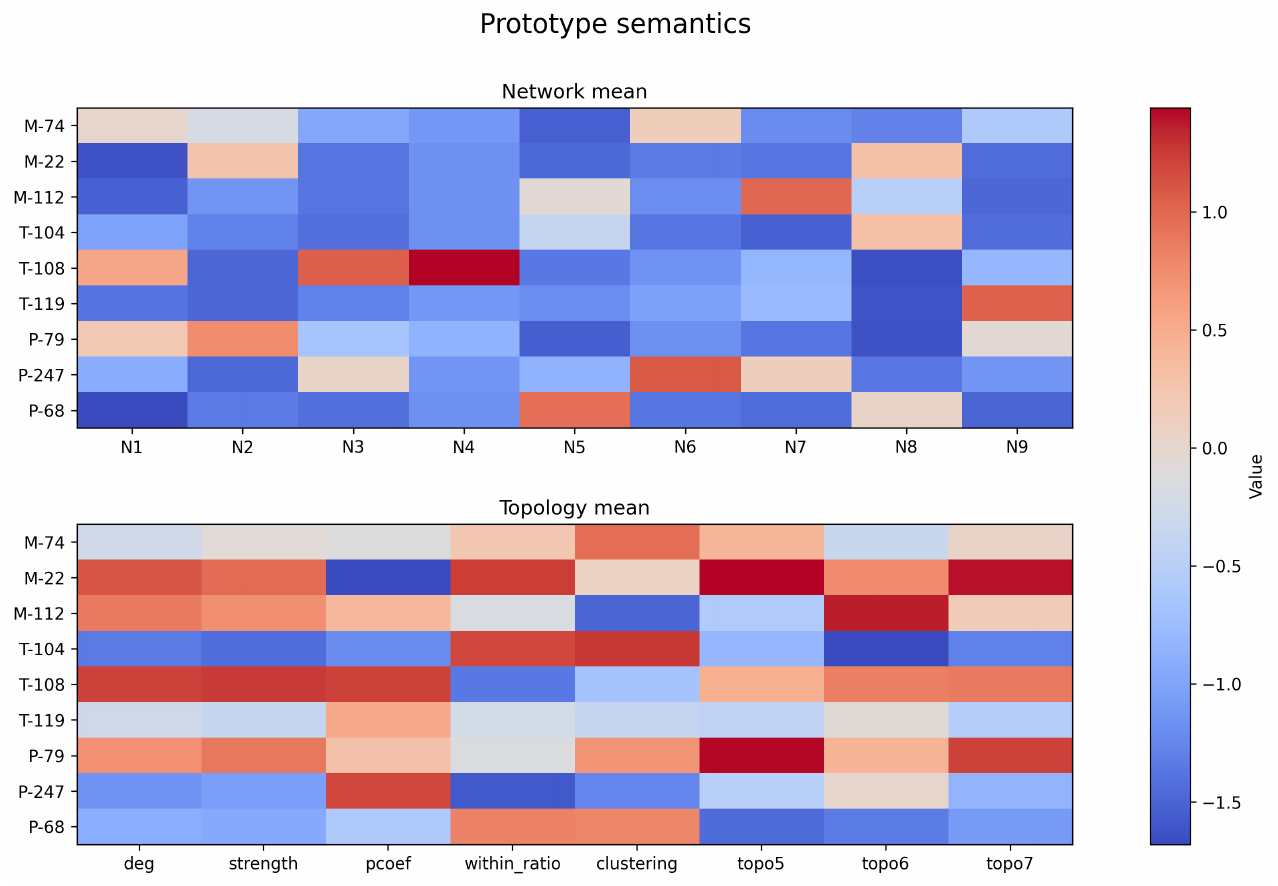}
\captionof{figure}{Structural characterization of representative IST prototypes using mean functional-network and topological descriptors of assigned nodes.}\Description{Two heatmaps visualize network and topological prototype summaries.}\label{fig:semantic}
\end{minipage}\par

\end{document}

\title{Supplementary Material for BRIDGE: Brain Regional Identity-Guided Expert Routing for Adaptive Graph Learning with Large Language Models}
\author{Mujie Liu}
\orcid{0009-0002-0879-7168}
\affiliation{%
    \department{School of Computing, Engineering \& Mathematical Sciences}  
    \institution{La Trobe University}
    \city{Melbourne}
    \country{Australia}
}
\email{mujie.liu@ieee.org}

\author{Falih Gozi Febrinanto}
\orcid{0000-0002-7932-4571}
\affiliation{%
    \department{School of Biological Sciences}
    \institution{Adelaide University}
    \city{Adelaide}
    \country{Australia}
}
\email{falih.febrinanto@adelaide.edu.au}

\author{Xinyang Zhao}
\orcid{0009-0000-8837-3677}
\affiliation{%
    \department{Institute of Innovation, Science and Sustainability}  
    \institution{Federation University Australia}
    \city{Ballarat}
    \country{Australia}
}
\email{xyzhao@ieee.org}

\author{Tao Tang}
\orcid{0000-0001-7356-7196}
\affiliation{%
    \department{College of Computer Science and Technology}
    \institution{Zhejiang University of Technology}  
    \city{Hangzhou}
    \country{China}
}
\email{tao.tang@ieee.org}

\author{Shuo Yu}
\orcid{0000-0003-0915-7787}
\affiliation{%
    \department{School of Computer Science and Technology}
    \institution{Dalian University of Technology}
    \city{Dalian}
    \country{China}
}
\email{shuo.yu@ieee.org}

\author{Veeky Baths}
\orcid{0000-0001-9980-5738}
\affiliation{%
    \department{Department of Biological Sciences}
    \institution{Birla Institute of Technology and Science, Pilani}
    \city{Goa}
    \country{India}
}
\email{veeky@goa.bits-pilani.ac.in}

\author{Xin Zheng}
\orcid{0000-0003-0915-7787}
\affiliation{%
    \department{School of Computing Technologies}
    \institution{RMIT University}
    \city{Melbourne}
    \country{Australia}
}
\email{xin.zheng2@rmit.edu.au}

\author{Xiuzhen Zhang}
\orcid{0000-0001-5558-3790}
\affiliation{%
    \department{School of Computing Technologies}
    \institution{RMIT University}
    \city{Melbourne}
    \country{Australia}
}
\email{xiuzhen.zhang@rmit.edu.au}

\author{Feng Xia}
\correspondingauthor
\orcid{0000-0002-8324-1859}
\affiliation{%
    \department{School of Computing Technologies}
    \institution{RMIT University}
    \city{Melbourne}
    \country{Australia}
}
\email{f.xia@ieee.org}

\renewcommand{\shortauthors}{Mujie Liu et al.}
\maketitle
\noindent This supplementary document accompanies BRIDGE and presents extended methodology, experimental configurations, structural-token analyses, semantic-prior evaluations, and additional controls. Results are reported in their original experimental settings; additional analyses are distinguished from the primary benchmark where appropriate. Section, table, and figure numbers refer to this document unless explicitly stated otherwise.
\appendix
\renewcommand{\thefigure}{S\arabic{figure}}
\renewcommand{\thetable}{S\arabic{table}}
\section{Extended Methodology}
\label{app:method_details}

\subsection{Tokenizer Pretraining Objectives}
\label{app:tokenizer_pretrain}

The IST tokenizer is pretrained before downstream BRIDGE training to obtain stable and reusable structural tokens. 
Importantly, all tokenizer pretraining is conducted separately within each cross-validation fold using only the training split of that fold. 
No validation or test subjects are used to estimate tokenizer objectives, codebook statistics, or prototype summaries.

Given the identity-aware input $\mathbf{h}_i^{(0)}$ and its encoded representation $\mathbf{H}_i=f_{\mathrm{id}}(\mathbf{h}_i^{(0)})$, the tokenizer produces quantized branch representations $\mathbf{q}_i^{(r)}=\mathbf{c}^{(r)}_{k_i^{(r)}}$ for $r\in\{m,t,p\}$. 
We concatenate the three quantized representations as $\mathbf{q}_i=[\mathbf{q}_i^{(m)}\|\mathbf{q}_i^{(t)}\|\mathbf{q}_i^{(p)}]$ and reconstruct the identity-aware input through a decoder $\psi(\cdot)$:
\begin{equation}
\mathcal{L}_{\mathrm{rec}}
=
\frac{1}{N}
\sum_{i=1}^{N}
\left\|
\psi(\mathbf{q}_i)-\mathbf{h}_i^{(0)}
\right\|_2^2 .
\end{equation}

To preserve topology-aware structure, we further encourage the similarity induced by the quantized node representations to approximate the subject-specific connectivity pattern:
\begin{equation}
\mathcal{L}_{\mathrm{topo}}
=
\frac{1}{|\Omega|}
\sum_{(i,j)\in\Omega}
\left(
\sigma(\mathbf{q}_i^\top\mathbf{q}_j)-\mathbf{A}_{ij}
\right)^2 ,
\end{equation}
where $\mathbf{A}_{ij}$ is the weighted functional connectivity between ROIs $i$ and $j$, $\Omega$ denotes the sampled ROI pairs, and $\sigma(\cdot)$ is the sigmoid function.

Following vector quantization, we use a commitment objective to stabilize codebook assignment:
\begin{equation}
\mathcal{L}_{\mathrm{vq}}
=
\sum_{r\in\{m,t,p\}}
\frac{1}{N}\sum_{i=1}^{N}
\left(
\left\|\mathrm{sg}[\mathbf{W}_r\mathbf{H}_i]-\mathbf{q}_i^{(r)}\right\|_2^2
+
\beta
\left\|\mathbf{W}_r\mathbf{H}_i-\mathrm{sg}[\mathbf{q}_i^{(r)}]\right\|_2^2
\right),
\end{equation}
where $\mathrm{sg}[\cdot]$ denotes the stop-gradient operation and $\beta$ is the commitment weight. 
The overall tokenizer pretraining objective is
\begin{equation}
\mathcal{L}_{\mathrm{IST}}
=
\mathcal{L}_{\mathrm{rec}}
+
\eta_{\mathrm{topo}}\mathcal{L}_{\mathrm{topo}}
+
\eta_{\mathrm{vq}}\mathcal{L}_{\mathrm{vq}} .
\end{equation}

\subsection{Codebook Construction and Prototype Interpretation}
\label{app:codebook_details}

The IST module uses three independent vector-quantized codebooks to discretize complementary aspects of node identity. In our implementation, each branch maintains a codebook with 256 learnable prototypes, and each prototype is a 128-dimensional embedding vector. Therefore, for branch \(r\in\{m,t,p\}\), the codebook is denoted by
\(
\mathbf{C}^{(r)} \in \mathbb{R}^{256\times128},
\)
where the \(k\)-th row \(\mathbf{c}^{(r)}_k\) corresponds to the \(k\)-th structural prototype of that branch.

Given the identity-aware latent representation \(\mathbf{H}_i\) of node \(v_i\), the model first projects it into each branch-specific latent space and then assigns it to the nearest prototype in the corresponding codebook. The resulting discrete token for node \(v_i\) is a triplet
\(
\mathbf{s}_i=(k_i^{(m)},k_i^{(t)},k_i^{(p)}),
\)
where \(k_i^{(m)}\), \(k_i^{(t)}\), and \(k_i^{(p)}\) are the selected prototype indices from the three codebooks.

It is important to distinguish the learned prototype embeddings from the descriptive statistics used in prompt construction and qualitative analysis. The learned codebook entries are the raw 128-dimensional vectors stored in the three VQ codebooks. By contrast, the reported \texttt{network mean} and \texttt{topology mean} associated with a prototype are post-hoc summary statistics computed from the set of nodes assigned to that prototype across the dataset. These descriptive statistics are distinct from the prototype embeddings. The post-hoc visualization summaries reported in this document are not used as prompt inputs. Any prototype summaries used for prompt construction must be estimated within the corresponding training split.

This distinction is important for BRIDGE. The LLM does not directly receive the raw 128-dimensional prototype vectors. Instead, it receives codebook-assigned structural tokens together with prototype-grounded descriptive summaries, so that the structural abstraction remains both compact and semantically interpretable for downstream prior generation.

\subsection{Prompt Design and Response Serialization for LLM Priors}
\label{app:llm_prior}

BRIDGE uses a two-stage prompting pipeline to construct graph-level semantic priors. 
The LLM is designed as a structured reasoning component rather than a free-form generator or standalone predictor. 
To improve stability and reproducibility, we use stage-specific structured inputs and constrain the outputs to a unified JSON schema with four fields: \texttt{stage}, \texttt{initial\_decision}, \texttt{reason}, and \texttt{graph\_learning\_rank}. 
The resulting textual responses are embedded into dense semantic priors for downstream graph learning.

\paragraph{Overview of input serialization.}
For each subject-specific brain graph, we first serialize the IST outputs into a structured graph summary. 
The LLM does not receive the learned codebooks themselves; instead, it receives the codebook-assigned structural tokens and their graph-level summary. 
In our implementation, the Stage-A input combines a subject-level structured description and an IST-derived structural description. 
The subject-level description includes fields such as \texttt{phenotype\_summary}, \texttt{node\_identity}, \texttt{expert\_identity}, \texttt{knowledge\_summary}, and \texttt{problem\_prompt}, while the IST-derived part provides \texttt{structural\_symbol\_input\_of\_brain\_\\network}. 
These components are merged and marked with \texttt{\_stage = "A\_router"} before being sent to the LLM.

\paragraph{Stage-A prompt and response.}
Stage A focuses on structure-aware expert preference. 
The prompt contains key-node structural identities represented by token triplets and prototype statistics, auxiliary subject context such as demographic attributes and ROI descriptions, candidate expert descriptions, and compact disorder-related background knowledge. 
The goal is not diagnosis, but to infer a graph-level structural prior over the candidate graph experts used for node-level routing. 
Accordingly, Stage-A always outputs \texttt{initial\_decision = 0}, and the main output of interest is \texttt{graph\_learning\_rank}. 
The structured Stage-A response is embedded by the text embedding model to produce the routing prior \(\mathbf{e}^{A}\).

\paragraph{Shortened Stage-A example.}
The following illustrative serialization reproduces the original example. Its expert descriptions are illustrative rather than an exact configuration of the final MLP/GCN/GT/CHEB pool:
\begin{quote}\small
Detection task: ADHD \\
Phenotype summary: female, age 11.17, handedness Mixed, FIQ 99 \\
Key node 1: Caudate\_R, token=(M:223, T:191, P:236), network=SBN \\
Key node 2: Precentral\_L, token=(M:194, T:191, P:12), network=SMN \\
Key node 3: Precuneus\_L, token=(M:178, T:208, P:249), network=FPN \\
Candidate experts: \\
E1: Local GCN, suitable for tightly coupled local neighborhoods such as SMN/VN \\
E2: Two-layer GCN, suitable for short-to-mid range integration \\
E3: Graph Transformer, suitable for global long-range interactions such as DMN/FPN \\
E4: Spectral GNN, suitable for multi-scale topological structure such as CBL/DMN/FPN \\
Background knowledge: ADHD is often associated with DMN interference, weakened FPN--DAN coupling, and abnormal SMN--CBL connectivity \\
Question: Which type of expert is more suitable for each node?
\end{quote}

\paragraph{Construction of abnormal connectivity evidence.}
For Stage B, we construct diagnosis-relevant abnormal connectivity evidence by comparing the subject-specific connectivity matrix against a fold-specific training control reference distribution. 
For each cross-validation fold, the reference mean and standard deviation of each ROI--ROI connection are estimated using only control subjects from the corresponding training split. 
Validation and test subjects are never used to estimate the reference statistics. 
Given a subject-specific connectivity matrix, each edge is standardized against this training-only reference distribution, and the most deviant edges and global tail statistics are summarized into the abnormal connectivity report \(\mathbf{A}_{\mathcal{G}}\). 
This report includes global abnormality statistics, tail-related measures, and representative abnormal edges, and is then converted into prompt text for Stage-B reasoning.

\paragraph{Stage-B prompt and response.}
Stage B focuses on diagnosis-oriented semantic evidence. 
Its prompt extends the Stage-A structural summary with three components: \texttt{graph\_abnormal\_prompt}, \texttt{graph\_\\abnormal\_report}, and \texttt{stage1\_router\_output}. 
The merged payload is marked with \texttt{\_stage = "B\_final"} before being passed to the LLM. 
The LLM produces a diagnosis-oriented structured response grounded in abnormality magnitude, abnormality extent, and representative abnormal edges. 
This response is embedded by the same text embedding model to produce the semantic prior \(\mathbf{e}^{B}\), which is used for graph representation enhancement.

To reduce variability, Stage B is prompted to jointly consider abnormality magnitude, abnormality extent, and representative abnormal edges. 
However, we do not use the Stage-B textual decision as the final diagnostic output. 
Instead, the Stage-B response is embedded only as an auxiliary semantic prior for graph-level representation enhancement, reducing the risk that standalone LLM decision bias directly determines the final prediction.

\paragraph{Shortened Stage-B example.}
The following illustrative serialization uses the same example expert descriptions as above:
\begin{quote}\small
Structured summary: same graph-level summary as Stage A \\
Stage-A routing output: Graph Transformer $>$ Spectral GNN $>$ Two-layer GCN $>$ Local GCN \\
Abnormality magnitude: high \\
Abnormality extent: widespread but concentrated in DMN/FPN and SMN/CBL interactions \\
Representative abnormal edges: Precuneus\_L--Frontal\_Mid\_R, Precentral\_L--Cerebelum\_Crus1\_R, Cingulum\_Post\_L--Frontal\_\\Sup\_Medial\_L \\
Question: Based on the abnormal connectivity evidence and structural context, infer diagnosis-oriented semantic evidence for downstream graph learning.
\end{quote}

\paragraph{Implementation note.}
In our implementation, Stage-A and Stage-B payloads are first constructed within each cross-validation fold and cached after LLM generation. 
Gemini-2.5-Flash is used to generate the structured responses, and \texttt{gemini-embedding-001} is used as the text embedding model \(\Phi_{\mathrm{emb}}(\cdot)\) to convert the normalized responses into dense semantic priors. 
The resulting textual outputs and semantic embeddings are saved for subsequent downstream training within the same fold.

\subsection{Detailed Formulation of the Routing Regularization}
\label{app:moe_training}

To stabilize sparse expert routing and avoid degenerate expert assignments, we define the routing regularization loss using three normalized components: graph-level balance, batch-level expert balance, and routing-logit stabilization. 
Let $\tilde{\boldsymbol{\ell}}_i\in\mathbb{R}^{L}$ denote the routing logits and $\boldsymbol{\pi}_i\in\mathbb{R}^{L}$ denote the normalized sparse routing weights of node $v_i$, where $L$ is the number of experts. 
For a graph $\mathcal{G}$, we first compute its average routing distribution:
\begin{equation}
\bar{\mathbf{r}}_{\mathcal{G}}
=
\frac{1}{|\mathcal{V}_{\mathcal{G}}|}
\sum_{v_i\in\mathcal{V}_{\mathcal{G}}}
\boldsymbol{\pi}_i .
\end{equation}
For a mini-batch $\mathcal{B}$, the batch-level average routing distribution is
\begin{equation}
\bar{\mathbf{r}}_{\mathcal{B}}
=
\frac{1}{|\mathcal{B}|}
\sum_{\mathcal{G}\in\mathcal{B}}
\bar{\mathbf{r}}_{\mathcal{G}} .
\end{equation}
Let $\mathbf{u}=(1/L,\ldots,1/L)$ denote the uniform expert distribution. 
The graph-level balance term encourages each graph to avoid collapsing to a single expert:
\begin{equation}
\mathcal{L}_{\mathrm{graph}}
=
\frac{1}{|\mathcal{B}|}
\sum_{\mathcal{G}\in\mathcal{B}}
\left\|
\bar{\mathbf{r}}_{\mathcal{G}}-\mathbf{u}
\right\|_2^2 .
\end{equation}
The batch-level expert balance term encourages all experts to be used across a mini-batch:
\begin{equation}
\mathcal{L}_{\mathrm{expert}}
=
\left\|
\bar{\mathbf{r}}_{\mathcal{B}}-\mathbf{u}
\right\|_2^2 .
\end{equation}
Finally, we use a small logit regularization term to prevent overly confident routing:
\begin{equation}
\mathcal{L}_{z}
=
\frac{1}{|\mathcal{B}|}
\sum_{\mathcal{G}\in\mathcal{B}}
\frac{1}{|\mathcal{V}_{\mathcal{G}}|}
\sum_{v_i\in\mathcal{V}_{\mathcal{G}}}
\left\|
\tilde{\boldsymbol{\ell}}_i
\right\|_2^2 .
\end{equation}
The final routing regularization is
\begin{equation}
\mathcal{L}_{\mathrm{route}}
=
\mathcal{L}_{\mathrm{graph}}
+
\mathcal{L}_{\mathrm{expert}}
+
\rho_z \mathcal{L}_{z},
\end{equation}
where $\rho_z$ is fixed across datasets and is not tuned as a dataset-specific hyperparameter. 
The overall strength of routing regularization is controlled by the single coefficient $\lambda_{\mathrm{route}}$ in the overall objective in the main paper.

\subsection{Algorithmic Summary}
\label{app:algorithm}

Algorithm~\ref{alg:BRIDGE} summarizes the overall pipeline of BRIDGE.

\begin{algorithm}[t]
\caption{BRIDGE: Prior-Guided MoE Graph Learning}
\label{alg:BRIDGE}
\small
\begin{algorithmic}[1]
\Require Training set \(\mathcal{D}=\{(\mathcal{G}_u, y_u)\}_{u=1}^{U}\), number of experts \(L\), top-\(K\) key nodes, top-\(k\) routed experts
\Ensure Trained BRIDGE model

\For{each graph-label pair \((\mathcal{G}, y)\in\mathcal{D}\)}
    \State Construct identity-aware inputs \(\mathbf{h}_i^{(0)}=[\mathbf{x}_i \,\|\, \mathbf{n}_i \,\|\, \mathbf{t}_i]\) for all \(v_i\in\mathcal{V}\)
    \State Encode node representations \(\mathbf{H}=\{\mathbf{H}_i\}_{i=1}^{N}\)
    \State Quantize \(\mathbf{H}\) into triplet tokens \(\{\mathbf{s}_i\}_{i=1}^{N}\) and select key nodes \(\mathcal{V}_{\mathrm{key}}\)
    \State Build structural summary \(\mathbf{S}_{\mathcal{G}}\)

    \State Obtain Stage-A response \(\mathcal{P}^{A}(\mathcal{G})\) from the prompt built from \(\mathbf{S}_{\mathcal{G}}\) and auxiliary context
    \State Compute routing prior \(\mathbf{e}^{A}=\Phi_{\mathrm{emb}}(\mathcal{P}^{A}(\mathcal{G}))\)

    \State Build abnormal report \(\mathbf{A}_{\mathcal{G}}\)
    \State Obtain Stage-B response \(\mathcal{P}^{B}(\mathcal{G})\) from the prompt built from \(\mathbf{S}_{\mathcal{G}}\), \(\mathbf{A}_{\mathcal{G}}\), and Stage-A context
    \State Compute diagnosis-oriented prior \(\mathbf{e}^{B}=\Phi_{\mathrm{emb}}(\mathcal{P}^{B}(\mathcal{G}))\)

    \For{each node \(v_i\in\mathcal{V}\)}
        \State Compute routing logits \(\tilde{\boldsymbol{\ell}}_i=g_{\mathrm{route}}(\mathbf{H}_i)+\gamma(\mathbf{W}_{A}\mathbf{e}^{A}+\mathbf{b}_{A})\)
        \State Perform sparse top-\(k\) routing to obtain \(\boldsymbol{\pi}_i\)
        \State Aggregate expert outputs into \(\hat{\mathbf{H}}_i=\sum_{j=1}^{L}\pi_{i,j}f_j(\mathbf{H},\mathcal{G})_i\)
    \EndFor

    \State Pool routed node representations into \(\mathbf{g}_{\mathcal{G}}\) and fuse with \(\mathbf{e}^{B}\) to obtain \(\tilde{\mathbf{g}}_{\mathcal{G}}\)
    \State Predict \(\hat{y}=f_{\mathrm{cls}}(\tilde{\mathbf{g}}_{\mathcal{G}})\)

    \State Compute \(\mathcal{L}_{\mathrm{cls}}\), \(\mathcal{L}_{\mathrm{route}}\), and \(\mathcal{L}_{\mathrm{prior}}\)
    \State Compute total loss \(\mathcal{L}=\mathcal{L}_{\mathrm{cls}}+\lambda_{\mathrm{route}}\mathcal{L}_{\mathrm{route}}+\lambda_{\mathrm{prior}}\mathcal{L}_{\mathrm{prior}}\)
    \State Update model parameters
\EndFor
\end{algorithmic}
\end{algorithm}

\subsection{Complexity Analysis}
\label{app:complexity_theory}

We analyze the complexity of BRIDGE from three components: identity-aware structural tokenization, LLM-guided semantic prior generation, and prior-guided mixture-of-experts (MoE) graph learning.

Let \(N\) denote the number of nodes, \(d_0=d_x+d_n+d_t\) the dimension of the identity-aware input \(\mathbf{h}_i^{(0)}\), \(d_h\) the latent hidden dimension, \(d_q\) the codebook projection dimension, and \(C\) the number of prototypes in each codebook branch. The identity-aware encoder maps node inputs to latent representations with complexity \(O(N d_0 d_h)\). The factorized quantization step further incurs \(O(3 N C d_q)\), while key-node scoring and selection introduce only a lower-order cost compared with identity encoding and codebook matching. Overall, the tokenizer scales approximately linearly with graph size up to the codebook lookup factor.

The LLM component operates at the graph level rather than the node level. Let \(T_{\mathcal{G}}\) denote the prompt length for graph \(\mathcal{G}\). Then the cost of Stage-A and Stage-B prior generation mainly depends on \(T_{\mathcal{G}}\). In practice, these priors are generated once per graph and cached offline, so they act as a one-time preprocessing overhead rather than contributing to the iterative gradient-based training cost.

For the MoE graph learner, let \(L\) be the number of experts, \(k\) the number of selected experts per node, and \(\mathcal{C}_{\mathrm{exp}}\) the average per-node computation cost of an expert. The router computes expert scores over all \(L\) experts with complexity \(O(NLd_h)\). With sparse top-\(k\) routing, only \(k \ll L\) experts are activated for each node, so the expert computation cost becomes \(O(Nk\mathcal{C}_{\mathrm{exp}})\). Hence, the overall MoE cost can be written as
\(
O(NLd_h) + O(Nk\mathcal{C}_{\mathrm{exp}}).
\)

Overall, the online cost of BRIDGE is dominated by the tokenizer and the sparse MoE graph learner, while the LLM-related cost is amortized through offline caching. Compared with dense expert activation, this design reduces the online computational burden while introducing only moderate overhead from structural tokenization and prior integration.

\section{Extended Experimental Settings}
\label{app:exp_details}

\subsection{Baseline Details}
\label{app:baseline_details}

We compare BRIDGE with four groups of baselines, including foundational graph learners, brain-specific graph models, MoE-based methods, and LLM-related methods. 
These baselines are selected to cover generic graph representation learning paradigms, brain-network-specific models, adaptive expert-based graph learners, and recent LLM-enhanced brain analysis methods.

\paragraph{Foundational graph learners.}
We first include several foundational graph learners as generic baselines, namely Graph Convolutional Network (GCN)~\citep{kipf2017semi}, Graph Attention Network (GAT)~\citep{velivckovic2018graph}, Graph Transformer (GT)~\citep{dwivedi2020generalization}, Chebyshev Network (CHEB)~\citep{defferrard2016convolutional}, and Multi-Layer Perceptron (MLP). 
These models represent standard message-passing, attention-based, transformer-style, spectral, and non-graph paradigms, respectively. 
They provide reference points for assessing whether the gains of BRIDGE come from identity-aware design and prior-guided expert routing rather than generic representation capacity alone.

\paragraph{Brain-specific graph models.}
We include BrainGNN~\citep{li2021braingnn} and BrainGB~\citep{cui2022braingb} as representative brain-network-specific baselines. 
BrainGNN is an interpretable brain graph learning framework that combines ROI-aware graph convolution with hierarchical pooling to identify disorder-relevant regions and subnetworks from fMRI-based brain graphs. 
BrainGB is a benchmark-oriented framework for brain network analysis with graph neural networks, which standardizes graph construction, preprocessing, and evaluation protocols.

\paragraph{MoE-based graph models.}
To examine whether the gain of BRIDGE mainly comes from expert diversification, we compare with several MoE-style graph learning methods. 
GMoE~\citep{wang2023graph} extends MoE learning to graph domains by explicitly modeling expert diversity and adaptive routing over graph nodes. 
DA-MoE~\citep{yao2025moe} addresses depth sensitivity in graph-level learning by introducing experts with different effective receptive fields and adaptively selecting among them. 
BrainMAP~\citep{wang2025brainmap} is a brain-network-oriented multi-pathway framework that learns multiple activation pathways in brain graphs. 
These baselines are particularly relevant for evaluating whether adaptive routing alone is sufficient, or whether identity-aware tokenization and LLM-guided semantic priors provide additional benefits.

\paragraph{LLM-related methods.}
We also compare with recent LLM-enhanced methods for brain disease analysis. 
BrainPrompt~\citep{xu2025brainprompt} improves neurological condition identification by incorporating multi-level brain prompts. 
The affinity learning framework, ALBFR~\citep{liu2024affinity}, enhances brain function representation learning by modeling affinity relationships between regions and introducing LLM-based supervision. 
BrainTGA~\citep{tan2025text} combines LLM instruction learning with text-graph alignment and wavelet graph transformers for brain disease analysis. 
These baselines help assess whether the advantage of BRIDGE comes from structured expert reasoning and prior-guided graph learning, rather than from incorporating language priors in a generic manner.

\paragraph{Hyperparameter tuning for baselines.}
For fair comparison, all baselines are tuned using the same five-fold cross-validation protocol and the same validation split strategy as BRIDGE. 
For foundational and brain-specific graph baselines, we tune common training hyperparameters, including learning rate, hidden dimension, dropout, weight decay, batch size, and early-stopping patience. 
For MoE-based baselines, including GMoE, DA-MoE, and BrainMAP, we additionally tune routing-related hyperparameters, such as the number of experts or pathways, top-\(k\) selection when applicable, expert diversity or balance regularization, and routing dropout/noise, following the ranges recommended by the original papers. 
The final configuration of each baseline is selected according to validation performance under a comparable search budget and the same computational environment.

\begin{table}[t]
\centering
\small
\setlength{\tabcolsep}{6pt}
\renewcommand{\arraystretch}{1.08}
\caption{Key implementation hyperparameters for the final ABIDE and ADHD models.}
\label{tab:implementation_hparams}
\begin{tabular}{lcc}
\toprule
\textbf{Hyperparameter} & \textbf{ABIDE} & \textbf{ADHD} \\
\midrule
Optimizer & Adam & Adam \\
Learning rate & \(5\times 10^{-4}\) & \(5\times 10^{-4}\) \\
Batch size & 32 & 32 \\
Epochs & 100 & 60 \\
Early stop patience & 24 & 12 \\
Dropout & 0.1 & 0.1 \\
\midrule
Hidden dimension & 128 & 128 \\
LLM hidden dimension & 64 & 64 \\
Top-\(k\) & 2 & 2 \\
Stage-A prior scale \(\gamma\) & 0.35 & 0.5 \\
Prior-alignment weight \(\lambda_{\mathrm{prior}}\) & 0.005 & 0.01 \\
Routing regularization weight \(\lambda_{\mathrm{route}}\) & 0.005 & 0.01 \\
Router noise std & 0.03 & 0.055 \\
\midrule
Soft graph balance & 0.0005 & 0.003 \\
Soft expert balance & 0.0005 & 0.003 \\
Load regularization & 0.002 & 0.01 \\
\bottomrule
\end{tabular}
\end{table}

\subsection{Implementation Details}
\label{app:implementation_details}

We provide additional implementation details for reproducing BRIDGE on ABIDE and ADHD. 
All models are trained using the Adam optimizer. 
We tune the training schedule and regularization strength separately for the two datasets, since ABIDE and ADHD exhibit different routing and prior-guidance preferences. 
Hyperparameters are selected on the validation split. The sensitivity analysis below reports balanced accuracy and ROC-AUC; these metrics are distinct from the operating-point analysis in Section~\ref{supp:threshold}. 
Table~\ref{tab:implementation_hparams} summarizes the key hyperparameters used in the final BRIDGE models.

Unless otherwise specified, both datasets use identity-aware node representations together with both Stage-A and Stage-B LLM guidance. 
For BRIDGE, the expert pool contains GCN, MLP, GT, and CHEB, and sparse routing uses top-\(k=2\). 
Gemini-2.5-Flash is used to generate the structured Stage-A and Stage-B responses, while \texttt{gemini-embedding-001} is used as the text embedding model \(\Phi_{\mathrm{emb}}(\cdot)\) to convert these responses into dense semantic priors. 
To avoid information leakage, Stage-B control reference statistics are estimated only from fold-specific training subjects. 
The generated LLM responses and semantic embeddings are cached within each fold and then used for downstream graph model training and evaluation.

\begin{figure*}[t]
    \centering
    \includegraphics[width=0.95\textwidth]{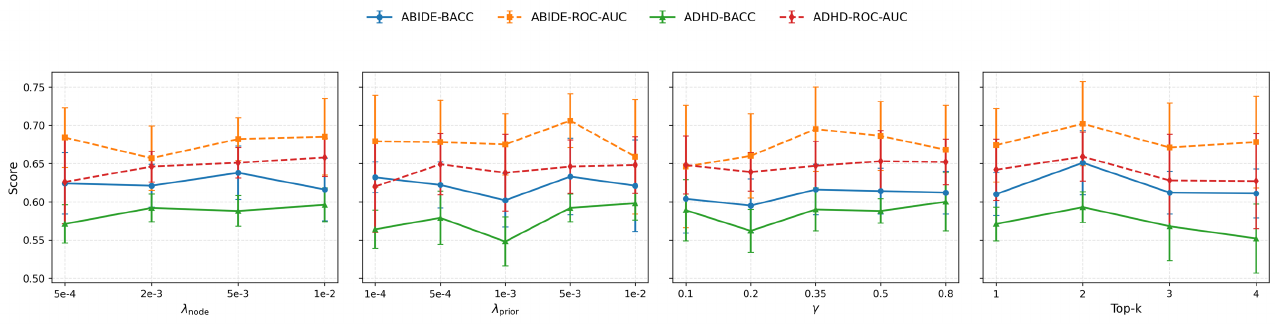}
    \caption{
    Hyperparameter sensitivity of BRIDGE on ABIDE and ADHD.
    }
    \label{fig:hparam_all}
\end{figure*}

\subsection{Hyperparameter Sensitivity}
\label{app:Hyperparameter Sensitivity}
We analyze hyperparameter sensitivity mainly using balanced accuracy (BACC) and ROC-AUC, where BACC is emphasized to better reflect performance under class imbalance. Figure~\ref{fig:hparam_all} summarizes the sensitivity results of BRIDGE on ABIDE and ADHD under four key hyperparameters: the routing regularization weight \(\lambda_{\mathrm{route}}\), the prior-alignment weight \(\lambda_{\mathrm{prior}}\), the Stage-A prior scale \(\gamma\), and the routing sparsity top-\(k\).

Overall, both datasets favor neither vanishing nor overly strong routing/prior regularization, indicating that moderate guidance is needed to shape expert assignment without over-constraining the model. For \(\lambda_{\mathrm{route}}\), ABIDE performs best at a moderate value, leading us to choose \(\lambda_{\mathrm{route}}=0.005\), whereas ADHD prefers a slightly stronger setting and uses \(\lambda_{\mathrm{route}}=0.01\). A similar pattern is observed for \(\lambda_{\mathrm{prior}}\): ABIDE shows a clear optimum around \(0.005\), while ADHD benefits more from stronger prior guidance and adopts \(0.01\).

For the Stage-A prior scale \(\gamma\), ABIDE performs best at a moderate value (\(\gamma=0.35\)), while ADHD tends to benefit from relatively larger values, again suggesting stronger dependence on prior-guided routing. For routing sparsity, both datasets consistently favor sparse expert collaboration, with top-\(k=2\) yielding the best overall trade-off on ABIDE and the strongest balanced performance on ADHD.
Based on these observations, we use top-\(k=2\) for both datasets, while applying moderate regularization to ABIDE and relatively stronger routing/prior guidance to ADHD.

\begin{table*}[t]
\centering
\fontsize{8}{8.8}\selectfont
\setlength{\tabcolsep}{2.6pt}
\renewcommand{\arraystretch}{0.98}
\caption{Computational cost comparison on ABIDE and ADHD.
For runtime and memory metrics, lower is better.}
\label{tab:complexity_all}
\begin{tabular}{l|cccc|cccc}
\toprule
\multirow{2}{*}{Method}
& \multicolumn{4}{c|}{\textbf{ABIDE}}
& \multicolumn{4}{c}{\textbf{ADHD}} \\
\cmidrule(lr){2-5}\cmidrule(lr){6-9}
& Params & Train/epoch (s) & Infer/sample (ms) & GPU Mem (MB)
& Params & Train/epoch (s) & Infer/sample (ms) & GPU Mem (MB) \\
\midrule

MLP
& 31.7K & 0.19$\pm$0.01 & 0.27$\pm$0.02 & 39.48
& 31.7K & 0.25$\pm$0.03 & 0.99$\pm$0.08 & 39.46 \\

GCN
& 31.7K & 0.40$\pm$0.05 & 1.50$\pm$0.32 & 473.50
& 31.7K & 0.34$\pm$0.03 & 1.67$\pm$0.41 & 473.50 \\

CHEB
& 94.2K & 0.39$\pm$0.00 & 1.97$\pm$0.01 & 472.91
& 94.2K & 0.32$\pm$0.01 & 1.97$\pm$0.02 & 472.82 \\

GT
& 126.5K & 1.28$\pm$0.32 & 2.10$\pm$0.77 & 2175.14
& 126.5K & 0.63$\pm$0.01 & 1.19$\pm$0.01 & 2170.63 \\

\midrule

BrainGNN
& 66K & {2.83$\pm$0.04} & 0.59$\pm$0.23 & 501.76 
& 66K & 2.17$\pm$0.06 & 1.00$\pm$0.37 & 481.28 \\

BrainMap
& 113.4K & 2.83$\pm$3.07 & 1.36$\pm$1.37 & 30.36
& 113.4K & 1.13$\pm$0.08 & 0.78$\pm$0.01 & 30.20\\

BrainPrompt
& 3597.0K & 2.11$\pm$0.17 & 0.99$\pm$0.11 & 241.96
& 3597.0K & 1.66$\pm$0.06 & 1.12$\pm$0.02 & 238.66\\

\midrule
BRIDGE
& 806.5K & 2.16$\pm$0.40 & 4.15$\pm$0.01 & 2285.24
& 806.5K & 1.90$\pm$0.05 & 5.90$\pm$0.02 & 2284.84 \\

\bottomrule
\end{tabular}
\end{table*}

\subsection{Computational Cost Analysis}
\label{app:complexity_empirical}

Table~\ref{tab:complexity_all} reports the computational cost comparison on ABIDE and ADHD, including parameter count, average training time per epoch, online inference latency per sample, and peak GPU memory usage. 
Here, online inference latency refers to the graph-learning stage with cached LLM priors, where the Stage-A and Stage-B responses and their semantic embeddings have already been generated offline. 
Thus, the reported latency measures the cost of the neural graph model rather than the full end-to-end cost of generating LLM priors for a new subject.

In terms of model size, BRIDGE uses 806.5K parameters on both datasets. 
This is larger than standard graph backbones such as MLP, GCN, ChebNet, and GT, as expected from its multi-expert architecture and semantic-prior fusion. 
However, it remains much smaller than BrainPrompt (3597.0K parameters), suggesting that the gain of BRIDGE is not simply due to scaling up parameter count, but rather to structured expert specialization and prior-guided routing.

From the runtime perspective, BRIDGE has training cost comparable to stronger brain-specific or LLM-related baselines. 
On ABIDE, its training time per epoch is 2.16s, close to BrainPrompt (2.11s) and lower than BrainGNN and BrainMap (both 2.83s). 
On ADHD, its training time per epoch is 1.90s, again within a similar range. 
This is consistent with the sparse MoE design, where only a subset of experts is activated for each node during training.

For online inference with cached priors, BRIDGE requires 4.15ms per sample on ABIDE and 5.90ms on ADHD. 
These numbers indicate that once LLM priors are available, the graph-learning stage remains efficient at the scale of the evaluated datasets. 
However, for a new unseen subject without cached priors, end-to-end inference also requires constructing the IST summary, generating Stage-A and Stage-B LLM responses, and computing text embeddings. 
Therefore, the full deployment cost depends on the selected LLM backend, API latency, and token budget, which should be considered separately from the online GNN inference time.

The main computational overhead of BRIDGE lies in GPU memory usage, requiring around 2.28GB on both datasets. 
This overhead mainly comes from maintaining multiple graph experts and fusing graph representations with semantic priors. 
Overall, BRIDGE achieves improved diagnostic performance with a clear computational trade-off: it is more expensive than lightweight graph learners, but its online graph-model runtime remains practical when LLM priors are cached, while the offline LLM prior-generation cost must be accounted for in deployment.

\section{Structural Tokenization Analysis}
\subsection{Codebook Statistics and Prototype Semantics}
\label{app:codebook_vis}

To better understand what is captured by the factorized codebooks in IST, we analyze them from two complementary perspectives: prototype usage statistics and prototype-level semantic summaries. 
This analysis is conducted only as a post-hoc visualization after model training and evaluation. 
The statistics reported in this subsection are not used for tokenizer pretraining, LLM prompt construction, semantic-prior generation, model selection, or downstream prediction.

In our tokenizer, each node is represented by a triplet token
\(
\mathbf{s}_i=(k_i^{(m)},k_i^{(t)},k_i^{(p)}),
\)
where the three indices are obtained from three branch-specific vector-quantized codebooks. 
The three branches correspond to three factorized structural views used by IST. 
In the current implementation, we refer to them as the M, T, and P branches, rather than assigning rigid predefined semantics to each branch. 
Therefore, the \emph{M branch}, \emph{T branch}, and \emph{P branch} shown in the figures denote the three independent codebooks from which the three components of the node-level triplet token are selected. 
A \emph{prototype} refers to one discrete codebook entry in a given branch, i.e., one learnable vector-quantized structural prototype. 
Thus, a prototype such as M-59 means prototype 59 in the M branch, T-110 means prototype 110 in the T branch, and P-161 means prototype 161 in the P branch.

\begin{figure}[t]
    \centering
    \includegraphics[width=\linewidth]{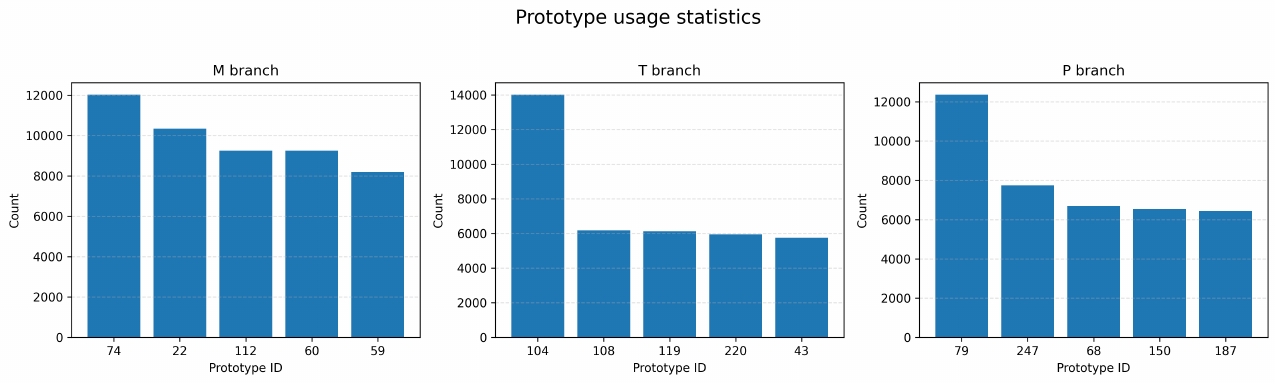}
    \caption{
    Usage of representative prototypes in the three factorized codebooks of IST.
    Bars show the top-5 most frequently activated prototypes in each branch, measured by node grounding count.
    }
    \label{fig:codebook_usage}
\end{figure}

Figure~\ref{fig:codebook_usage} shows the usage statistics of the three branch-specific codebooks. 
In this figure, the vertical axis labeled \emph{Count} is computed as \emph{node grounding count}, namely, the total number of node instances whose branch-specific token is assigned to a given prototype in the post-hoc visualization set. 
In other words, if a node is assigned prototype \(k\) in branch \(r\), then that node contributes one count to prototype \(k\) of branch \(r\). 
This count is not a subject-level count and is not the frequency of a complete triplet token; it is a branch-wise node-level activation count. 
Importantly, these post-hoc counts are used only to visualize prototype utilization and are not used to construct the tokenizer objectives, estimate LLM priors, tune hyperparameters, or select models.

From Figure~\ref{fig:codebook_usage}, we observe that the learned codebooks do not collapse to a single dominant prototype. 
Instead, multiple prototypes are repeatedly activated within each branch. 
For example, in the M branch, several prototypes such as 74, 22, 112, 60, and 59 all appear with high frequency; in the T branch, prototype 104 is the most frequently used, followed by 108, 119, 220, and 43; and in the P branch, prototype 79 is the most frequent, while 247, 68, 150, and 187 are also consistently activated. 
This indicates non-trivial codebook utilization and suggests that the factorized tokenizer does not degenerate into a nearly constant discrete assignment.

\begin{figure}[t]
    \centering
    \includegraphics[width=0.95\linewidth]{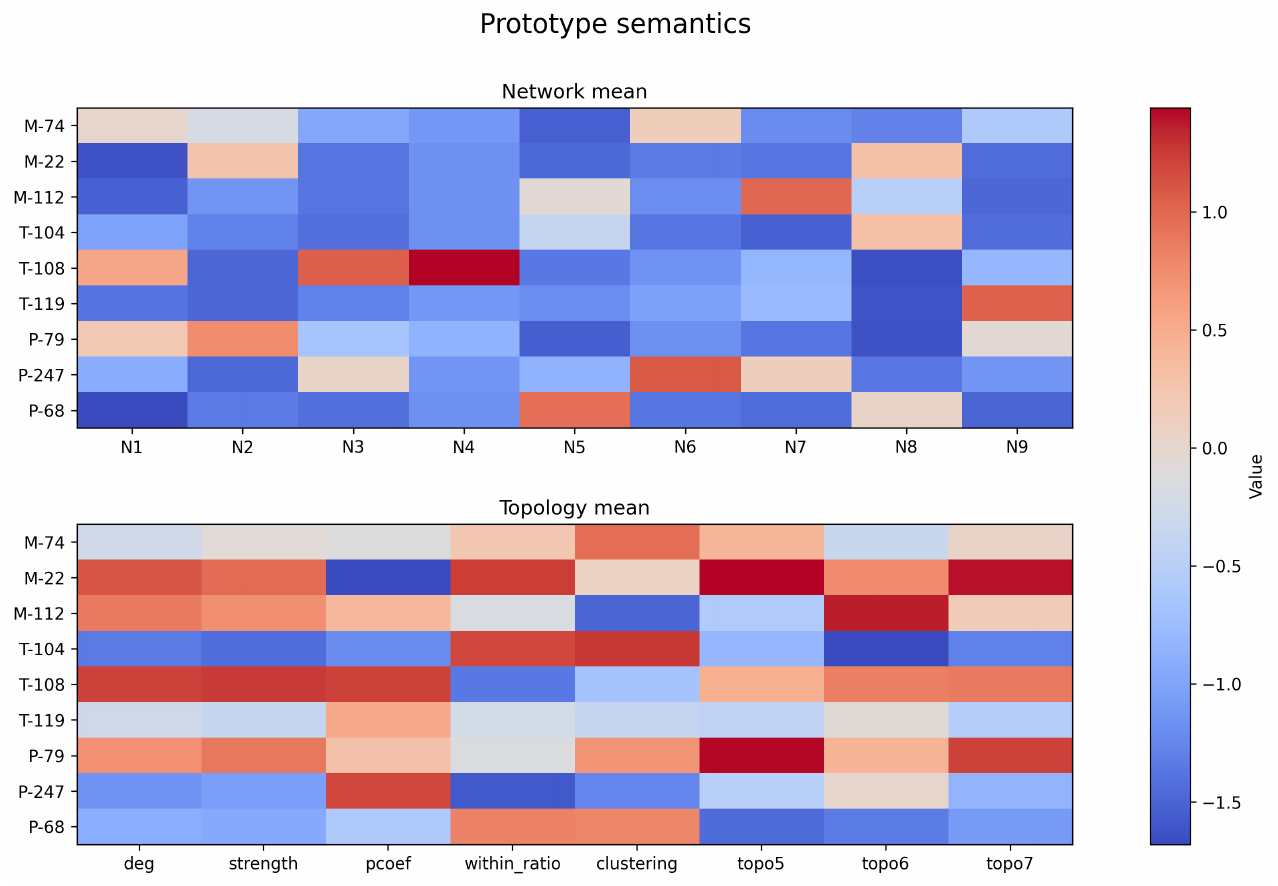}
    \caption{
    Semantic summaries of representative prototypes from the three factorized codebooks of IST.
    For each selected prototype, the network mean and topology mean are computed by averaging the corresponding node-level descriptors over all grounded nodes assigned to that prototype.
    }
    \label{fig:codebook_semantics}
\end{figure}

Figure~\ref{fig:codebook_semantics} further visualizes the semantic summaries of representative prototypes selected from the three branches. 
For each selected prototype, we aggregate grounded nodes assigned to that prototype in the post-hoc visualization set and compute two descriptive summaries by averaging their node-level descriptors. 
The first is the \emph{network mean}, and the second is the \emph{topology mean}. 
These summaries are used only for interpretation and visualization; they are not the raw 128-dimensional prototype embeddings themselves and are not used as additional inputs to the training or evaluation pipeline.

The \emph{network mean} is computed from the network-related part of the identity-aware node descriptor. 
In the current implementation, this corresponds to the 9-dimensional network slice extracted from \(\mathbf{h}_i^{(0)}\). 
The columns N1--N9 in Figure~\ref{fig:codebook_semantics} denote these nine dimensions of the network-related descriptor. 
They summarize the node's network-level structural affiliation pattern in the tokenizer input. 
If explicit functional-network names are available in a later version of the implementation, these dimensions can be replaced with the corresponding named labels; here we use N1--N9 as generic dimension identifiers for the 9-dimensional network descriptor.

The \emph{topology mean} is computed from the topology-related part of the same node descriptor. 
In our current implementation, this corresponds to the 8-dimensional topology slice. 
The columns shown in Figure~\ref{fig:codebook_semantics} have the following meanings: \emph{deg} denotes node degree, \emph{strength} denotes weighted node strength, \emph{pcoef} denotes participation coefficient, \emph{within\_ratio} denotes the within-network connectivity ratio, and \emph{clustering} denotes the clustering coefficient. 
The remaining dimensions, denoted by \emph{topo5}, \emph{topo6}, and \emph{topo7}, are the additional topology-related features returned by the tokenizer preprocessing pipeline in the current implementation. 
Since their exact semantic names are implementation-dependent in the present version, we keep them as generic topology-feature placeholders in the figure.

Several observations can be made from Figure~\ref{fig:codebook_semantics}. 
First, representative prototypes from different branches exhibit visibly different network-level and topology-level summary patterns, suggesting that the three factorized codebooks do not simply replicate one another. 
Second, even within the same branch, different prototypes are associated with different structural tendencies, which indicates that the learned codebooks capture diverse recurring node-identity patterns rather than trivial partitions of node space. 
Third, these prototype summaries provide an interpretable bridge between discrete code assignments and graph-topological characteristics, helping explain why the learned tokens can serve as compact structural evidence for LLM-guided reasoning.

Overall, the results support the design of IST from both the utilization and interpretability perspectives. 
The learned factorized codebooks are actively used and preserve non-trivial diversity across branches and prototypes. 
Because the statistics in this subsection are reported only for post-hoc interpretation, they do not introduce information leakage into tokenizer learning, LLM prior generation, model selection, or downstream prediction.

\begin{table*}[ht]
\centering
\small
\setlength{\tabcolsep}{5pt}
\renewcommand{\arraystretch}{1.05}
\caption{Agreement rates across different LLM backends on ADHD. Comparisons involving Qwen-3.6-Plus are computed on the subset of 15 valid samples for which both Stage-A and Stage-B outputs are available, while Gemini-2.5-Flash vs GPT-5.4-nano is computed on all 20 samples.}
\label{tab:llm_agreement}
\begin{tabular}{lcccc}
\toprule
\textbf{Comparison} & \textbf{S1 Top-1} & \textbf{S1 Full Rank} & \textbf{S2 Decision} & \textbf{S2 Full Rank} \\
\midrule
Qwen-3.6-Plus vs Gemini-2.5-Flash & 33.3\% & 0.0\%  & 33.3\% & 0.0\% \\
Qwen-3.6-Plus vs GPT-5.4-nano     & 100.0\% & 33.3\% & 100.0\% & 0.0\% \\
Gemini-2.5-Flash vs GPT-5.4-nano  & 35.0\% & 0.0\%  & 35.0\% & 0.0\% \\
\bottomrule
\end{tabular}
\end{table*}

\begin{table}[ht]
\centering
\small
\setlength{\tabcolsep}{8pt}
\renewcommand{\arraystretch}{1.05}
\caption{Stage-A top-1 expert distribution across LLM backends on 20 ADHD subjects.}
\label{tab:llm_top1_distribution}
\begin{tabular}{lccc}
\toprule
\textbf{Top-1 Expert} & \textbf{Qwen-3.6-Plus} & \textbf{Gemini} & \textbf{GPT-5.4-nano} \\
\midrule
GCN   & 0  & 11 & 0  \\
GT    & 20 & 7  & 20 \\
CHEB  & 0  & 2  & 0  \\
MLP   & 0  & 0  & 0  \\
\bottomrule
\end{tabular}
\end{table}

\subsection{Codebook Assignment Dependence}
\label{supp:assignment_dependence}
Separate projections and quantization spaces permit complementary discrete assignments without imposing predefined branch semantics. Pairwise MI (NMI) across selected ROI assignments is shown below. Moderate or weak dependence does not prove branch independence or superiority over a single codebook. Utilization and descriptive prototype summaries are reported in the preceding subsection.
\begin{table}[t]\centering\small
\caption{Pairwise MI (NMI) of codebook assignments.}
\begin{tabular}{lccc}\toprule
Data & M--T & M--P & T--P\\\midrule
ABIDE & .562 (.372) & .542 (.396) & .640 (.421)\\
ADHD & .053 (.041) & .028 (.044) & .028 (.030)\\\bottomrule\end{tabular}\end{table}
\subsection{Effect of IST-Based Structured Inputs on LLM Reasoning}
\label{app:input_effectiveness_analysis}

The usefulness of the LLM module in BRIDGE depends strongly on the availability of IST-based structured inputs. As illustrated by the representative comparisons in Table~\ref{tab:ist_vs_noisdt_cases}, IST provides compact structural summaries, discrete topological symbols, and key-node evidence that make the reasoning process more closely tied to subject-specific graph organization rather than generic language priors. In this sense, IST does not merely simplify the input; it provides a more structured interface through which the LLM can access graph-level evidence.

In \textbf{Stage A}, the main effect of IST is to improve the specificity of expert routing. With IST, the LLM is more likely to ground its expert recommendation in explicit token patterns, salient ROIs, and topology-related cues, and the resulting expert preference is more clearly aligned with local clustering, distributed structure, or multi-scale topology. By contrast, the examples without IST in Table~\ref{tab:ist_vs_noisdt_cases} show that Stage-A outputs become more generic and less tightly connected to the structural characteristics of the subject graph, making the routing prior less informative.

In \textbf{Stage B}, IST plays a complementary role by providing structural context for abnormality reasoning. Although the final decision remains primarily driven by abnormal connectivity statistics and representative abnormal edges, the additional structural cues help the LLM organize these abnormalities within a more coherent graph-level interpretation. As shown in Table~\ref{tab:ist_vs_noisdt_cases}, the resulting rationales are generally less generic and more consistent with the subject-specific connectivity pattern when IST is available.

Overall, the comparisons in Table~\ref{tab:ist_vs_noisdt_cases} suggest that the benefit of IST does not come from increasing the linguistic flexibility of the LLM, but from making its reasoning more structured, graph-aware, and reusable for downstream learning. This is consistent with the design of BRIDGE, where the LLM serves as a controlled prior generator rather than a free-form text generator.

\section{Extended LLM Analysis}
\label{app:llm_reasoning_analysis}

This section evaluates backend dependence, practical token usage, standalone diagnosis behavior, prompt sensitivity, and representative outputs of the hierarchical LLM module.

\subsection{Multi-LLM Comparison and the Choice of Gemini}
\label{app:llm_comparison}

We compare multiple LLM backends not to identify the strongest general-purpose model, but to determine which model is most suitable for structured graph-prior generation in our framework. Among the candidates, Gemini-2.5-Flash provides the most favorable balance between output stability, protocol compliance, adaptive routing behavior, and practical scalability, and is therefore adopted as the default LLM backend in the main experiments.

\paragraph{Comparison Setup.}
We compare three LLM backends: Qwen-3.6-Plus, Gemini-2.5-Flash, and GPT-5.4-nano. 
We report the backend names exactly as specified by the OpenRouter model identifiers used in our experiments; thus, GPT-5.4-nano refers to the corresponding OpenRouter backend rather than an official OpenAI model release name. 
All models are evaluated on ADHD subjects using the same two-stage prompting pipeline, matched output schema, and identical downstream input format. 
Our goal is not to compare general language ability, but to assess which model is most compatible with the structured reasoning requirements of BRIDGE, including schema compliance, Stage-A routing adaptivity, and Stage-B evidence-grounded reasoning.

\paragraph{Agreement Analysis.}
Table~\ref{tab:llm_agreement} summarizes the agreement statistics across the evaluated backends. Gemini-2.5-Flash and GPT-5.4-nano show only limited agreement: their Stage-A top-1 agreement is 35.0\%, and their Stage-B final-decision agreement is also 35.0\%, indicating that the two models differ substantially in both routing preference and final abnormality interpretation. Qwen-3.6-Plus is much closer to GPT-5.4-nano than to Gemini-2.5-Flash: on the 15 valid samples, Qwen and GPT agree perfectly in Stage-A top-1 expert and Stage-B final decision, whereas Qwen and Gemini agree on only 33.3\% of the same samples. At the same time, the full-rank agreement remains very low across all model pairs, suggesting that even when different backends arrive at similar coarse decisions, they often organize expert preferences differently at the ranking level.

These results reveal an important distinction among the backends. Gemini-2.5-Flash forms a qualitatively different reasoning pattern from both Qwen-3.6-Plus and GPT-5.4-nano. In particular, Qwen and GPT are both more likely to favor globally expressive experts and to support disorder-positive predictions once moderate abnormal-tail evidence is present, whereas Gemini remains more conservative and more aligned with the intended threshold-governed reasoning protocol in our framework.

\paragraph{Stage-A Expert Preference.}
To better understand the routing behavior, we further summarize the Stage-A top-1 expert distribution in Table~\ref{tab:llm_top1_distribution}. Gemini-2.5-Flash shows clear Stage-A routing adaptivity across subjects, rather than collapsing to a single expert. This is desirable in our setting, since the role of Stage-A is to provide input-dependent graph inductive bias recommendation. In contrast, GPT-5.4-nano ranks Graph Transformer first for all 20 subjects, and Qwen-3.6-Plus does so for its valid outputs, indicating substantially reduced routing adaptivity. In this pilot, Gemini exhibits more diverse top-ranked expert preferences; diversity alone does not establish more accurate reasoning or better use of structural evidence.

This result highlights a second advantage of Gemini-2.5-Flash: it preserves subject-specific routing diversity. Unlike both Qwen-3.6-Plus and GPT-5.4-nano, which collapse almost entirely to a single globally expressive expert, Gemini-2.5-Flash changes its preference across GCN, GT, and CHEB according to the structural cues of each subject. This makes Gemini-2.5-Flash better suited for Stage-A expert recommendation, whose purpose is precisely to provide adaptive graph inductive bias selection rather than a fixed global prior.

\paragraph{Illustrative Case Differences.}
To further illustrate the behavioral differences among LLM backends, we present representative cases in Table~\ref{tab:llm_case_studies}. We focus on two recurring patterns:
(1) Gemini-2.5-Flash can explicitly exploit local structural symbols and prototype-level topology cues in Stage-A, which sometimes leads it to favor GCN where Qwen-3.6-Plus and GPT-5.4-nano prefer GT;
and
(2) both Qwen-3.6-Plus and GPT-5.4-nano more readily produce disorder-positive predictions in Stage-B once moderate-to-strong abnormal tail evidence is present, indicating a less conservative decision boundary than Gemini-2.5-Flash.
For readability, we present lightly condensed paraphrases of the original outputs while preserving their substantive reasoning content.

\begin{table*}[t]
\centering
\fontsize{5.8}{6.6}\selectfont
\setlength{\tabcolsep}{2.5pt}
\renewcommand{\arraystretch}{1.05}
\caption{Representative outputs from different LLM backends on ADHD.}
\label{tab:llm_case_studies}
\resizebox{\textwidth}{!}{%
\begin{tabular}{p{0.8cm}|p{1.6cm}|p{5.8cm}|p{7.0cm}}
\toprule
\textbf{Idx} & \textbf{Setting} & \textbf{Stage-A Output} & \textbf{Stage-B Output} \\
\midrule

\multirow{3}{*}{\textbf{0}}
& \textbf{Qwen-3.6-Plus}
& \texttt{graph\_learning\_rank:} GT, CHEB, GCN, MLP \newline
\texttt{reason:} ``Provided topology tokens are absent and phenotype data is truncated, but ADHD in preadolescents typically requires modeling long-range, cross-network dysconnectivity, making global attention and spectral methods preferable over purely local or structure-agnostic baselines.''
& \texttt{initial\_decision:} 1 \newline
\texttt{reason:} ``The subject shows substantial abnormal tail mass (4.48\% of edges with $|z|\geq 2.0$) and a maximum deviation of $|z|=3.32$, with highly deviant edges spanning frontal, amygdala, motor, and cerebellar networks. This widespread cross-network dysconnectivity supports a disorder-positive prediction.'' \\
\cline{2-4}

& \textbf{Gemini}
& \texttt{graph\_learning\_rank:} GCN, MLP, GT, CHEB \newline
\texttt{reason:} ``Several ROIs, including \textit{Temporal\_Pole\_Sup\_L} and \textit{Frontal\_Mid\_Orb\_R}, exhibit prototype pattern \texttt{P:141} with high clustering, indicating strong local and tightly coupled connectivity. GCN is therefore most suitable for capturing these neighborhood-based structural characteristics.''
& \texttt{initial\_decision:} 0 \newline
\texttt{reason:} ``The subject is classified as control because, although $p99_{\mathrm{abs\_corr\_z}}=2.45$ meets the strong-tail criterion, the strict tail mass at $t230$ remains insufficient ($\mathrm{frac}=0.016$, count$=108$), which falls below the required 0.030 fraction for a disorder-positive classification.'' \\
\cline{2-4}

& \textbf{GPT-5.4-nano}
& \texttt{graph\_learning\_rank:} GT, CHEB, MLP, GCN \newline
\texttt{reason:} ``The topology cues indicate strong modular organization across multiple canonical networks, with long-range system-level integration and multi-scale structure in distributed cortex and cerebellum. This favors globally expressive models such as Graph Transformer.''
& \texttt{initial\_decision:} 1 \newline
\texttt{reason:} ``Strong ADHD-vs-control graph abnormality is observed, with heavy abnormal tail burden ($|z|\geq 2.0$: 299/6670; $|z|\geq 2.3$: 102/6670), extreme edges, and high-impact ROIs including amygdala and sensorimotor/cerebellar regions, supporting a disorder-positive prediction.'' \\
\midrule

\multirow{3}{*}{\textbf{1}}
& \textbf{Qwen-3.6-Plus}
& \texttt{graph\_learning\_rank:} GT, CHEB, GCN, MLP \newline
\texttt{reason:} ``ADHD in early adolescence typically involves disrupted long-range connectivity and altered modular organization across distributed networks. Given the limited structural tokens, Graph Transformer is prioritized for global attention and cross-module interactions, followed by ChebNet for multi-scale spectral topology, GCN for local aggregation, and MLP as a structure-agnostic baseline.''
& \texttt{initial\_decision:} 1 \newline
\texttt{reason:} ``The subject exhibits a significant abnormal tail mass (2.6\% of edges exceed $|z|>2.0$) with a maximum deviation of $|z|=4.48$. Highly deviant decreased connectivity is concentrated in frontal-orbital and cerebellar regions, consistent with fronto-cerebellar circuit disruptions in ADHD, supporting a disorder-positive prediction.'' \\
\cline{2-4}

& \textbf{Gemini}
& \texttt{graph\_learning\_rank:} GCN, MLP, GT, CHEB \newline
\texttt{reason:} ``The structural symbol input for regions such as \textit{Rectus\_R} and \textit{Olfactory\_L} frequently includes prototype \texttt{M:28}, which shows high local clustering. This indicates predominantly local, neighborhood-based connectivity, making GCN the most suitable expert.'' 
& \texttt{initial\_decision:} 0 \newline
\texttt{reason:} ``The subject is classified as control because the global abnormality evidence does not meet the diagnostic criteria. The p99 and p995 absolute correlation z-scores remain below the required thresholds, although the most abnormal edge (\textit{Parietal\_Inf\_R}--\textit{Temporal\_Pole\_Mid\_R}) reaches an absolute z-score of 2.86.'' \\
\cline{2-4}

& \textbf{GPT-5.4-nano}
& \texttt{graph\_learning\_rank:} GT, CHEB, MLP, GCN \newline
\texttt{reason:} ``Topology cues indicate multi-network organization with meaningful cross-network integration, alongside strong within-network coherence. This favors models that capture long-range and cross-module interactions, with Graph Transformer ranked first.''
& \texttt{initial\_decision:} 1 \newline
\texttt{reason:} ``Graph abnormality is strong: the most extreme tail shows max $|z|=4.48$, with substantial edge-tail mass and several highly deviant orbitofrontal/rectus decreases, plus cerebellar and striatal involvement, supporting a disorder-positive interpretation.'' \\
\midrule

\multirow{3}{*}{\textbf{2}}
& \textbf{Qwen-3.6-Plus}
& \texttt{graph\_learning\_rank:} GT, CHEB, GCN, MLP \newline
\texttt{reason:} ``Pediatric ADHD typically involves disrupted long-range functional connectivity and altered global network topology. Graph Transformers best capture these cross-module interactions, followed by ChebNet for multi-scale spectral filtering, while GCN and MLP are less optimal due to local smoothing bias and lack of structural awareness.''
& \texttt{initial\_decision:} 1 \newline
\texttt{reason:} ``The subject exhibits substantial abnormal tail mass (13.3\% of edges with $|z|>2.0$, 8.0\% with $|z|>2.3$) and extreme deviations (max $|z|=4.02$), particularly involving decreased connectivity in cingulate and frontal orbital regions. This widespread network disruption strongly supports a disorder-positive prediction.'' \\
\cline{2-4}

& \textbf{Gemini}
& \texttt{graph\_learning\_rank:} GT, CHEB, MLP, GCN \newline
\texttt{reason:} ``The structural patterns for regions such as \textit{Temporal\_Mid\_L} and \textit{Frontal\_Sup\_Medial\_L}, especially prototypes with negative topology means, suggest non-local and distributed interactions. A Graph Transformer is therefore most suitable for capturing long-range dependencies and hub-like cross-region interactions.'' 
& \texttt{initial\_decision:} 0 \newline
\texttt{reason:} ``The subject is classified as control because the global abnormality evidence does not meet the diagnostic criteria, with $p99_{\mathrm{abs\_corr\_z}}=2.31$, $p995_{\mathrm{abs\_corr\_z}}=2.42$, and $\mathrm{frac}_{230}=0.0105$ (70 edges), below the required threshold. Although some strong individual edges exist, the evidence for widespread abnormality remains insufficient.'' \\
\cline{2-4}

& \textbf{GPT-5.4-nano}
& \texttt{graph\_learning\_rank:} GT, CHEB, MLP, GCN \newline
\texttt{reason:} ``The provided topology is strongly modular across canonical networks, with long-range FPN--DAN coupling and DMN-related interference, suggesting the need for global cross-network integration plus multi-scale structure handling.'' 
& \texttt{initial\_decision:} 1 \newline
\texttt{reason:} ``The subject shows strong abnormal connectivity tail evidence, with high extreme-edge mass ($|z|\geq 2.0$: 889/6670; $|z|\geq 2.3$: 531/6670) and large maximum deviation. Top abnormal edges involve DMN/midline hubs and hippocampal circuitry, supporting an ADHD-related dysconnectivity pattern.'' \\
\bottomrule
\end{tabular}%
}
\end{table*}

These cases further clarify the advantages of Gemini-2.5-Flash. In Stage-A, Gemini-2.5-Flash can explicitly exploit local prototype-level topology cues, which enables more input-sensitive routing decisions instead of collapsing toward a nearly fixed preference for globally expressive experts. By contrast, Qwen-3.6-Plus often relies more on generic ADHD-related assumptions about long-range dysconnectivity, leading it to prioritize Graph Transformer and ChebNet across different subjects. In Stage-B, Gemini-2.5-Flash remains much closer to the intended threshold-governed reasoning protocol, while both Qwen-3.6-Plus and GPT-5.4-nano more often interpret abnormal-tail evidence as sufficient for a disorder-positive decision. Representative Qwen consistently prioritizes GT/CHEB and produces positive Stage-B judgments on the shown cases. 

To verify whether these qualitative differences translate into downstream utility, we further compare the final BRIDGE classification performance obtained with different LLM-generated priors on ADHD, as summarized in Table~\ref{tab:llm_backend_perf}.

\begin{table}[t]
\centering
\small
\setlength{\tabcolsep}{5pt}
\renewcommand{\arraystretch}{1.05}
\caption{Downstream BRIDGE performance under different LLM backends on ADHD.}
\label{tab:llm_backend_perf}
\begin{tabular}{lcccc}
\toprule
\textbf{LLM Backend} & \textbf{ACC} $\uparrow$ & \textbf{AUC} $\uparrow$ & \textbf{PRE} $\uparrow$ & \textbf{F1} $\uparrow$ \\
\midrule
Qwen-3.6-Plus    & 63.67$\pm$2.14 & 64.51$\pm$3.01 & 51.21$\pm$2.45 & 44.82$\pm$3.63 \\
GPT-5.4-nano     & 64.06$\pm$1.91 & 65.17$\pm$2.39 & 51.39$\pm$3.80 & 45.09$\pm$4.42 \\
Gemini-2.5-Flash & \textbf{65.62$\pm$2.28} & \textbf{65.82$\pm$3.38} & \textbf{54.28$\pm$4.60} & \textbf{47.02$\pm$4.95} \\
\bottomrule
\end{tabular}
\end{table}

The downstream results are consistent with the qualitative observations above. Gemini-2.5-Flash achieves the best performance across all reported metrics, reaching 65.62\% ACC, 65.82\% AUC, 54.28\% precision, and 47.02\% F1. GPT-5.4-nano performs slightly worse, with 64.06\% ACC and 65.17\% AUC, while Qwen-3.6-Plus yields the lowest performance, with 63.67\% ACC and 64.51\% AUC. Although the performance gaps are moderate, the trend is consistent with the observed differences in Stage-A and Stage-B reasoning behavior: Gemini provides more adaptive Stage-A routing recommendations and remains more conservative in Stage-B evidence-grounded reasoning, whereas both GPT-5.4-nano and Qwen-3.6-Plus show stronger tendencies toward globally expressive expert preference and more aggressive disorder-positive judgments.

\paragraph{Why Gemini is More Suitable in Our Setting.}
Taken together, the agreement statistics, expert-preference patterns, representative cases, practical token usage, and downstream performance all point to the same conclusion. The advantage of Gemini-2.5-Flash in our framework can be summarized in three aspects. First, Gemini-2.5-Flash is more \emph{protocol-consistent}. It better follows the threshold-governed abnormality reasoning process and avoids turning borderline evidence into overly aggressive positive predictions. Second, Gemini-2.5-Flash is more \emph{routing-adaptive}. In Stage-A, it does not collapse to a nearly fixed preference for globally expressive experts, but instead adjusts the preferred expert according to local, non-local, and multi-scale structural cues encoded by the IST inputs. Third, Gemini-2.5-Flash is more \emph{practically reliable}. Compared with GPT-5.4-nano, it yields a more conservative and better-controlled decision boundary; compared with Qwen-3.6-Plus, it makes fuller use of subject-specific structural evidence rather than relying primarily on generic disease priors or broad long-range dysconnectivity assumptions. Although Qwen-3.6-Plus shows lower observed token usage in pilot runs, its outputs are less adaptive in Stage-A and less conservative in Stage-B. Taken together, these properties make Gemini-2.5-Flash the most suitable default backend for our structured brain-graph reasoning framework.

\subsection{Practical Token Usage of the Two-Stage LLM Pipeline}
\label{app:llm_token_usage}

To provide a practical estimate of inference cost, we measured token usage for the two-stage LLM pipeline during 20-subject pilot runs.
For Gemini-2.5-Flash, Stage-A consumed 280,592 tokens, and Stage-B consumed 370,975 tokens, corresponding to 14,030 and 18,549 tokens per subject on average, respectively.
For GPT-5.4-nano, Stage-A consumed 417,428 tokens, and Stage-B consumed 484,158 tokens, corresponding to 20,871 and 24,208 tokens per subject, respectively.
For Qwen-3.6-Plus, Stage-A consumed 49,117 tokens, and Stage-B consumed 112,714 tokens, corresponding to 2,456 and 5,636 tokens per subject, respectively.

Overall, GPT-5.4-nano is the most token-intensive backend among the evaluated models, whereas Qwen-3.6-Plus shows the lowest observed token usage in this pilot setting.
Nevertheless, Gemini-2.5-Flash remains the default backend in our framework because it strikes the most favorable balance among protocol compliance, practical cost, and stability for large-scale cache generation.
We note that the Qwen-3.6-Plus pilot run encountered a small number of Stage-B failures, so its token usage should be interpreted as an observed pilot-run cost rather than a fully failure-free estimate.

\begin{table}[t]
\centering
\small
\setlength{\tabcolsep}{5pt}
\renewcommand{\arraystretch}{1.05}
\caption{Practical token usage of different LLM backends on 20-subject pilot runs. For Qwen-3.6-Plus, the reported values correspond to the observed pilot-run cost; the run encountered a small number of Stage-B failures.}
\label{tab:llm_token_usage}
\begin{tabular}{lccc}
\toprule
\textbf{Backend} & \textbf{Stage-A} & \textbf{Stage-B} & \textbf{Avg./subject} \\
\midrule
Gemini-2.5-Flash & 280,592 & 370,975 & 32,579 \\
GPT-5.4-nano     & 417,428 & 484,158 & 45,079 \\
Qwen-3.6-Plus    & 49,117  & 112,714 & 8,092 \\
\bottomrule
\end{tabular}
\end{table}

\subsection{Standalone LLM Diagnosis}
\label{app:llm_direct_diagnosis}

To clarify the role of the hierarchical LLM module in BRIDGE, we additionally evaluate a standalone diagnosis setting in which disease labels are directly parsed from the Stage-B LLM outputs, without graph learning, expert routing, or graph-level representation refinement. In this setting, the LLM is asked to produce the final disorder/control judgment purely from the structured symbolic and abnormality summaries, and the resulting textual outputs are mapped to binary labels for evaluation.

\begin{table}[t]
\centering
\small
\setlength{\tabcolsep}{5pt}
\renewcommand{\arraystretch}{1.05}
\caption{Performance (\%) of standalone LLM diagnosis obtained by directly parsing disease labels from Stage-B outputs.}
\label{tab:llm_direct_diagnosis}
\begin{tabular}{lccccc}
\toprule
Dataset & ACC $\uparrow$ & AUC $\uparrow$ & PRE $\uparrow$ & F1 $\uparrow$ & Unparsable / Valid Parsed $\downarrow$ \\
\midrule
ABIDE & 48.25 & 52.01 & 44.36 & 36.26 & 8.30 \\
ADHD  & 40.14 & 50.34 & 41.14 & 51.09 & 4.35 \\
\bottomrule
\end{tabular}
\end{table}

\begin{figure*}[t]
    \centering
    \includegraphics[width=0.9\textwidth]{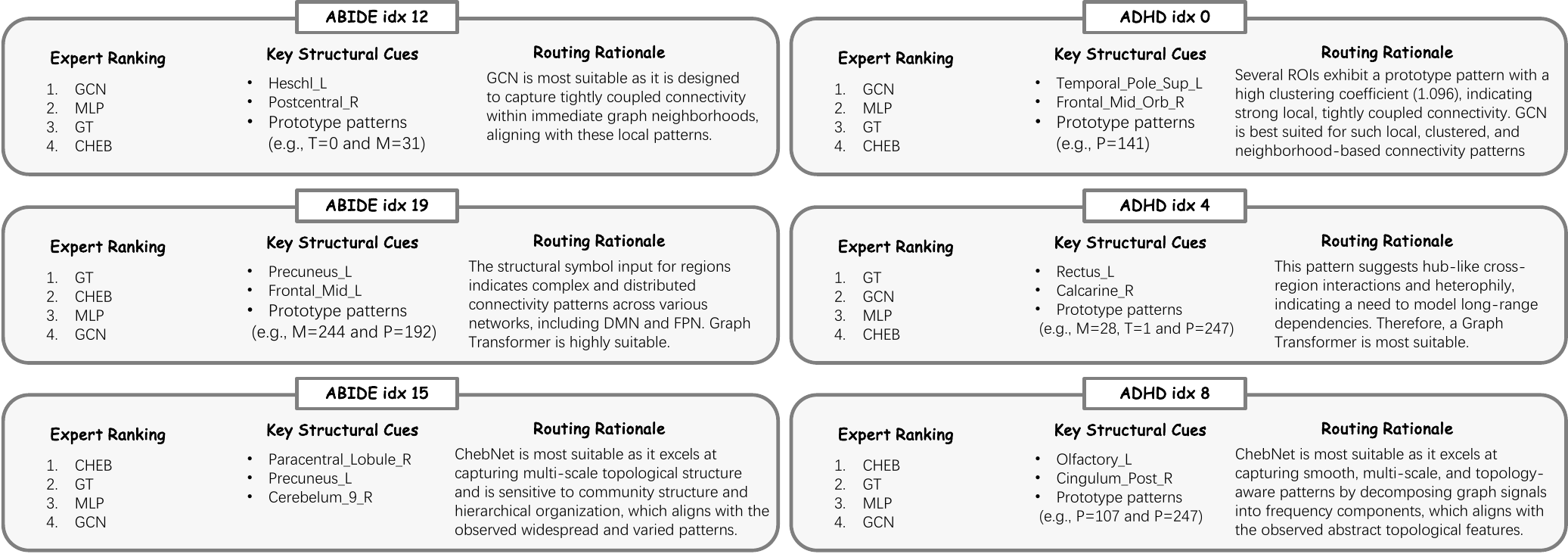}
    \caption{
    Additional examples of Stage-A LLM reasoning on ABIDE and ADHD.
    }
    \label{fig:app_stageA_llm_cases}
\end{figure*}

\begin{figure*}[t]
    \centering
    \includegraphics[width=0.9\textwidth]{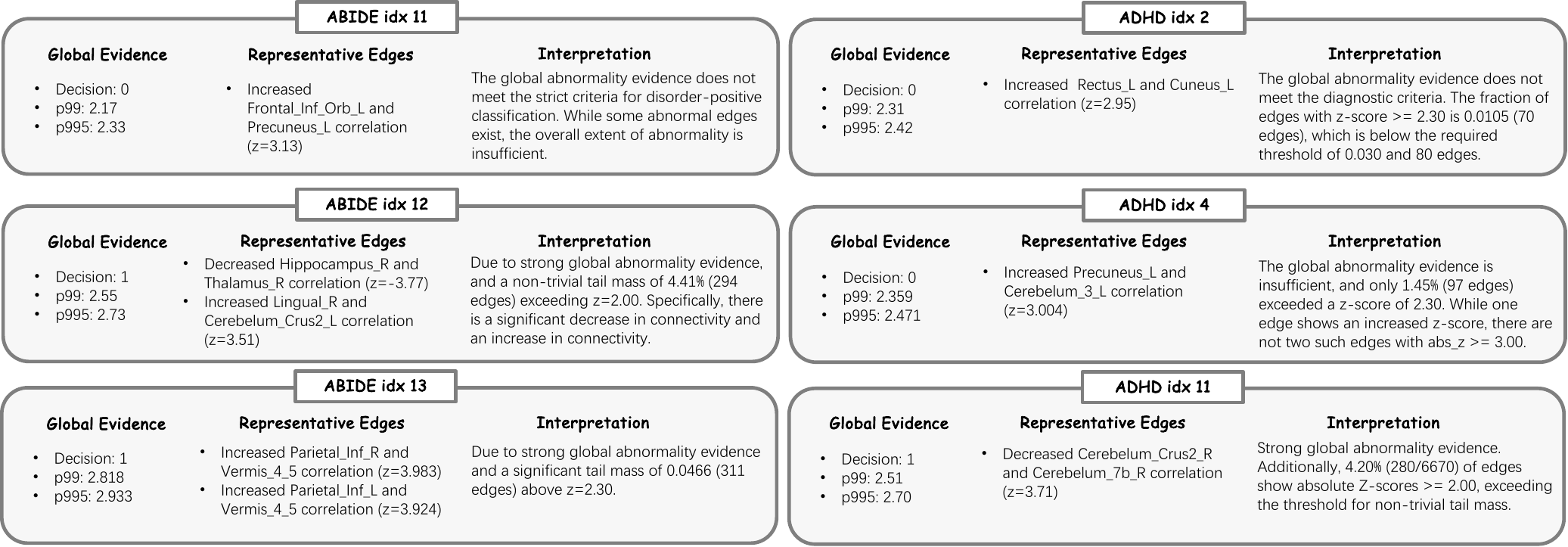}
    \caption{
    Additional examples of Stage-B LLM reasoning on ABIDE and ADHD.
    }
    \label{fig:app_stageB_llm_cases}
\end{figure*}

As shown in Table~\ref{tab:llm_direct_diagnosis}, direct label prediction from Stage-B outputs yields only near-chance discrimination on both datasets.
On ABIDE, the standalone LLM reaches 48.25\% ACC and 52.01\% AUC, indicating only marginal separation between disorder and control groups despite the availability of structured symbolic and abnormality summaries.
On ADHD, although the F1 score is relatively higher at 51.09\%, the overall ACC and AUC remain low at 40.14\% and 50.34\%, suggesting that the apparent gain in class-specific overlap does not translate into stable dataset-level discrimination.

The weak performance cannot be explained simply by output parsing failure.
Even with relatively limited unparsable outputs compared with the valid parsed cases, direct LLM-only reasoning still fails to provide a reliable diagnostic prediction.
In other words, the hierarchical LLM module does not function well as a standalone classifier, even when it is given structured symbolic summaries and graph-level abnormality evidence.

This observation is consistent with the ablation findings in the main text.
The contribution of the LLM in BRIDGE does not come from replacing graph learning with free-form language prediction.
Instead, its value lies in producing high-level semantic priors that are injected into expert routing (Stage-A) and graph-level fusion (Stage-B), where they complement subject-specific topological evidence.
The strong performance of the full model, together with the weak standalone LLM diagnosis shown here, therefore supports our central design choice: LLM reasoning is most useful when it guides topology-aware graph learning rather than substitutes for it.

More broadly, these results also help explain why the Stage-A and Stage-B priors should be interpreted as \emph{guidance signals} rather than direct decision modules.
Stage-A contributes by aligning structural summaries with suitable graph inductive biases, while Stage-B contributes by summarizing graph-level abnormality evidence into a semantically meaningful prior.
Neither stage is sufficient on its own to replace the graph learner, but both become effective when embedded into the full BRIDGE framework.

\subsection{Case Studies and Input Analysis for Hierarchical LLM Reasoning}
\label{app:additional_case_studies}

This section extends the qualitative analysis in the main text with additional case studies from ABIDE and ADHD, and further explains why the structured inputs improve hierarchical LLM reasoning. Taken together, these cases reinforce three observations: 
(1) Stage-A expert routing is consistently grounded in subject-specific structural and topological cues; 
(2) Stage-B final prediction is supported by both global abnormality statistics and concrete abnormal edges; and 
(3) The effectiveness of the LLM comes from structured evidence integration rather than unconstrained language generation.

\subsubsection{Additional Stage-A Routing Cases}
\label{app:stage1_cases}

Figure~\ref{fig:app_stageA_llm_cases} provides additional Stage-A routing examples from ABIDE and ADHD. These cases illustrate how the generated responses refer to IST-derived structural evidence when recommending graph experts; they do not establish that the textual rationale faithfully reflects the generation process.

\paragraph{ABIDE.}
The additional ABIDE cases again exhibit three recurring routing patterns. In \textbf{ABIDE idx 12}, the LLM favors \textbf{GCN} because regions such as \textit{Heschl\_L} and \textit{Postcentral\_R} are associated with tokens \(T=0\) and \(M=31\), indicating strongly local and tightly coupled organization. In \textbf{ABIDE idx 19}, the preferred expert shifts to \textbf{GT}, where \textit{Precuneus\_L} and \textit{Frontal\_Mid\_L}, together with tokens \(M=244\) and \(T=192\), are interpreted as distributed structure spanning higher-order systems such as the DMN and FPN. In \textbf{ABIDE idx 15}, the LLM instead selects \textbf{CHEB}, supported by widespread structural variation across \textit{Paracentral\_Lobule\_R}, \textit{Precuneus\_L}, and \textit{Cerebelum\_9\_R}, which is described as multi-scale and hierarchy-sensitive topology.

\paragraph{ADHD.}
The ADHD cases follow the same logic. In \textbf{ADHD idx 0}, the LLM assigns the graph to \textbf{GCN}, highlighting \textit{Temporal\_Pole\_Sup\_L}, \textit{Frontal\_Mid\_Orb\_R}, and token \(P=141\), together with a high clustering coefficient, as evidence of strongly local neighborhood structure. In \textbf{ADHD idx 4}, the top-ranked expert becomes \textbf{GT}, where \textit{Rectus\_L} and \textit{Calcarine\_R}, along with tokens \(M=28\), \(T=1\), and \(P=247\), are interpreted as hub-like and heterophilous interactions requiring long-range modeling. In \textbf{ADHD idx 8}, the LLM favors \textbf{CHEB}, citing \textit{Olfactory\_L}, \textit{Cingulum\_Post\_R}, and prototype patterns such as \(P=107\) and \(P=247\), and explicitly linking them to smooth, multi-scale, and topology-aware graph structure.

\paragraph{Additional interpretation.}
Across both datasets, these examples reinforce the same conclusion as the main text: Stage-A performs a meaningful expert-matching step rather than generating free-form rationales. Local clustered structure is repeatedly aligned with local aggregation experts such as GCN, distributed or cross-region structure is aligned with GT, and multi-scale topology-aware structure is aligned with spectral experts such as CHEB.

\subsubsection{Additional Stage-B Cases}
\label{app:stage2_cases}

Complementing the Stage-A routing cases, Figure~\ref{fig:app_stageB_llm_cases} provides additional Stage-B examples from ABIDE and ADHD, including both control and disorder-positive subjects. The responses refer to global abnormality strength, abnormal tail mass, and representative connections, illustrating the evidence emphasized by the prompt.

\paragraph{ABIDE.}
The additional ABIDE cases illustrate both rejection and acceptance patterns. In \textbf{ABIDE idx 11}, the subject remains control because the global abnormality evidence is weak, with \(p99_{\mathrm{abs\_corr\_z}}=2.17\) and \(p995_{\mathrm{abs\_corr\_z}}=2.33\), both below the required thresholds, even though an increased abnormal edge between \textit{Frontal\_Inf\_Orb\_L} and \textit{Precuneus\_L} reaches \(z=3.13\). By contrast, \textbf{ABIDE idx 12} is classified as disorder-positive because it satisfies all three requirements simultaneously: strong global evidence (\(p99=2.55\), \(p995=2.73\)), non-trivial tail mass (\(4.41\%\), 294 edges), and concrete abnormal edges, including decreased \textit{Hippocampus\_R}--\textit{Thalamus\_R} connectivity \((z=-3.77)\) and increased \textit{Lingual\_R}--\textit{Cerebelum\_Crus2\_L} connectivity \((z=3.51)\). \textbf{ABIDE idx 13} provides a second positive example with even stronger global evidence (\(p99=2.818\), \(p995=2.933\)) and substantial abnormal mass (\(0.0466\), 311 edges above threshold), supported by increased \textit{Parietal\_Inf\_R}--\textit{Vermis\_4\_5} connectivity \((z=3.983)\) and \textit{Parietal\_Inf\_L}--\textit{Vermis\_4\_5} connectivity \((z=3.924)\).

\paragraph{ADHD.}
The ADHD cases exhibit the same conservative logic. In \textbf{ADHD idx 2}, the subject remains control because the global abnormality evidence is insufficient: \(p99_{\mathrm{abs\_corr\_z}}=2.31\), \(p995_{\mathrm{abs\_corr\_z}}=2.42\), and only \(0.0105\) of edges (70 edges) exceed the \(z \geq 2.30\) threshold. Although the \textit{Rectus\_L}--\textit{Cuneus\_L} edge appears abnormal \((|z|=2.95)\), the overall evidence for widespread abnormality is still too weak. A similar pattern appears in \textbf{ADHD idx 4}, where the subject is also rejected despite one strong increased edge, \textit{Precuneus\_L}--\textit{Cerebelum\_3\_L} \((z=3.004)\), because the global evidence remains limited (\(p99=2.359\), \(p995=2.471\)) and only \(1.45\%\) of edges exceed the tail threshold; moreover, there are not two edges with \(|z| \geq 3.00\). In contrast, \textbf{ADHD idx 11} is classified as disorder-positive because the graph shows both sufficiently strong tail evidence (\(p99=2.51\), \(p995=2.70\)) and non-trivial abnormal mass (\(4.20\%\), 280/6670 edges), together with a concrete decreased abnormal edge between \textit{Cerebelum\_Crus2\_R} and \textit{Cerebelum\_7b\_R} \((|z|=3.71)\).

\paragraph{Additional interpretation.}
Across both datasets, these additional cases reinforce the same conclusion: Stage-B does not simply respond to one or two salient abnormal connections. Instead, it follows a conservative graph-level reasoning strategy, accepting a subject only when strong global abnormality evidence, sufficient tail mass, and concrete edge-level support are all present. This makes the final reasoning process more faithful to the intended decision rule and more stable than a strategy that would trigger on isolated outliers alone.

\begin{table*}[t]
\centering
\fontsize{5.8}{6.6}\selectfont
\setlength{\tabcolsep}{2.5pt}
\renewcommand{\arraystretch}{1.05}
\caption{Representative LLM outputs with and without IST inputs on ADHD. }
\label{tab:ist_vs_noisdt_cases}
\resizebox{\textwidth}{!}{%
\begin{tabular}{p{0.8cm}|p{1.4cm}|p{5.8cm}|p{7.0cm}}
\toprule
\textbf{Idx} & \textbf{Setting} & \textbf{Stage-A Output} & \textbf{Stage-B Output} \\
\midrule

\multirow{2}{*}{\textbf{0}}
& \textbf{w/ IST}
& \texttt{graph\_learning\_rank:} GCN, MLP, GT, CHEB \newline
\texttt{reason:} ``Several ROIs, including \textit{Temporal\_Pole\_Sup\_L} and \textit{Frontal\_Mid\_Orb\_R}, exhibit prototype pattern \texttt{P:141} with a high clustering coefficient (1.096), indicating strong local and tightly coupled connectivity. GCN is therefore most suitable for capturing these neighborhood-based structural characteristics.''
& \texttt{initial\_decision:} 0 \newline
\texttt{reason:} ``The subject is classified as control because, although $p99\_{\mathrm{abs\_corr\_z}}=2.45$ meets the strong-tail criterion, the strict tail mass at $t230$ remains insufficient ($\mathrm{frac}=0.016$, count$=108$), which falls below the required 0.030 fraction for a disorder-positive classification.'' \\
\cline{2-4}

& \textbf{w/o IST}
& \texttt{graph\_learning\_rank:} GCN, MLP, GT, CHEB \newline
\texttt{reason:} ``The specific structural symbol input for this subject is not available. In the absence of explicit structure-aware evidence, GCN is ranked first because it is generally suitable for capturing local, clustered connectivity patterns and is robust for modular subgraphs with strong within-module coherence.''
& \texttt{initial\_decision:} 0 \newline
\texttt{reason:} ``The subject is classified as control because the strong tail evidence condition for abnormality was not met, with $p99\_{\mathrm{abs\_corr\_z}}=2.38$ and $p995\_{\mathrm{abs\_corr\_z}}=2.51$. While some abnormal edges exist, the overall magnitude and extent of abnormality do not meet the diagnostic criteria.'' \\
\midrule

\multirow{2}{*}{\textbf{2}}
& \textbf{w/ IST}
& \texttt{graph\_learning\_rank:} GT, CHEB, MLP, GCN \newline
\texttt{reason:} ``The structural patterns for regions such as \textit{Temporal\_Mid\_L} and \textit{Frontal\_Sup\_Medial\_L}, especially prototypes with negative topology means, suggest non-local and distributed interactions. A Graph Transformer is therefore most suitable for capturing long-range dependencies and hub-like cross-region interactions.''
& \texttt{initial\_decision:} 0 \newline
\texttt{reason:} ``The subject is classified as control because the global abnormality evidence does not meet the diagnostic criteria, with $p99\_{\mathrm{abs\_corr\_z}}=2.31$ and $p995\_{\mathrm{abs\_corr\_z}}=2.42$. The fraction of edges with $|z|\geq 2.30$ is 0.0105 (70 edges), below the required threshold. Although some strong individual edges exist, such as \textit{Rectus\_L}--\textit{Cuneus\_L} ($|z|=2.95$), the evidence for widespread abnormality is insufficient.'' \\
\cline{2-4}

& \textbf{w/o IST}
& \texttt{graph\_learning\_rank:} CHEB, GT, MLP, GCN \newline
\texttt{reason:} ``No specific structural symbol input was provided. In the absence of explicit structural patterns, a multi-scale approach is generally preferred, so CHEB is ranked first because it is suitable for capturing diverse topological patterns across different scales.''
& \texttt{initial\_decision:} 1 \newline
\texttt{reason:} ``The subject is classified as disorder-positive due to strong evidence of abnormal connectivity, with $p99\_{\mathrm{abs\_corr\_z}}=3.08$ and $p995\_{\mathrm{abs\_corr\_z}}=3.29$. A significant tail mass is observed, with 7.96\% (531 edges) having an absolute Z-score $\geq 2.30$, indicating widespread abnormality rather than isolated edge-level deviations.'' \\
\midrule

\multirow{2}{*}{\textbf{3}}
& \textbf{w/ IST}
& \texttt{graph\_learning\_rank:} CHEB, GT, MLP, GCN \newline
\texttt{reason:} ``The structural symbol input for regions such as \textit{Precuneus\_R} and \textit{Frontal\_Sup\_Orb\_R} shows prototype \texttt{M:106} with negative \texttt{topology\_mean} values, while other regions such as \textit{Olfactory\_R} show positive topology components. CHEB is best suited for these topology-aware and multi-scale patterns, as it captures both smooth and localized components of graph signals.'' 
& \texttt{initial\_decision:} 0 \newline
\texttt{reason:} ``The subject is classified as control because, despite strong tail evidence ($p99=2.515$, $p995=2.739$), the strict tail-mass criterion is not satisfied ($\mathrm{frac}_{230}=0.018<0.030$). Abnormal decreased connectivity is observed between \textit{Cingulum\_Post\_R} and \textit{Cuneus\_R} ($z=-3.65$), as well as between \textit{Supp\_Motor\_Area\_L} and \textit{Frontal\_Mid\_Orb\_L} ($z=-3.38$).'' \\
\cline{2-4}

& \textbf{w/o IST}
& \texttt{graph\_learning\_rank:} CHEB, GT, MLP, GCN \newline
\texttt{reason:} ``No specific structural symbol input was provided. In the absence of explicit structural patterns, a multi-scale approach is generally preferred, so CHEB is ranked first because it is suitable for capturing diverse topological patterns across different scales.''
& \texttt{initial\_decision:} 0 \newline
\texttt{reason:} ``The subject remains control despite the presence of a strong abnormal edge (e.g., \textit{Frontal\_Sup\_Orb\_R}--\textit{Frontal\_Mid\_Orb\_L}) because the overall graph-wide abnormality is still insufficient for a disorder-positive classification.'' \\
\bottomrule
\end{tabular}%
}
\end{table*}

\subsection{Sensitivity to Prompt Content and Expert Ordering}
\label{supp:prompt_perturbations}
We examine two perturbations of Stage A. First, a simplified prompt retains the task, M/T/P structural evidence, and basic expert mechanisms while removing detailed network-specific mappings and explicit expert-preference rules. Second, we reorder the four expert descriptions while preserving their content. The fixed template and generation configuration are otherwise retained as reported for the experiments.
\begin{table}[t]
\centering\small
\caption{Effect of Stage-A prompt content (mean $\pm$ SD, \%).}
\label{tab:supp_prompt}
\begin{tabular}{llcc}\toprule
Dataset & Prompt & ACC & AUC \\\midrule
ABIDE & Simplified & $63.15\pm2.25$ & $67.43\pm3.12$ \\
 & Full & $65.02\pm1.39$ & $70.82\pm3.19$ \\\midrule
ADHD & Simplified & $63.56\pm1.34$ & $62.48\pm2.83$ \\
 & Full & $65.62\pm2.28$ & $65.82\pm3.38$ \\\bottomrule
\end{tabular}
\end{table}
\begin{table}[t]
\centering\small
\caption{Stage-A ranking agreement after expert reordering.}
\label{tab:supp_reorder}
\begin{tabular}{lcc}\toprule
Dataset & Top-1 agreement & Kendall's $\tau$ \\\midrule
ABIDE & 98\% & 0.86 \\
ADHD & 85\% & 0.82 \\\bottomrule
\end{tabular}
\end{table}
The simplified prompt remains functional, although the full prompt yields higher mean ACC and AUC (Table~\ref{tab:supp_prompt}). This supports the utility of detailed guidance but does not distinguish learned reasoning from instruction following. The agreement after expert reordering (Table~\ref{tab:supp_reorder}) indicates limited sensitivity to the tested presentation change, particularly on ABIDE. Backend comparisons provide a separate assessment of model dependence. Repeated stochastic generations and systematic generation-setting sweeps remain untested.
\section{Additional Controls and Statistical Validation}
\subsection{Global Weighted Fusion and Structural-Code Controls}
\label{supp:controls}
To distinguish adaptive routing from global expert aggregation, we evaluate learnable weighted fusion, which assigns global softmax weights to the four experts shared across subjects and regions. We also evaluate IST-MLP, a non-LLM control that directly processes the M/T/P codes used in Stage A. The former tests whether global learned fusion is sufficient, whereas the latter assesses the utility of the structural codes without LLM-based semantic mapping. Table~\ref{tab:supp_controls} reports all available metrics for these controls.
\begin{table*}[t]
\centering\small
\caption{Additional control experiments (mean $\pm$ SD, \%). A dash denotes a metric not available for the corresponding experiment.}
\label{tab:supp_controls}
\begin{tabular}{llcccc}\toprule
Dataset & Method & ACC & AUC & PRE & F1 \\\midrule
ABIDE & Weighted Fusion & $62.13\pm3.14$ & $67.37\pm4.18$ & -- & $65.17\pm4.07$ \\
 & IST-MLP & $60.68\pm2.12$ & $66.82\pm5.17$ & $61.44\pm7.15$ & $64.20\pm5.41$ \\
 & BRIDGE & $65.02\pm1.39$ & $70.82\pm3.19$ & $66.24\pm1.95$ & $65.46\pm2.95$ \\\midrule
ADHD & Weighted Fusion & $64.63\pm4.28$ & $62.81\pm5.08$ & -- & $40.23\pm12.11$ \\
 & IST-MLP & $63.93\pm4.84$ & $63.43\pm1.89$ & $53.91\pm4.98$ & $39.70\pm5.21$ \\
 & BRIDGE & $65.62\pm2.28$ & $65.82\pm3.38$ & $54.28\pm4.60$ & $47.02\pm4.95$ \\\bottomrule
\end{tabular}
\end{table*}
BRIDGE exceeds weighted fusion on the three reported metrics in both cohorts. Relative to IST-MLP, it improves mean ACC/AUC by 4.34/4.00 percentage points on ABIDE and 1.69/2.39 points on ADHD. The IST-MLP comparison matches the structural codes but does not establish equality of all auxiliary inputs, including phenotype information and Stage-B abnormality evidence. The results therefore support the complete semantic-guided framework, but do not isolate an independent causal effect of LLM reasoning.
\subsection{Operating Points and Statistical Uncertainty}
\label{supp:threshold}
In an additional run, the same test predictions are evaluated at 0.5 and a threshold maximizing F1 on the validation split of each fold, applied unchanged to test data. Average precision (AP) summarizes the precision--recall curve independently of the selected operating threshold. The two operating points use predictions from the same additional run, not the main benchmark run. Validation-selected thresholding increases recall and F1 on both datasets, with lower precision; on ADHD, recall increases from 40.00\% to 81.43\% and F1 from 46.24\% to 53.61\%. These results do not establish clinical screening utility.
\begin{table*}[t]\centering\small
\caption{Additional operating-point analysis (mean $\pm$ SD, \%).}\label{tab:supp_threshold}
\begin{tabular}{llcccc}\toprule Data & Threshold & AP & PRE & Recall & F1\\\midrule
ABIDE & 0.5 &69.05$\pm$8.97&60.44$\pm$6.43&68.68$\pm$14.54&63.44$\pm$6.25\\
& Val. Max-F1 &69.05$\pm$8.97&57.41$\pm$5.62&81.51$\pm$14.65&66.61$\pm$4.69\\
ADHD &0.5&51.04$\pm$4.37&57.48$\pm$5.77&40.00$\pm$9.42&46.24$\pm$4.23\\
&Val. Max-F1&51.04$\pm$4.37&40.76$\pm$2.89&81.43$\pm$16.59&53.61$\pm$3.69\\\bottomrule\end{tabular}\end{table*}
\subsection{Uncertainty of Benchmark Estimates}\label{supp:ci}
Descriptive 95\% $t$ intervals over five folds for BRIDGE and the strongest corresponding baseline are listed below. Training sets overlap across folds, and these intervals are not paired significance tests.
\begin{table}[t]\centering\small
\caption{Descriptive 95\% fold-level intervals (\%).}\label{tab:supp_ci}
\begin{tabular}{lll}\toprule Data/metric & BRIDGE & Baseline\\\midrule
ABIDE ACC &[63.29,66.75]&MLP [60.42,65.96]\\
ABIDE AUC &[66.86,74.78]&GT [66.49,74.89]\\
ADHD ACC &[62.79,68.45]&BrainPrompt [62.40,64.68]\\
ADHD AUC &[61.62,70.02]&BrainMap [56.73,69.05]\\\bottomrule\end{tabular}\end{table}
\subsection{Routing Statistics and Stability Analysis}
\label{app:routing_stats}

For readability, functional networks in the figures are abbreviated as VN (Visual Network), SMN (Sensorimotor Network), DAN (Dorsal Attention Network), DMN (Default Mode Network), CBL (Cerebellar Network), LIN (Limbic Network), FPN (Frontoparietal Network), and SBN (Subcortical Network). For the correct-only analysis, we restrict the comparison to correctly classified held-out subjects. To quantify routing reallocation within this selected subset, we compute the pooled mean patient--HC routing shift for each network--expert pair, assess group differences using two-sided Mann--Whitney \(U\) tests~\citep{mann1947test} with Benjamini--Hochberg correction~\citep{benjamini1995controlling}, and estimate \(95\%\) bootstrap confidence intervals.

\begin{figure}[t]
    \centering
    \begin{subfigure}[t]{0.48\linewidth}\centering%
        \includegraphics[width=\linewidth]{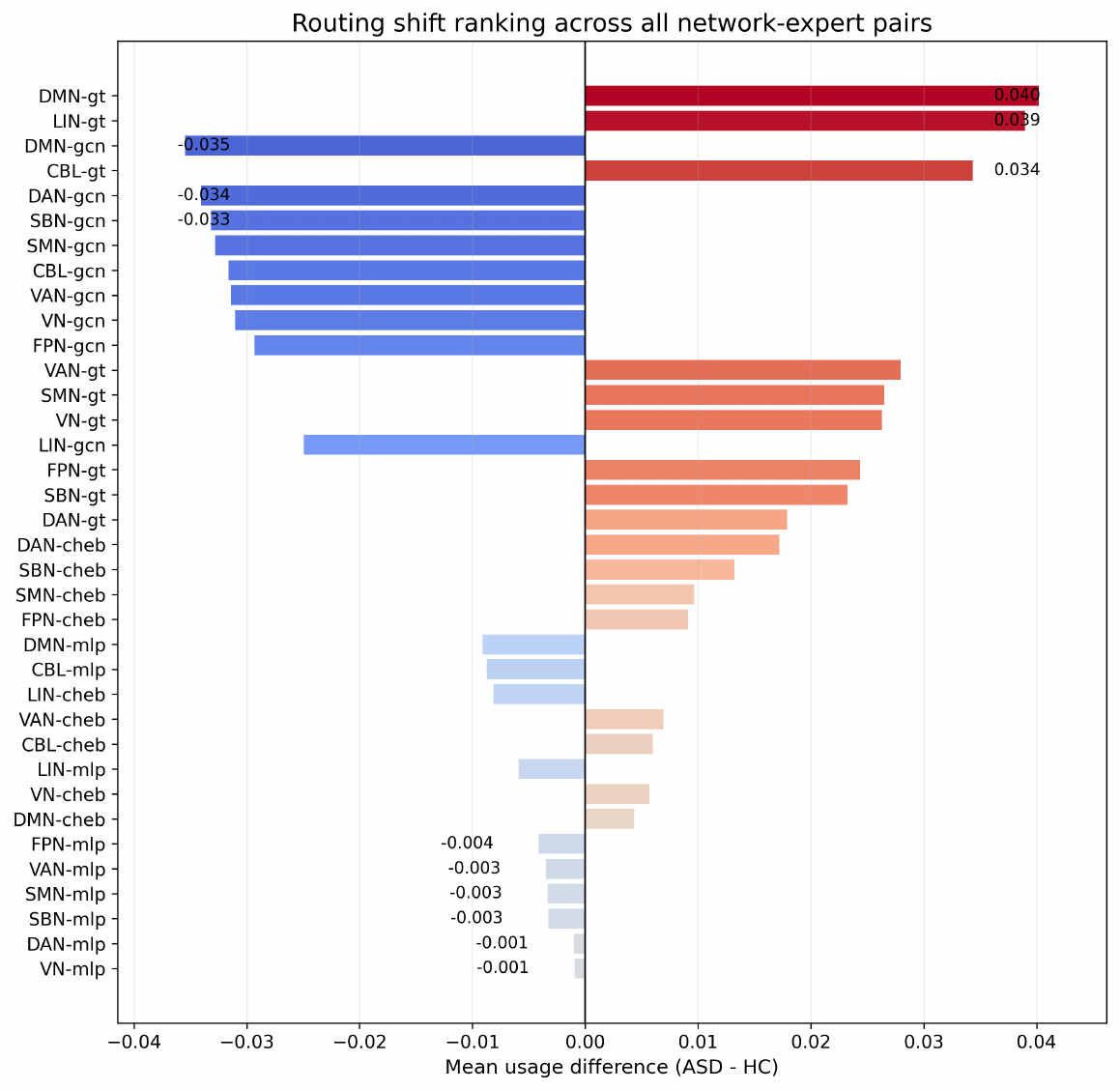}
        \caption{ABIDE}\label{fig:abide_routing_ranking_all}
    \end{subfigure}
    \hfill
    \begin{subfigure}[t]{0.48\linewidth}\centering%
        \includegraphics[width=\linewidth]{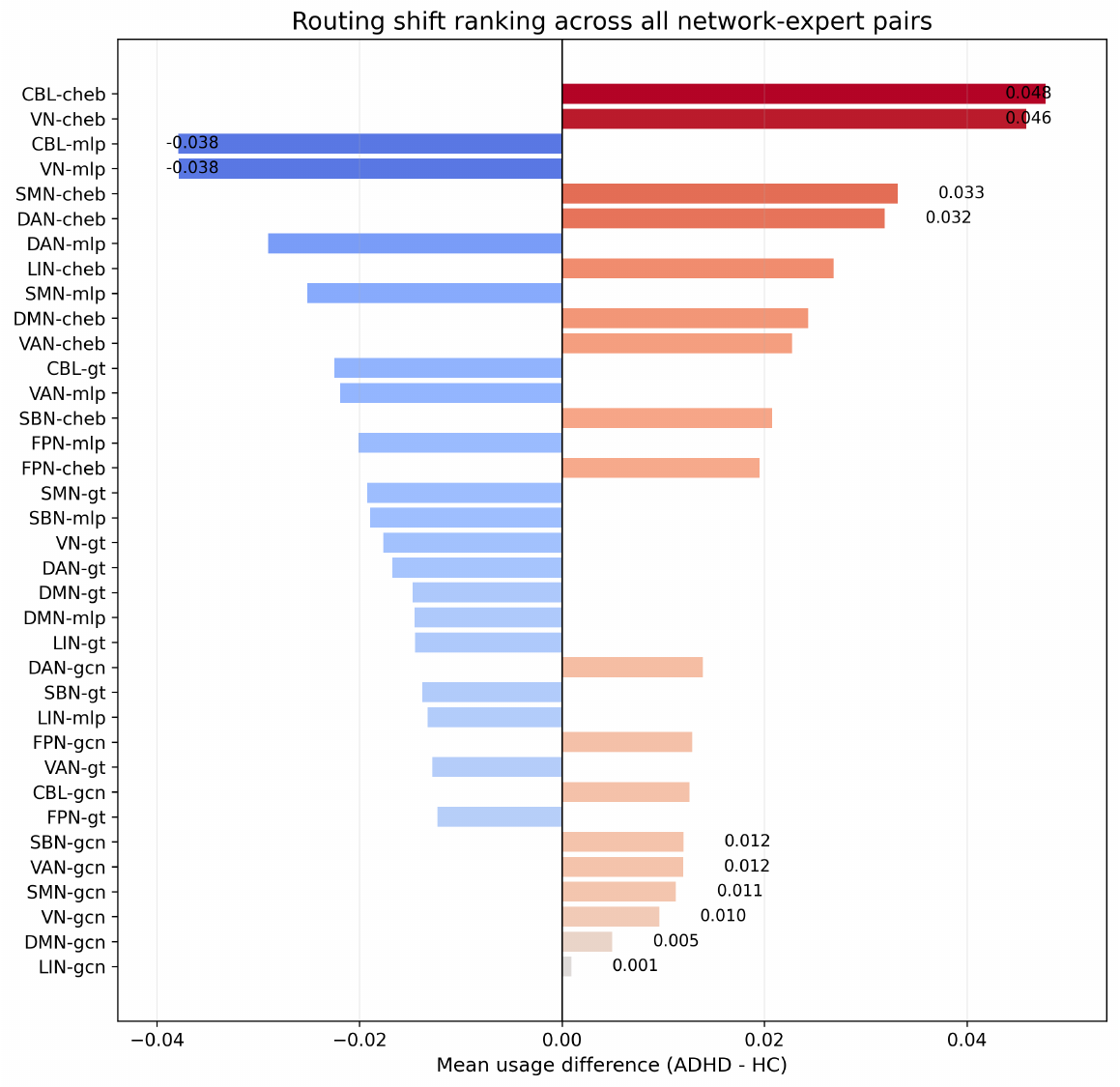}
        \caption{ADHD}\label{fig:adhd_routing_ranking_all}
    \end{subfigure}
    \caption{
    \textbf{Routing shift ranking on ABIDE and ADHD.}
    Bars show the pooled mean routing difference for each network--expert pair, ranked by absolute magnitude.
    Positive values indicate greater expert usage in the disorder group, whereas negative values indicate reduced expert usage relative to healthy controls. 
    }
    \label{fig:routing_ranking_all}

\end{figure}

Within the correctly classified subset, descriptive patient--HC routing differences vary across networks and datasets. On \textbf{ABIDE}, the main pattern is a broad increase in GT usage together with a corresponding decrease in GCN usage across many functional networks, with more selective CHEB increases, especially in DAN and SMN. This indicates a relatively global redistribution of graph inductive biases~\citep{ilioska2023connectome}. On \textbf{ADHD}, the routing reallocation is more localized: the strongest shifts reflect a redistribution away from MLP and GT and toward CHEB, particularly in CBL and VN, with weaker, similar trends in SMN and DAN. Figure~\ref{fig:routing_ranking_all} complements the main-text visualization by showing the full ranking of network--expert pairs~\citep{park2024delineating,yu2023meta}.

\begin{figure}[t]
    \centering
    \begin{subfigure}[t]{0.48\linewidth}
        \centering
        \includegraphics[width=\linewidth]{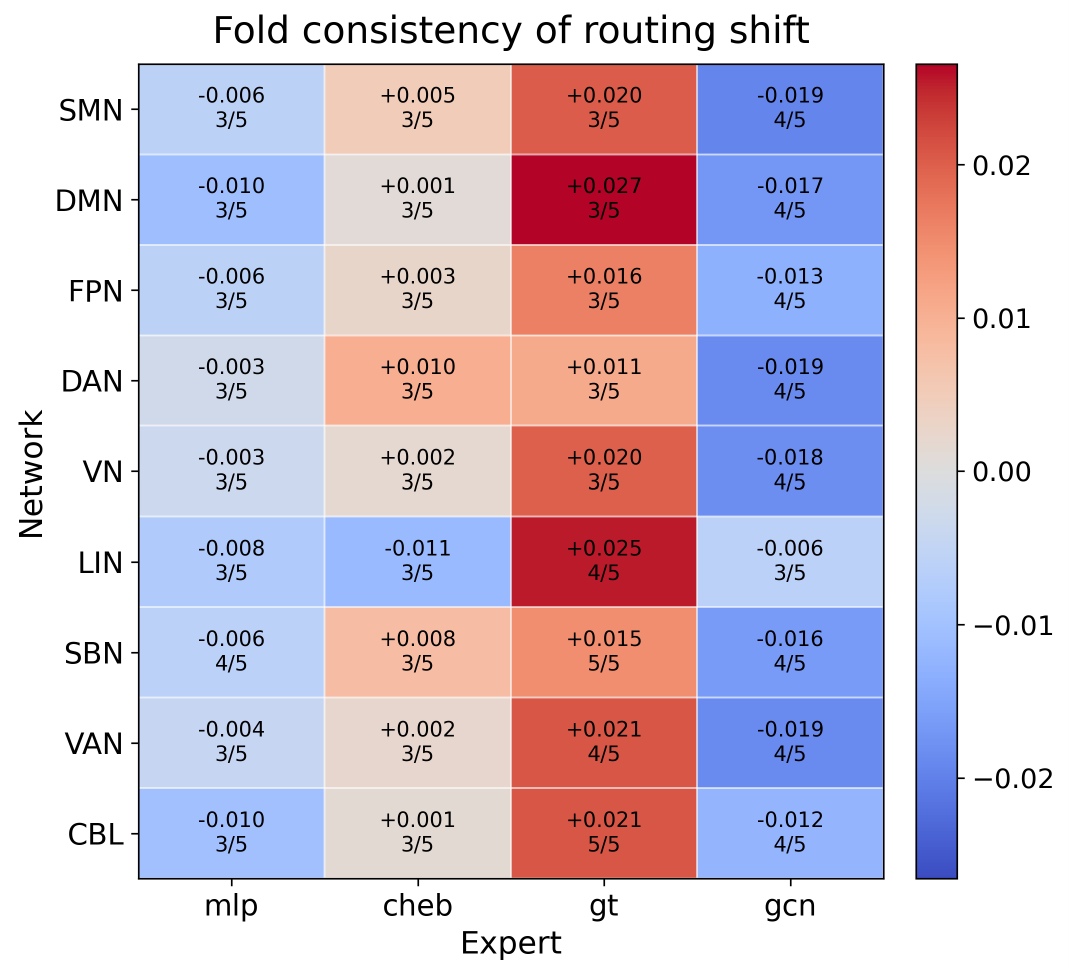}
        \caption{ABIDE: fold consistency}
    \end{subfigure}\hfill
    \begin{subfigure}[t]{0.48\linewidth}
        \centering
        \includegraphics[width=\linewidth]{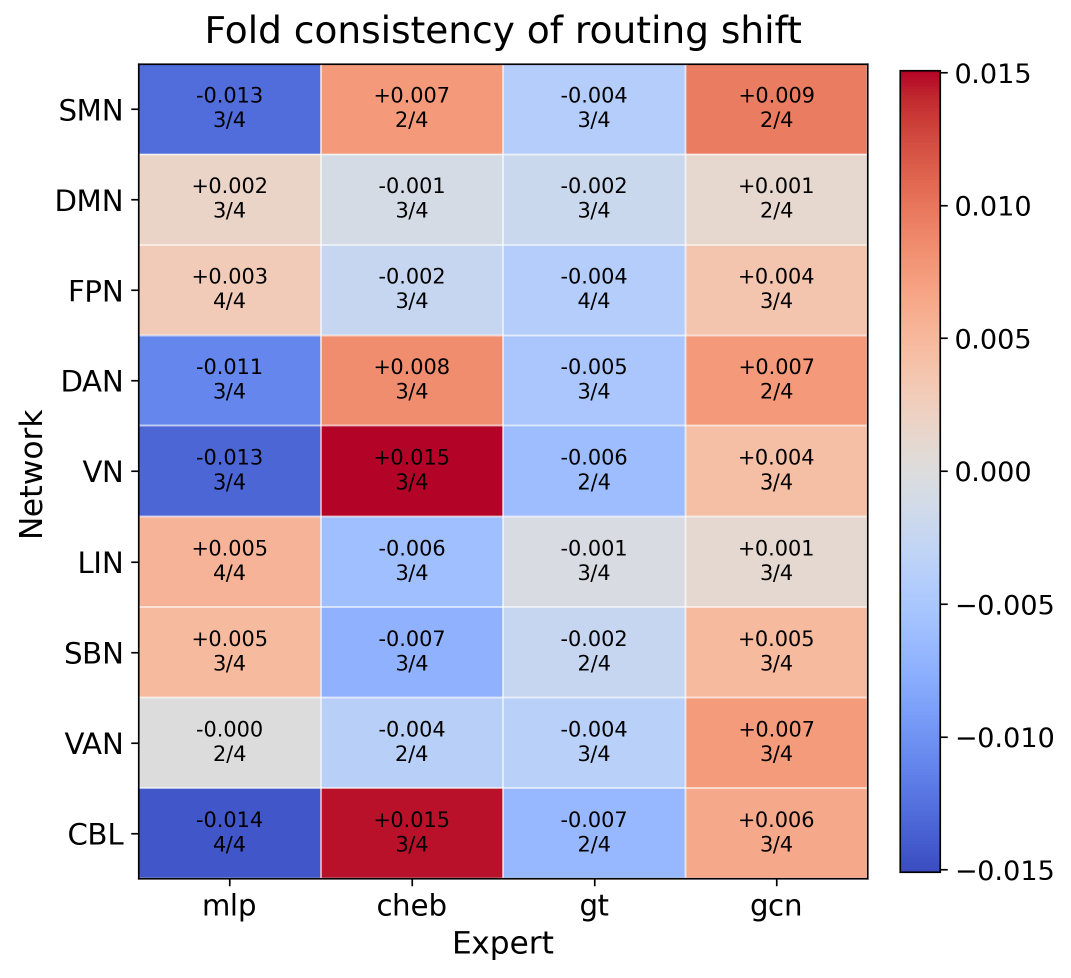}
        \caption{ADHD: fold consistency}
    \end{subfigure}

    \caption{
    \textbf{Fold-wise directional consistency of routing shifts.}
    Color indicates the mean patient--HC routing shift across folds, and text indicates the proportion of folds supporting the dominant direction.}
    \label{fig:routing_fold_consistency}
\end{figure}

To evaluate stability, we further compute patient--HC routing shifts separately within each fold and summarize the proportion of folds supporting the dominant sign. As shown in Figure~\ref{fig:routing_fold_consistency}, the main pooled effects are directionally consistent across folds: ABIDE shows relatively broad consistency for the GT-increase/GCN-decrease pattern, whereas ADHD shows clearer local consistency for the major CHEB increases and MLP decreases in CBL, VN, SMN, and DAN. As expected, fold-wise evidence is weaker than pooled subject-level evidence because each fold contains fewer correctly classified patient subjects, so we treat it as supplementary stability evidence rather than a replacement for the pooled analysis.

Overall, both datasets show disease-sensitive expert preferences rather than uniform expert allocation, supporting the view that the router captures disorder-relevant graph heterogeneity. At the same time, the preferred reallocation is dataset-specific: ABIDE favors a broader GT-over-GCN shift, whereas ADHD exhibits a more localized CHEB-centered redistribution with reduced MLP usage. These results suggest that the router adapts its preferred inductive bias to dataset-specific graph structure rather than learning a single generic disease-versus-control template.

\subsection{Routing Analysis on All Held-Out Subjects}
\label{supp:full_cohort}
The correct-only analysis conditions on prediction correctness and may therefore be affected by selection bias. To examine whether the group differences persist without this selection, we additionally analyze all held-out subjects. For each of the 36 network--expert pairs per dataset, we use a two-sided Mann--Whitney $U$ test, rank-biserial effect size, a 95\% bootstrap confidence interval, and Benjamini--Hochberg correction. Table~\ref{tab:supp_full_cohort} reports the largest shifts and the minimum adjusted $q$ value across pairs.
\begin{table*}[t]
\centering\small
\caption{Full-cohort routing analysis. Shifts and confidence intervals are in percentage points (pp). The minimum $q$ is taken over all 36 comparisons in the corresponding dataset.}
\label{tab:supp_full_cohort}
\begin{tabular}{llrrrrl}\toprule
Dataset & Pair & Shift & $r_{rb}$ & 95\% CI & Significant pairs & Min. $q$ \\\midrule
ABIDE & DMN--GT & +1.16 & +0.036 & [$-0.03$, +2.36] & 0/36 & 0.349 \\
ADHD & CBL--GCN & +0.33 & +0.034 & [$-0.63$, +1.34] & 0/36 & 0.963 \\\bottomrule
\end{tabular}
\end{table*}
Neither dataset contains a pair that survives FDR correction. The effect sizes are small, and both reported intervals include zero. Consequently, the selected-subject routing patterns should be interpreted as exploratory properties of successful model predictions rather than statistically established population-level disease effects. Fold-wise directional agreement does not remove selection bias or establish site-independent effects.
\subsection{Network--Expert Interventions}
\label{supp:intervention}
On ADHD, we suppress expert contributions within a network and compare mean absolute disease-probability changes with ROI-count-matched random suppression (200 random interventions per pair per fold, five folds). This analysis uses the graph-expert variant without identity embeddings or LLM priors. The reported quantity is the five-fold mean absolute change in predicted disease probability. The ratio compares the anatomical intervention with its matched random control. The four combinations in Table~\ref{tab:supp_intervention} are representative selections, not an exhaustive report of all tested pairs. They characterize architectural sensitivity, not the contribution of BRIDGE's semantic guidance. AUC changes are small; these are exploratory model interventions, not biological interventions.
\begin{table*}[t]\centering\small
\caption{Representative network--expert interventions on ADHD. Consistency counts folds with larger observed than random changes.}\label{tab:supp_intervention}
\begin{tabular}{llrrrr}\toprule Pair & Mode & Obs. $\Delta P$ & Rand. $\Delta P$ & Ratio & Folds\\\midrule
CBL--GCN & Zero & .01526 & .00819 &1.86&5/5\\
VN--CHEB & Zero & .01057 & .00549 &1.92&5/5\\
SMN--GT & Zero & .00901 & .00500 &1.80&5/5\\
VN--GT & Renorm & .00547 & .00410 &1.33&5/5\\\bottomrule\end{tabular}\end{table*}

\section{Extended Discussion}
\subsection{Architectural Specialization and Stage-Specific Guidance}
The heterogeneous expert pool targets distinct graph-processing inductive biases rather than parameter specialization within a shared architecture. MLP performs node-wise processing, GCN emphasizes local aggregation, GT models global interactions, and CHEB provides spectral and multi-scale filtering. The individual-expert results in the main paper show complementary metric profiles. A homogeneous or hybrid expert pool is a useful future control; the current experiments do not directly establish superiority over those designs.

Stage A and Stage B serve distinct functional positions: the former informs expert routing before graph processing, whereas the latter enhances the representation after expert aggregation. Removing either prior lowers mean ACC and AUC relative to the full model on both datasets. However, these ablations do not directly compare against a unified semantic embedding supplied at both positions, and the advantage of the two-stage formulation over all single-stage alternatives remains unestablished.

\subsection{Incremental Semantic Utility and Information Matching}
The variant without both LLM priors achieves ACC/AUC of 62.71/69.63\% on ABIDE and 64.71/64.11\% on ADHD. Relative to this variant, the full model gains 2.31/1.19 and 0.91/1.71 percentage points, respectively. Thus, the semantic priors provide incremental improvements on top of a competitive graph learner rather than accounting for all of its predictive performance. Phenotype context (including age, sex, and IQ) is available to the LLM but is not supplied uniformly to the baselines. A phenotype-free prior and a non-LLM router receiving matched structural, phenotype, and abnormality inputs would help isolate the semantic contribution. Neither comparison is established by the current experiments.

\subsection{Scope of the Experimental and Scientific Claims}
The benchmark uses static functional connectivity graphs and a common preprocessing and split protocol for reproduced baselines. Results from studies using different subject selection, dynamic connectivity or different evaluation protocols are not directly comparable. Evaluation on two separately trained multi-site cohorts provides evidence of applicability across the two settings, not external transfer or unseen-site generalization. The exploratory routing and intervention results motivate hypotheses about graph-processing preferences, rather than demonstrating new neurological mechanisms. The intervention experiment specifically concerns the graph-expert architecture without regional identity embeddings or LLM priors.
\subsection{Additional Limitations, Broader Impact, and Future Directions}
\label{app:llm_limitations}

Although BRIDGE demonstrates the potential of LLM-guided semantic routing for brain graph learning, several limitations remain regarding the reliability, scalability, and practical deployment of the proposed framework.

\textbf{LLM dependency and semantic prior reliability.}
The effectiveness of BRIDGE depends on the pretrained knowledge, reasoning behavior, and instruction-following capability of the selected LLM backend.
Although the LLM is not used as a standalone diagnostic model, its generated semantic priors directly influence expert routing and representation enhancement.
Consequently, inconsistent, overly generic, or weakly supported interpretations may introduce uncertainty into the downstream graph learner.
Our multi-LLM analysis in Appendix~\ref{app:llm_comparison} shows that different LLM backends can produce different routing preferences and downstream performance, indicating that semantic prior generation remains partially model-dependent.
The generated priors may also be sensitive to prompt formulation, since different instructions can emphasize different aspects of structural or abnormality evidence.

BRIDGE is model-agnostic and can incorporate stronger LLM backends as they become available, particularly models independently evaluated on relevant health or medical benchmarks.
However, improved general language or medical reasoning capability does not necessarily guarantee more reliable graph-specific priors.
Therefore, semantic prior quality and downstream performance should be revalidated whenever the LLM backend or prompt configuration is changed.
Future work will investigate uncertainty-aware semantic generation, prompt calibration, self-verification, and cross-model prior consistency to improve robustness.

\textbf{Computational scalability.}
The current framework requires offline LLM inference to generate Stage-A routing priors and Stage-B semantic priors before graph training. 
Although this design avoids repeated LLM inference when cached priors are available, it introduces additional computational and storage overhead. 
The cost may become more significant when extending BRIDGE to larger-scale cohorts, high-resolution brain parcellations with hundreds of regions, or multi-modal brain representations. 
Detailed token usage and practical computational analysis are provided in Appendix~\ref{app:llm_token_usage}. 
Future work may explore lightweight semantic encoders, LLM distillation, and reusable prior libraries to improve scalability.

\textbf{Generalization and potential data bias.}
Our experiments are conducted on ABIDE and ADHD-200, which are widely used public neuroimaging benchmarks collected from multiple sites. 
Although these datasets enable reproducible evaluation, variations in acquisition protocols, demographic distributions, and diagnostic criteria may affect model generalization. 
Furthermore, publicly available datasets may contain scientific descriptions and aggregate findings that could potentially overlap with the pretraining corpora of closed-source LLMs. 
However, BRIDGE does not provide raw neuroimaging data, subject identifiers, or diagnostic labels to the LLM. 
Instead, the LLM receives structured graph summaries, topology-aware tokens, and fold-specific abnormality evidence generated within the experimental pipeline, reducing the risk of direct information leakage. 
Future validation on independent clinical cohorts and private datasets will be important for assessing real-world robustness.

\textbf{Clinical interpretation and broader impact.}
The semantic evidence generated by BRIDGE should be interpreted as model guidance rather than clinically validated knowledge.
Functional connectivity captures statistical associations rather than causal mechanisms; therefore, the identified regional patterns and routing preferences should not be considered direct biomarkers.
In addition, BRIDGE exhibits a precision-oriented prediction tendency, suggesting that further optimization of recall-sensitive performance is needed before considering screening-oriented applications.
Potential risks include over-reliance on automated predictions, propagation of biases inherited from pretrained language models or benchmark datasets, and limited transferability to unseen demographic or clinical populations.
Accordingly, BRIDGE is intended for research and hypothesis generation rather than autonomous clinical decision-making.
Future clinical applications would require independent external validation, privacy-preserving data management, appropriate governance, transparent reporting of the selected LLM backend, and qualified expert oversight.

\bibliographystyle{ACM-Reference-Format}
\bibliography{mybib}